\documentclass{gammarobot}
\usepackage[utf8]{inputenc}
\usepackage{amsmath,amssymb,amsthm,mathtools}
\usepackage{adjustbox,enumitem,fancyhdr,fvextra,pgfplots,pifont,xspace}
\usetikzlibrary{positioning,arrows.meta,fit,backgrounds,calc,shapes.geometric}
\pgfplotsset{compat=1.16}
\fancypagestyle{gammaTeleAI}{%
  \fancyhf{}
  \fancyhead[C]{\small\sffamily Gamma Robotics / TeleAI}
  \fancyfoot[C]{\thepage}
  \renewcommand{\headrulewidth}{\ifnum\ReadonlyShipoutCounter>0 0.3pt\else 0pt\fi}
  
}
\makeatletter
\let\ps@plain\ps@gammaTeleAI%
\makeatother

\DeclareRobustCommand{\metaicon}[1]{%
  \makebox[1.35em][c]{\raisebox{-0.18em}{#1}}\hspace{0.35em}%
}
\renewcommand\project[1]{\metadata[\metaicon{\includegraphics[height=1.05em]{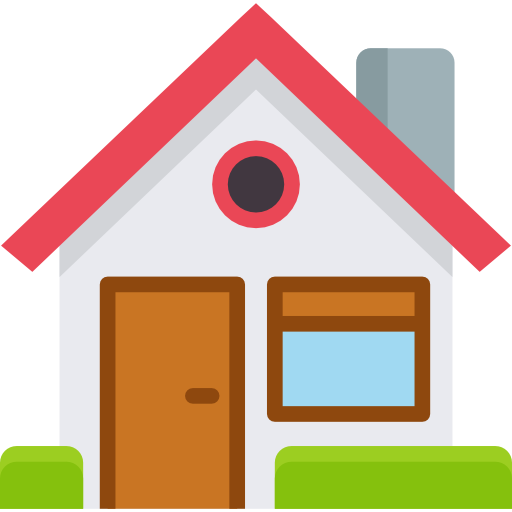}}Project]{#1}}
\renewcommand\code[1]{\metadata[\metaicon{\includegraphics[height=1.25em]{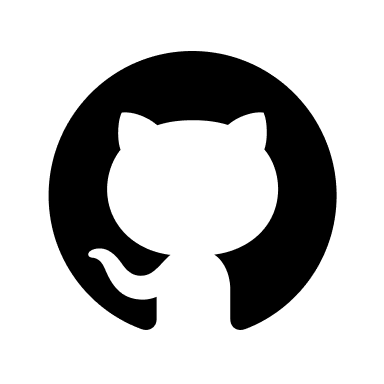}}Code]{#1}}
\renewcommand\model[1]{\metadata[\metaicon{\includegraphics[height=1.25em]{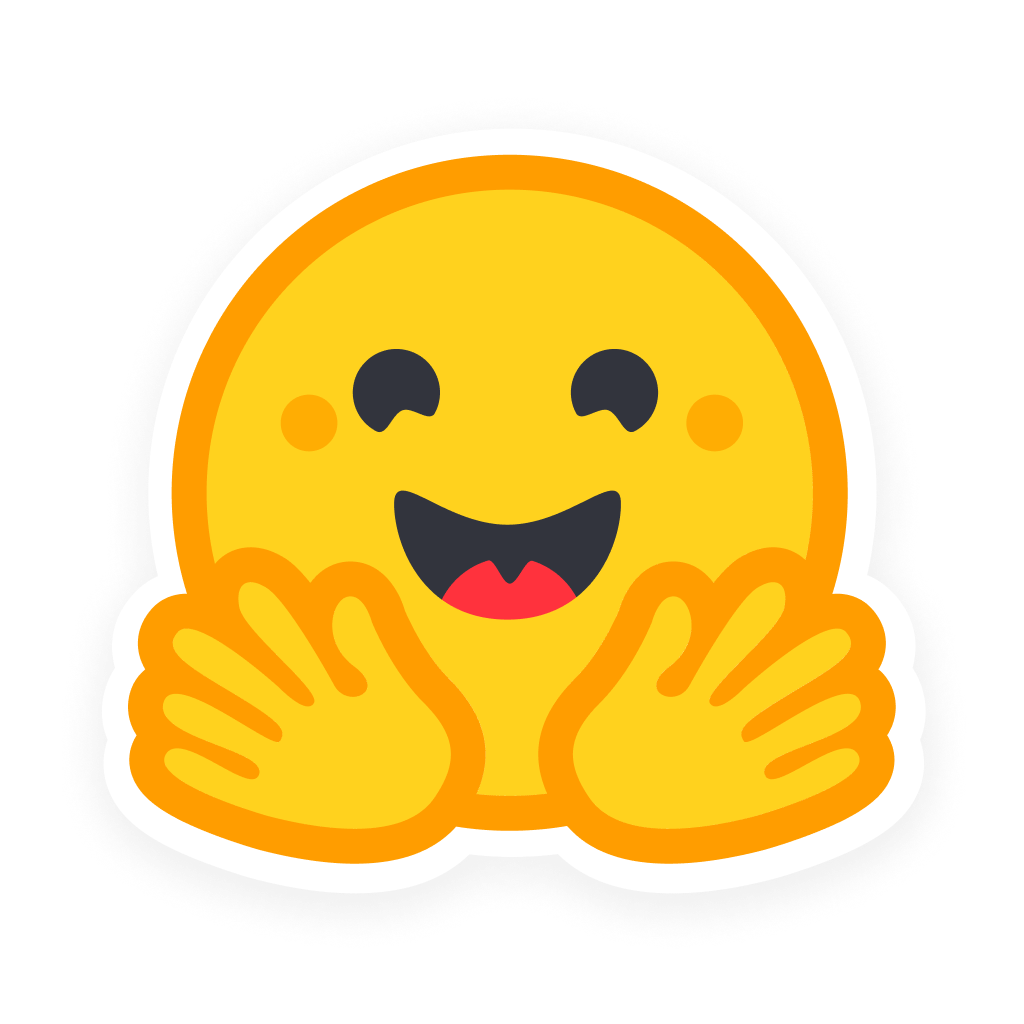}}Model]{#1}}
\renewcommand\dataset[1]{\metadata[\metaicon{\includegraphics[height=1.25em]{assets/hf-logo.png}}Dataset]{#1}}

\newtheorem{proposition}{Proposition}
\crefname{proposition}{proposition}{propositions}
\Crefname{proposition}{Proposition}{Propositions}
\crefname{suppsec}{Appendix}{Appendices}
\Crefname{suppsec}{Appendix}{Appendices}

\newcommand{\paperdiagram}[1]{%
  \begingroup
  \renewcommand{\sfdefault}{phv}%
  \renewcommand{\ttdefault}{pcr}%
  \adjustbox{max width=\linewidth}{#1}%
  \endgroup}
\DeclareMathSizes{4.6}{4.6}{5}{5}
\DeclareMathSizes{5.2}{5.2}{5}{5}
\DeclareMathSizes{5.4}{5.4}{5}{5}
\DeclareMathSizes{5.6}{5.6}{5}{5}
\DeclareMathSizes{5.7}{5.7}{5}{5}
\DeclareMathSizes{6.2}{6.2}{5}{5}

\newcommand{\Aretry}{\mathcal{A}_{\mathrm{retry}}}
\newcommand{\Areplan}{\mathcal{A}_{\mathrm{replan}}}
\newcommand{\pass}{\mathrm{pass}}
\DeclareMathOperator*{\argmax}{arg\,max}
\definecolor{gaingreen}{HTML}{1B8A3A}
\newcommand{\gain}[1]{\textcolor{gaingreen}{#1}}
\newcommand{\cmark}{\ding{51}}
\newcommand{\xmark}{\ding{55}}
\newcommand{\ours}{ActiveMoMa\xspace}
\newcommand{\vrd}{Verified decision\xspace}
\newcommand{\fcd}{W/o verification\xspace}
\newcommand{\vrdone}{Verified decision, round 1\xspace}
\newcommand{\fcdone}{W/o verification, round 1\xspace}
\newcommand{\fix}{Verified retries only\xspace}
\newcommand{\init}{Init\xspace}

\newcommand{\skill}[1]{\texttt{#1}}

\newcommand{\reporttitle}{ActiveMoMa: Distilling Verified Active Recovery for Efficient Agentic Mobile Manipulation}
\hypersetup{
  pdftitle={\reporttitle},
  pdfauthor={Lin Qian, Yuehao Huang, Xinhai Li, Xiaotao Zhang, Xuanrui Cui, Hujun Yin, Chenjia Bai, Xuelong Li}
}
\title{\reporttitle}
\author[1,2]{\text{Lin Qian}}
\author[1,3]{\text{Yuehao Huang}}
\author[1,\dagger]{\text{Xinhai Li}}
\author[1,4]{\text{Xiaotao Zhang}}
\author[1,4]{\text{Xuanrui Cui}}
\author[2,*]{\text{Hujun Yin}}
\author[1,5,*]{\text{Chenjia Bai}}
\author[1,*]{\text{Xuelong Li}}
\affiliation[1]{Institute of Artificial Intelligence (TeleAI), China Telecom}
\affiliation[2]{The University of Manchester}
\affiliation[3]{Zhejiang University}
\affiliation[4]{Shanghai Jiao Tong University}
\affiliation[5]{Gamma Robotics}
\contribution{\textsuperscript{$\dagger$}Project Lead$\quad$\textsuperscript{*}Corresponding Authors}
\date{\today}
\project{\url{https://activemoma.github.io/}}
\code{\url{https://github.com/Gamma-Robot/ActiveMoMa}}
\model{\url{https://huggingface.co/GammaRobotics/ActiveMoMa}}
\dataset{\url{https://huggingface.co/datasets/GammaRobotics/ActiveMoMa-Data}}
\metadata[Correspondence to]{\footnotesize
  Hujun Yin (\email{hujun.yin@manchester.ac.uk}), Chenjia Bai (\email{baichenjia@gammarobotics.com.cn})%
  \vspace{0.4cm}} % Clear the logos in the lower-right corner.
\abstract{Vision-language agents for mobile manipulation are increasingly distilled from frontier models into compact students
for local deployment, yet prevailing training treats the teacher's reply to a failed skill as ground truth rather
than as an untested answer. Executing candidate retries from saved simulator states reveals two obstacles: most failures
of a distilled student admit no successful retry, and its teacher, which answers without execution, distinguishes them
only weakly, so imitation makes the student more persistent. Methods that retain only verified corrections
provide no label for failures the agent should abandon. We introduce \ours, a framework
that decouples recovery proposal from verification. Its verified distillation executes candidates from the teacher, the student and a parameter grid
from saved states of the student's own failures. The
outcomes supervise the retry-or-replan decision, the skill parameterization and the replan target, and the
student learns \emph{active recovery}: to retry where a retry can succeed and otherwise to seek another way to
complete the task. Trained solely in simulation on a different robot, it transfers to a real robot and new tasks through a shared skill interface
for perception, planning and physical grasping whose tools report only measured outcomes. On
BEHAVIOR-1K, \ours replans at 54\% of unrecoverable failures and 13\% of recoverable ones, whereas its teacher does so at
38\% and 24\%, and the same student without verification at 3\% and 0\%. On unseen instances of six household tasks it attains 72.4\%, against
66.4\% without verification and within one point of its teacher. The 8B student decides over 8$\times$ faster than its
teacher and wastes about 40\% fewer calls after failures than without verification. Executed outcomes thus supervise
recovery more effectively than a stronger model's untested judgment.
}

\begin{document}
\maketitle

% Reserve the next page top for the teaser.
\suppressfloats[t]
\begin{figure}[t]
  \centering
  \captionsetup{skip=4pt}
  \includegraphics[width=\linewidth]{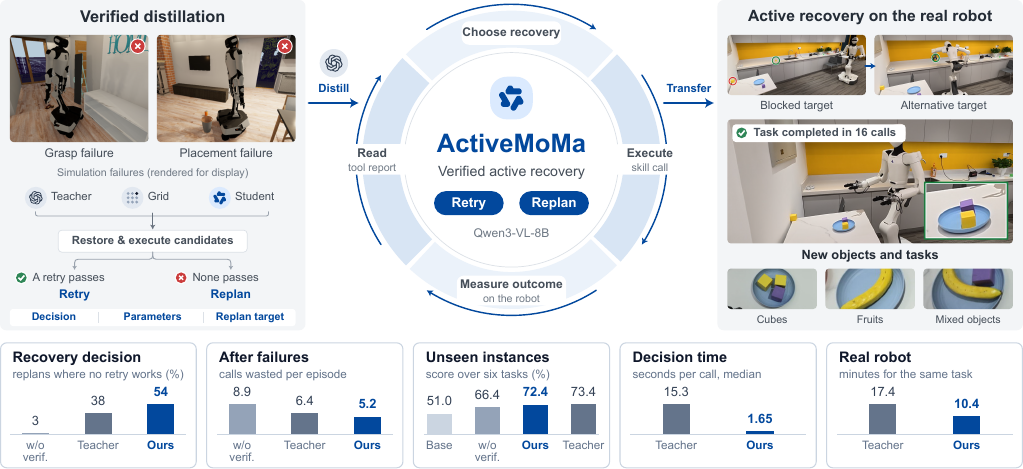}
  \caption{\textbf{\ours.} Executed candidates at saved simulation failures supervise active recovery: the distilled student
    retries or replans from measured tool reports, and transfers to a real robot and new tasks.
    Bottom: recovery decisions, wasted calls on the three hardest tasks, unseen-instance scores, median decision time, and time on the same
    real-robot task (\cref{sec:experiments}); the timing task differs from the pictured cube task.
    \emph{W/o verif.}: the student without
    verification. Simulation views are rendered for display (\cref{sec:supp_training}).}%
  \label{fig:teaser}
\end{figure}
\section{Introduction}\label{sec:intro}

Vision-language agents have become a promising approach to long-horizon robot tasks. They select \emph{skills} from camera
images and prior tool reports \citep{capx,guava}. However, each decision by a frontier model such as GPT-6 \citep{gpt6astra} takes about
15\,s, accounting for much of a real robot's running time \citep{pyruareal}. AI Flow studies how to reduce inference latency
by sharing computation across devices, edge nodes, and cloud servers \citep{aiflowedge,aiflow}. For local inference,
distillation transfers the frontier \emph{teacher}'s behavior to a compact \emph{student} \citep{guava,aidaowmm}.

Most distilled agents operate a fixed arm at a table
\citep{agenticroborl,hexashell,robok1,tinyastral,zap,pyrua,captain,tampagent}. Mobile manipulation additionally requires searching
across rooms, choosing reachable stances and carrying objects to distant or elevated targets \citep{real,aidaowmm,mobiagent,rax}.
Existing agents use simplified skills: proximity to the gripper or transfer to a virtual inventory counts as a pick
\citep{owmmagent,aidaowmm,real}. Our harness instead perceives from the camera, plans motion and grasps physically in simulation
and on a real robot (\cref{fig:teaser}). Its skills therefore fail as real skills do, making recovery central to task completion and efficiency.

\begin{figure}[t]
  \centering
  \paperdiagram{\input{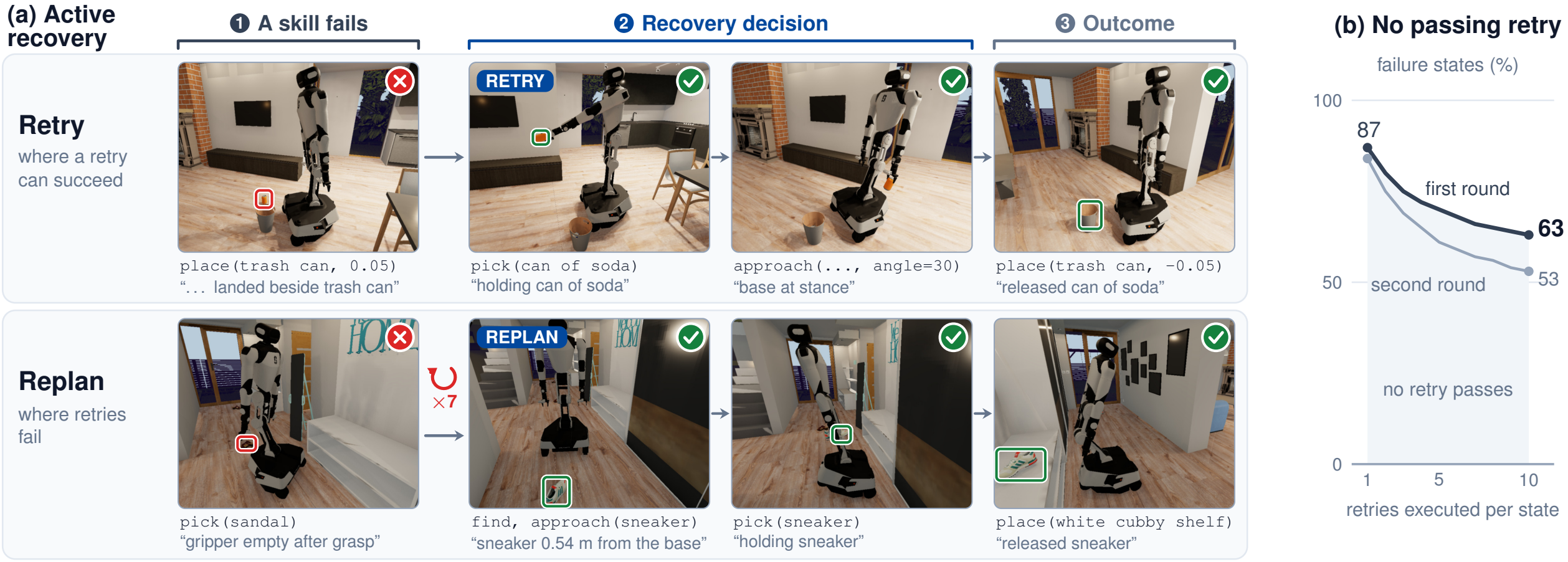}}
  \caption{\textbf{Active recovery.} (a) Two episodes of \ours on unseen instances (selected calls and tool reports; rendered for
  display). Top: a placement misses the bin; the agent picks the can up and places it again from another side, lower. Bottom: a
  sandal cannot be picked and seven more calls on it fail; the agent turns to a sneaker and shelves it.
  (b) Failure states at which
  none of $k$ executed retries passes.}%
  \label{fig:recovery}
\end{figure}

However, we find that distilled agents respond poorly to such failures: they repeatedly retry a target that no retry can recover.
To measure this, we save the simulator state at each failure of a distilled student and execute candidate retries from it.
In 63\% of these failure states, none of the executed retries succeeds (\cref{fig:recovery}b). The teacher, which answers without execution, replans in only 38\% of such
unrecoverable states, and students trained on its answers do so in 3\% to 16\% (\cref{sec:finding}). As a result, these
students spend the rest of an episode on a failed target three to five times as often as the teacher (\cref{fig:analysis}b).
On a real robot, the base model of our student likewise approaches a cube beyond its reach until its budget is spent,
although another such cube stands on a counter nearby (\cref{fig:real}).

The decision that follows a failure is therefore central. We refer to it as the \emph{recovery decision}: the agent either
\emph{retries} the failed skill with other parameters or \emph{replans}, that is, leaves the target and completes the task in
another way. We call \emph{active recovery} the behavior of retrying only where a retry can succeed and otherwise seeking
such an alternative (\cref{fig:recovery}a). Learning it raises three challenges. First, whether a retry can succeed is a property of the physical
state, such as whether any stance brings the target within reach, and it is revealed only by execution. Second, leaving a target is useful only if the agent turns to one that it can complete, with skill parameters that
work. Third, a real robot cannot replay a failure to test the alternatives, so the student must decide from what its tools
report, and a report that states more than was measured, such as a guessed distance, misleads it.

% Place the recovery figure at the next page top, after the teaser page.
\suppressfloats[t]

Existing approaches to training such agents do not address these challenges. Distillation transfers the teacher's answer,
which was never executed. Methods that verify what they distill retain only the corrections that succeed when executed
\citep{magmagen,re0,vcso}; consequently, they provide no label for the failures at which nothing succeeds, which are precisely
those the agent should leave. A fixed limit on retries determines when the agent leaves a target but not what it should do
instead. This raises the question of whether a student can learn to judge a failure more accurately than the teacher it is
distilled from.

We therefore introduce \ours, a mobile manipulation agent supervised by executed recovery outcomes. Its \emph{verified
distillation} (\cref{fig:overview}) executes candidates from the teacher, the student and a parameter grid at saved student failures.
The outcomes supervise three parts of the reply: the decision, labeled with the best passing retry or, if none passes, a replan;
skill parameterization, corrected where execution refutes the teacher's; and the replan target, chosen by executed task progress.
On a real robot, where states cannot be restored, tools report measured outcomes in the training format, providing evidence of the same kind.

Trained in this way, the student becomes more selective than its teacher (\cref{sec:dectest}). On unseen instances of six
BEHAVIOR-1K household tasks \citep{behavior1k}, it improves over the student without verification and approaches teacher performance
while deciding faster (\cref{sec:main}). Although trained only in simulation on a different robot, it transfers active recovery
to a real robot and completes four tasks (\cref{sec:real}).

Our main contributions are as follows:
\begin{itemize}[leftmargin=*,itemsep=1pt,topsep=2pt]
  \item \textbf{Problem and finding.} We formulate the recovery decision as a judgment of \emph{recoverability}, a property of
  the physical state that only execution reveals. Most failures of a distilled student admit no successful retry among those
  tried, the teacher distinguishes them only weakly, and imitation amplifies its persistence (\cref{sec:finding}). We will
  release our decision test and the 1,420 collected failure states with their executed candidates.
  \item \textbf{Method.} \ours combines a full harness for mobile manipulation, whose skills perceive, plan and grasp
  physically under one contract in simulation and on a real robot, with verified distillation, in which executed outcomes
  supervise the retry-or-replan decision, the skill parameterization and the target of a replan. On the robot, tools that
  report only what they measured supply the evidence (\cref{sec:method}).
  \item \textbf{Efficiency and deployment.} The 8B student runs locally on a single consumer GPU and decides in 1.65\,s,
  whereas its teacher takes 15\,s. It wastes about 40\% fewer calls after failures than the student without verification,
  scores within one point of the teacher, and transfers its active recovery to a real robot, objects and tasks absent from
  training (\cref{sec:main,sec:real}).
\end{itemize}
Whereas trained agents have mostly operated fixed arms, this is, to our knowledge, the first work to train the retry-or-replan
decision of a language-model agent in long-horizon mobile manipulation with physical grasping, from recoverability measured by
execution at the agent's own failures.

\section{Related work}\label{sec:related}

\paragraph{Harnesses and agents for mobile manipulation.}
Language and vision-language models plan over robot skills \citep{saycan,text2motion} or write programs against perception
and control APIs \citep{codeaspolicies,capx}. The $\gamma$-Scape simulator records tool calls and their physical outcomes
so agents can revise their programs after a failed interaction \citep{gammascape}.
Recent harnesses share a division of labor that we adopt: tools measure and
report, and the model decides \citep{thea,auriga,hexashell,physicalloop}, and FEIJOA \citep{feijoa} and TAMPAgent \citep{tampagent} recover
from failed calls with off-the-shelf models. These systems rely on large models at run time, and the same harness does not suffice for a small one: a 27B model
succeeds in 8\% of episodes where GPT-6 Astra succeeds in 47\% \citep{democratizing}, and a compact model trained for it is named as the next step \citep{thea,ebench}.
Small models have learned from demonstrations in the agent's interface format
\citep{owmmagent,aidaowmm,guava,robok1}, with online RL \citep{real} or on tabletop motion in simulation \citep{zap}; other methods train the skills themselves
\citep{mobiagent}. Those for mobile manipulation simplify grasping to proximity, suction or an inventory \citep{owmmagent,aidaowmm,real}; our harness
perceives from the camera, plans and grasps with the fingers, under one contract in simulation and on a real robot. AgenticRoboRL \citep{agenticroborl} post-trains a 9B planner with SFT and multi-turn RL rewarded by episode
outcomes on tabletop tasks; our labels come from executing the alternatives at each failure state. Concurrent work trains a 27B model with RL to output end-effector poses without a harness, on tabletop arms \citep{pear};
we keep the skills and train the decision after one fails. Harness Compilation \citep{harnesscompilation} and EMHO \citep{emho} adapt the harness to a frozen
small model; we train the model.

\paragraph{Distillation and verification.}
DAgger \citep{dagger} and on-policy distillation \citep{gkd} label the states a student visits with the teacher's actions.
In vision-and-language navigation (VLN), agents use visual observations to follow natural-language instructions
\citep{r2r,rxr,navid,conavbench,deconav,navform,qwenrobotnav,sparsevideonav,compass1,cogddn,sagenav}.
GN0 queries an expert for waypoints along policy rollouts \citep{gn0}.
WNM-3D applies DAgger-style training to a model that uses 3D scene geometry to jointly predict future views and navigation actions
\citep{wnm3d}.
Several methods verify what they distill. MAGMA-GEN \citep{magmagen} and RE-0 \citep{re0} propose recoveries at a
snapshot and keep those that work when re-executed; CSO \citep{vcso} verifies expert alternatives at critical steps of failed
web-agent trajectories; InT \citep{int} keeps self-proposed corrections verified by rollouts. PivotOPD \citep{pivotopd} teaches recovery at pivotal mistakes of text agents, which it finds mostly recoverable.
TinyAstral \citep{tinyastral} keeps recovery branches only where the teacher still succeeds, and the concurrent ESI \citep{esi} and
Agentic-Teacher \citep{agenticteacher} post-train action models on effective corrections and validated continuations at their failures. The closest mechanism is in navigation: Teaching a Tree
\citep{teachingtree} re-simulates a supervisor's recoveries, including a request for help, to distill a decision tree. We build
on verification and add the replan decision and its selectivity. Verification methods discard states where no retry succeeds; a student
trained on our verified retries alone replans at 13\% of them (\cref{sec:supp_fix}). We also supervise these states.

\paragraph{Failure recovery and recoverability.}
Failure analyses on BEHAVIOR-1K find base placement and skill hand-offs among the main failure sources \citep{crackingmm,handofffail}, and an
evaluation of GPT-6-Astra, our teacher, finds that it cannot reliably recover from consequential or irreversible failures \citep{astraembodied}.
DeCoNav-Act tests multi-robot handoffs from verified pre-handoff states. For object relays, it checks whether one robot
leaves the object within its teammate's reach and whether the teammate grasps it \citep{deconavact}.
Kintsugi-VLA \citep{kintsugi}, CheckVLA \citep{checkvla} and AdaRSI \citep{adarsi} test recoveries of action models from restored failures
or identical snapshots, and RESCUE \citep{rescue} finds that 32 of 66 failures of a tabletop policy stay unrecoverable; each verdict is
relative to the repairs tested, as ours is. FAR \citep{far} retries at test time with a critic, and agentic RL \citep{robustexecution} chooses among retry, repair and reset
on top of frozen action models. Our decision is an
agent's skill-level choice at its own failures, and the agent itself is trained on it.

\paragraph{Learning to recover or abstain.}
CaPtain \citep{captain} finds that the decision to stop receives no credit from its critic and lists valuing it as future work.
ERR \citep{err} applies turn-level RL to a 2B embodied model from states with controlled errors. In BEHAVIOR-1K's simulator, DynamicEnvPlan
\citep{dynamicenvplan} and the concurrent Embodied-Corrector \citep{embodiedcorrector} train a 4B planner and a corrector on recoveries from injected perturbations,
recoverable by design or by filter, the first labeled from the simulator state. VH-GPO \citep{vhgpo} adds supervision from verified teacher
recoveries where every rollout fails. Our failures are the student's own,
unrecoverability is measured by execution from a snapshot, and the label the student learns follows that measurement.

\section{Method}\label{sec:method}
% The original Fig. 1 diagram, without its former five-chart strip.
\begin{figure}[t]
  \centering
  \includegraphics[width=\textwidth]{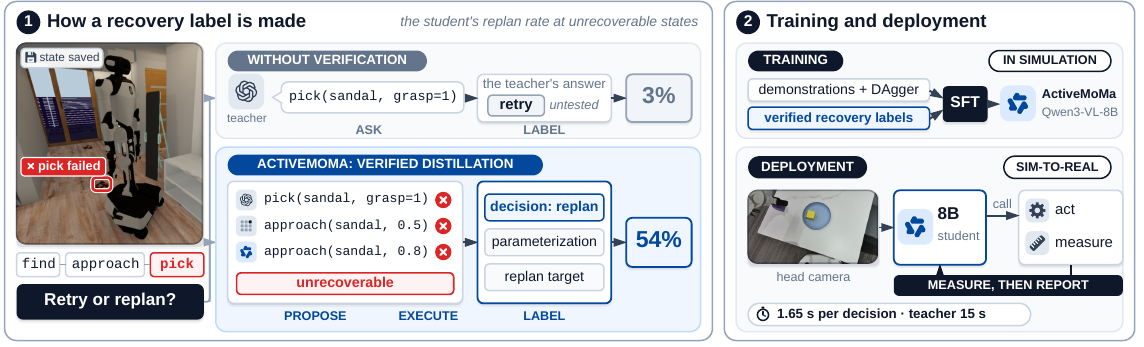}
  \caption{\textbf{Verified distillation and deployment.} Left: recovery labels follow either the teacher's untested answer or
  the outcomes of candidate retries executed from the same saved state (\cref{sec:vrd}). Right: training in simulation and
  real-robot tools that measure outcomes before reporting them (\cref{sec:tools}). The simulator view is rendered for display.}
  \label{fig:overview}
\end{figure}

\subsection{Overview}\label{sec:overview}

\ours pairs a harness with a compact student that recovers actively (\cref{fig:overview}). The harness perceives, plans and acts,
then reports outcomes (\cref{sec:setup}).
\emph{Verified distillation} augments teacher demonstrations and labels at student states
with recovery labels verified by execution (\cref{sec:vrd}). On a real robot, where states cannot be restored, tools measure the
outcomes that inform the student's decisions (\cref{sec:tools}).

% Until 2026-11-17 this subsection was the section "Problem Setup";
% its paragraph on tasks and evaluation is now in the experimental setup (sec/4_experiments.tex).
\subsection{Agent and harness}\label{sec:setup}

The agent controls a Galaxea R1 Pro (wheeled base, torso, two arms, head camera) in BEHAVIOR-1K \citep{behavior1k} through
a harness of eight skills: \skill{go\_to}, \skill{search}, \skill{find}, \skill{approach}, \skill{pick}, \skill{place}, \skill{release} and
\skill{done}. The skills use SAM~3 \citep{sam3}, Contact-GraspNet \citep{contactgraspnet} and cuRobo \citep{curobo}, and report
outcomes in words (\cref{fig:recovery}a). No privileged object state reaches
the model or the skills: objects, grasps and the outcome of a pick or a placement are derived from the rendered camera image and its
depth. The simulator supplies exact camera and robot poses, the room and traversability maps, the collision model for motion
planning and the benchmark's assisted grasping. At each step the model sees the
task, all earlier text and the last three camera images, and replies with a short progress note, a thought and one JSON tool
call (\cref{sec:supp_agent}). The student is Qwen3-VL-8B \citep{qwen3vl} with a~LoRA adapter \citep{lora} and answers greedily.
The teacher is GPT-6 Astra at medium reasoning effort.

\subsection{Verified distillation}\label{sec:vrd}

Verified distillation supervises the three parts of a reply to a failure that active recovery depends on, each using executed
outcomes in place of the teacher's untested answer.

% Place the three designs at the next page top, after the method overview.
\suppressfloats[t]
\begin{figure}[t]
  \centering
  \paperdiagram{\input{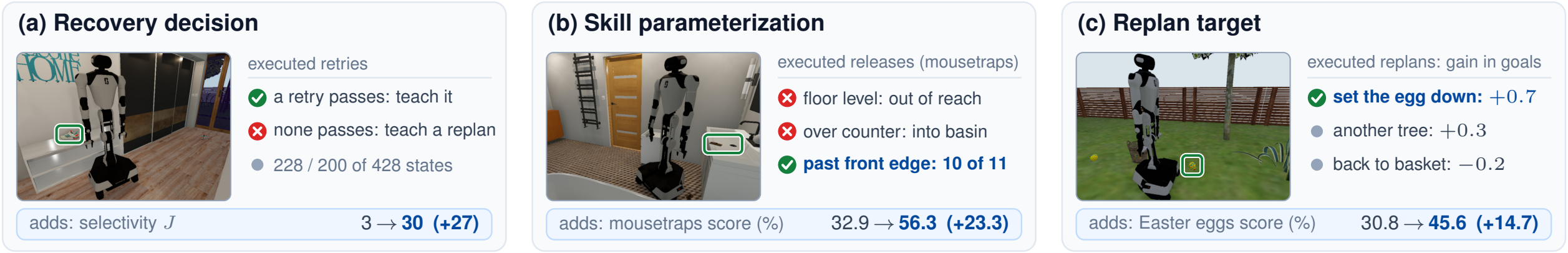}}
  \caption{\textbf{The three designs of verified distillation.} Each takes one part of a reply from executed outcomes:
  (a) the decision, the best retry that passes or, if none does, a replan; (b) the parameterization, here the release that raises
  the score on mousetraps; (c) the target, here the replan that gains most for an egg that cannot reach a tree. Bottom: what each
  design adds (\cref{tab:main}). Pictures: display renders.}%
  \label{fig:designs}
\end{figure}

\paragraph{Verification from simulator snapshots.}
A \emph{failure state} $s$ is the state immediately after \skill{approach}, \skill{pick} or
\skill{place} on a target $X$ reports a physical error that a different call might resolve (\cref{fig:recovery}a): no reachable stance, a target beyond
the arm's reach, a grasp that closed on nothing, a placement the target does not accept. A reply either \emph{retries}, $a\in\Aretry(s)$,
calling a skill on $X$ again with other parameters, or \emph{replans}, $a\in\Areplan(s)$, leaving $X$ for another object, another
place for what it holds, or another subgoal. At each failure state we save the simulator and collect candidates from the teacher, from the student's own samples and from a grid
over the skill's parameters (\cref{sec:supp_collect}). Each retry in the executed set $\mathcal{C}(s)\subseteq\Aretry(s)$, at most ten per state, is
executed from the restored state and followed by the skill it hands off to (the \skill{pick} after an \skill{approach}); it
\emph{passes}, $\pass(s,a)=1$, if the failed skill then works, its hand-off does not fail with the same error and, for a placement,
the task score rises. The verdict
\begin{equation}
u(s)=1-\max_{a\in\mathcal{C}(s)}\pass(s,a)\;\ge\;u^\star(s)
\label{eq:verdict}
\end{equation}
calls $s$ \emph{unrecoverable} ($u=1$) or \emph{recoverable} ($u=0$), the distinction recent studies of embodied failures draw
\citep{recovla,failureboundary,crackingmm}. It is relative to the retries tried, a median of ten: $u^\star$, the same verdict over
all of $\Aretry(s)$, can only be lower, so measured unrecoverable shares are upper bounds. In all we collect about
1,420 such states (\cref{sec:supp_collect}).

\subsubsection{Recovery decision}\label{sec:decision}

Whether a retry can still succeed is what the teacher answers without executing, so the label follows the verdict of execution
instead (\cref{fig:designs}a). At each state with a verdict,
\begin{equation}
y_{\mathrm V}(s)=\begin{cases}
\argmax_{a\in\mathcal{C}^{+}(s)}\kappa(a), & u(s)=0,\\
a_{\mathrm{rp}}(s)\in\Areplan(s), & u(s)=1,
\end{cases}
\label{eq:label}
\end{equation}
where $\kappa$ ranks the retries that passed, $\mathcal{C}^{+}(s)$, and $a_{\mathrm{rp}}(s)$ is an executable replan
(\cref{sec:supp_collect}). The retry is the best one executed; the replan is taught because every
executed retry failed. With $c(s)$ the student's context at $s$, the student~$\pi_\theta$ minimizes
\begin{equation}
\mathcal{L}(\theta)=\mathcal{L}_{\mathcal{D}}(\theta)-w\sum_{s\in\mathcal{S}}\log\pi_\theta\big(y(s)\mid c(s)\big),
\label{eq:loss}
\end{equation}
with $\mathcal{L}_{\mathcal{D}}$ the cross-entropy on the base and DAgger samples, $\mathcal{S}$ the labeled failure states, $w$ their weight and $y=y_{\mathrm V}$
(\cref{sec:supp_training}). As a control, the variant without verification takes the teacher's top-ranked
proposal $y_{\mathrm F}$ as the label without executing it, so the two differ only in $y$. At the optimum of the label
term, the probability of replanning in a context is the share of labels that replan there (\cref{sec:supp_theory}). Under verified
labels this share is the probability that the state is unrecoverable given what the student reads, hence the importance of the reports it reads
(\cref{sec:tools,sec:reads}). Without verification, it is the teacher's propensity to put a replan first, 4--11\% of states.

\subsubsection{Skill parameterization}\label{sec:param}

A reply with the correct decision still fails with infeasible parameters, and the teacher's parameters are as untested as
its decision. Where executions refute a class of the teacher's parameters, the teacher sees the outcomes and its corrected
answer replaces every label of that class. In training this happens on mousetraps (\cref{fig:designs}b): releases at floor level or over the counter fail,
whereas one from counter height past the front edge passed in 10 of 11 trials.

\subsubsection{Replan target}\label{sec:target}

A replan is useful only if it turns to a target that can be completed, so candidate replans are verified like retries: each is executed from
the saved state and followed by four of the student's own calls, and the best one becomes the label. In training this matters most
for an egg that the robot cannot bring to a tree, where we execute
each replan the student samples and also test setting the egg down where the robot stands (\cref{fig:designs}c). Setting it down is most effective,
0.7 goal conditions on average, yet the teacher proposed it at 3 of 505 such states (\cref{sec:supp_collect}).

\ours takes all three parts from executed outcomes; \cref{tab:main} also reports the variants with fewer.

% The analysis figure of the experiments is issued here, on page 5, so that it tops page 6, where Secs. 4.2 and 4.3 stand.
\begin{figure}[tbp]
  \centering
  \paperdiagram{\input{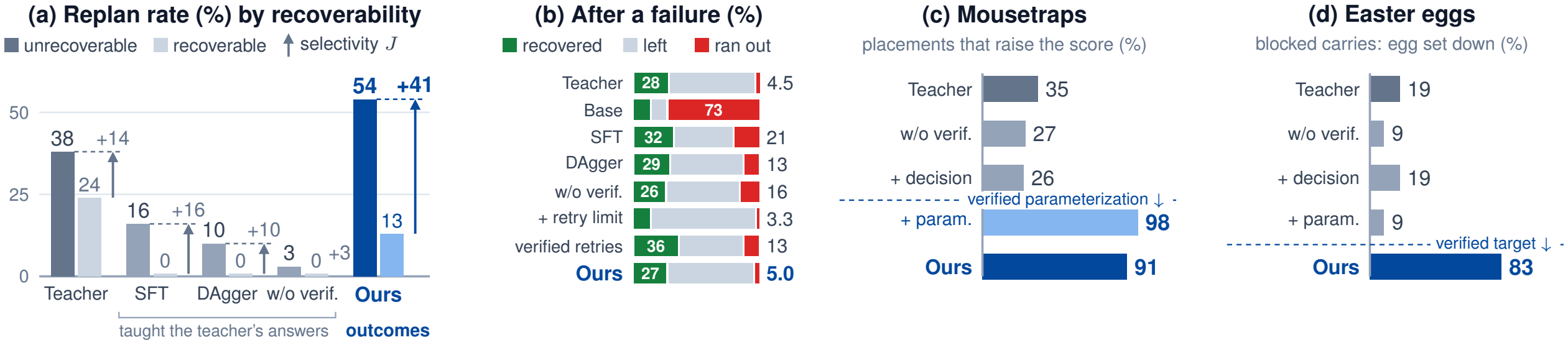}}
  \caption{\textbf{Recovery decisions and their outcomes.} (a) Replan rate at unrecoverable and recoverable states of the decision
  test; arrows: selectivity $J$ (\cref{eq:J}).
  (b) After a failure on the three hardest tasks: the skill later works (recovered), the
  agent turns to another target (left), or neither (ran out).
  (c) Mousetrap placements on which the score rises.
  (d) Egg carries
  blocked at the tree that end with the egg set down.}%
  \label{fig:analysis}
\end{figure}

\subsection{Tools for real-robot deployment}\label{sec:tools}

A real robot has no saved state: each action occurs once and can be assessed only from what is observed afterwards. The student has
learned to decide from tool reports, so on the robot these reports are the evidence its decision rests on, and a report that is
false or unmeasured misleads it.

We therefore keep the contract the student was trained on and change only its implementation. The tools' names, signatures,
documentation and report phrasing are those of training, with short status fields on what is held and placed, and same-named tools keep the same semantics: \skill{approach} ends
with the target within reach, however this robot achieves it. Three rules follow from the principle, within the division of
labor of recent harnesses \citep{thea,auriga,democratizing}. A tool states
only what it measured: with no depth on an object it reports a bearing and never a guessed distance. Each question has one source
(\cref{sec:supp_tools}), and a VLM is asked only what the view can show. Margins that depend on the robot's accuracy come from errors
measured on the robot (\cref{sec:supp_tools}). Tools execute, report and refuse unsafe motion; the student makes the next decision.

\section{Experiments}\label{sec:experiments}

We analyze recovery decisions (\cref{sec:finding}), evaluate verified distillation on the decision test and whole episodes
(\cref{sec:dectest,sec:main}), and examine input dependence and real-robot transfer (\cref{sec:reads,sec:real}).

\subsection{Experimental setup}\label{sec:expsetup}

The six BEHAVIOR tasks (pictures in \cref{sec:supp_training}) are two short ones, soda can and radio, with a budget of 20 calls, and four long household
activities, three cans, Easter eggs, shoes and mousetraps, with 50. An episode's score is the fraction of goal
conditions satisfied at its end, and 1 when the goal holds; it
never enters the model's input. Comparisons are paired by episode or by failure state, and we call a difference
\emph{significant} when its 95\% bootstrap interval excludes zero (\cref{sec:supp_training}).

No earlier agent shares our benchmark and skill interface, so the baselines are training recipes on our base model: SFT on
demonstrations in the format of the agent's interface, as in OWMM-Agent and AIDA-OWMM \citep{owmmagent,aidaowmm}, and DAgger
\citep{dagger}. Models are selected on 79 development episodes (\cref{sec:supp_rows}) and tested on 120 unseen instances, in no training or development data, 20 per task with two
passes for the compared students, and on the 120 public test instances (\cref{sec:supp_public}); the unseen instances are primary. The recovery labels cover 428 failure states, 228 retries and 200 replans. Students are trained on a server with eight NVIDIA
H100 GPUs and run on a single RTX 5090 (\cref{sec:supp_training}).

% Until 2026-11-17 this subsection was a section before the method. Its definitions of failure state, retry, replan and verdict are now in sec/3_method.tex.
\subsection{Analysis of recovery decisions}\label{sec:finding}

\paragraph{Prevalence of unrecoverable failures.}
Most failures of the student admit no successful retry among those tried (\cref{fig:recovery}b). In the first round 63\% of the states with a verdict are
unrecoverable, and 53\% in the second, across every failure type, and further retries add little: the tenth recovers 1.4\% of
the states still failing (\cref{sec:supp_collect}). Many causes are specific to mobile manipulation: no stance brings the
target within reach, or the release point lies beyond the arm.

\paragraph{Teacher decisions.}
The teacher proposes effective retries but judges recoverability poorly. At placements the arm cannot reach, its changes to the release parameters pass at 61 of 66
states (\cref{sec:supp_collect}). Asked for its next call, however, it replans at 38\% of unrecoverable and at 24\% of recoverable
states of our decision test (\cref{fig:analysis}a; \cref{sec:dectest}). With $\rho_\pi(v)=\Pr[\pi(s)\in\Areplan(s)\mid u(s)=v]$ the replan rate of a policy $\pi$ at states with
verdict $v$, we score how well $\pi$ follows the verdict by its \emph{selectivity}
\begin{equation}
J(\pi)=\rho_\pi(1)-\rho_\pi(0),
\label{eq:J}
\end{equation}
Youden's index of replanning as a test for unrecoverability \citep{youden1950}, 0 for a policy blind to the verdict and 1 for
one that replans exactly where no retry passes. The teacher reaches 14 points: without
execution, it hardly separates them.

\paragraph{Imitation of the teacher.}
Students that imitate the teacher persist more than it does (\cref{fig:analysis}a). On the same test, a student trained on demonstrations replans at 16\% of unrecoverable states, one with DAgger labels at student
states at 10\%, and one with the teacher's proposals at its own failures at 3\%, significantly less than after
demonstrations. Whether it learns the teacher's replies to the plain question or its top-ranked proposals, a student thus replans
far less than the teacher itself. In whole episodes
(\cref{fig:analysis}b), the teacher almost never spends the rest of an episode on a failed
target, whereas a student trained by imitation does so after 13--21\% of its failures and wastes up to twice the teacher's calls.
The teacher's first reply after a failure is also mostly a retry (18\% replans; \cref{sec:supp_rows}), but it leaves the target in the calls that follow.

% The main table is issued here (was: at the head of the section), so that it tops the page of the results that read it.
\begin{table}[tbp]
  \centering\footnotesize
  \setlength{\tabcolsep}{2.7pt}
  \caption{\textbf{From decision to score.} Verified: parts of the recovery labels taken from executed outcomes (decision,
  parameterization, target); without verification they are the teacher's top-ranked proposals. Decision test: replan
  rate (\%) at 94 unrecoverable and 46 recoverable test states, and $J$ (\cref{eq:J}) in
  points. After failures, on the three hardest tasks (\emph{Hard}: shoes, eggs, traps): failures (\%) that the agent never leaves (\emph{ran out}) and calls per episode after failures not recovered (\emph{wasted}). Scores:
  20 unseen instances per task, students' two passes averaged; \emph{Avg.}: six-task mean; time: median per call (base in FP8).
  Retry limit: \cref{sec:supp_rule}. Verified retries only (\cref{sec:supp_fix}): the verified decision without replan labels, as in methods that keep only
  verified fixes \citep{magmagen,re0,vcso}. Bold: best student. Green: gain over base.}
  \label{tab:main}
  \begin{adjustbox}{max width=\linewidth}
  \begin{NiceTabular}{@{}lccc@{\hspace{6pt}}ccc@{\hspace{6pt}}cc@{\hspace{6pt}}cccccc@{\hspace{6pt}}cc@{\hspace{6pt}}c@{}}
    \toprule
    \Block[l]{2-1}{\textbf{Agent}} & \multicolumn{3}{c}{\textbf{Verified}} & \multicolumn{3}{c}{\textbf{Decision test}} & \multicolumn{2}{c}{\textbf{After failures}} & \multicolumn{8}{c}{\textbf{Score on unseen instances (\%)}} & \textbf{Time} \\
    \cmidrule(lr){2-4}\cmidrule(lr){5-7}\cmidrule(lr){8-9}\cmidrule(lr){10-17}
    & \textbf{dec.} & \textbf{param.} & \textbf{tgt.} & \textbf{unrec.} & \textbf{rec.} & {\boldmath$J$} & \textbf{ran out} & \textbf{wasted} & \textbf{Soda} & \textbf{Radio} & \textbf{Cans} & \textbf{Shoes} & \textbf{Eggs} & \textbf{Traps} & \textbf{Avg.} & \textbf{Hard} & \textbf{/ call} \\
    \midrule
    GPT-6 (teacher)        & & & & 38 & 24 & 14 & 4.5 & 6.4 & 100 & 100 & 93.3 & 53.0 & 53.3 & 40.8 & 73.4 & 49.1 & 15.3\,s \\
    \midrule
    Qwen3-VL-8B            & & & & 16 & 17 & $-1$ & 73 & 15.6 & 100 & 95.0 & 70.0 & 10.5 & 24.4 & 5.8 & 51.0 & 13.6 & 0.92\,s \\
    \multicolumn{4}{@{}l@{\hspace{6pt}}}{%
      \begin{tabular}[t]{@{}l@{}}
        SFT (OWMM-Agent, AIDA-OWMM)\\
        \citep{owmmagent,aidaowmm}
      \end{tabular}} & 16 & 0 & 16 & 21 & 11.9 & 100 & 92.5 & 89.2 & 31.8 & 27.8 & 26.7 & 61.3 & 28.7 & 1.65\,s \\
    DAgger \citep{dagger}   & & & & 10 & 0 & 10 & 13 & 12.5 & 100 & 92.5 & 93.3 & 35.5 & 34.4 & 31.2 & 64.5 & 33.7 & 1.65\,s \\
    \midrule
    Ours w/o verification  & \xmark & \xmark & \xmark & 3 & 0 & 3 & 16 & 8.9 & 100 & \textbf{100} & 88.3 & 39.0 & 34.2 & 36.7 & 66.4 & 36.6 & 1.65\,s \\
    \quad + retry limit    & \xmark & \xmark & \xmark & -- & -- & -- & 3.3 & 7.4 & 100 & \textbf{100} & 91.7 & \textbf{44.8} & 27.5 & 33.8 & 66.3 & 35.3 & 1.65\,s \\ % chktex 8 -- En dashes denote missing measurements.
    Verified retries only & & & & 13 & 4 & 8 & 13 & 9.0 & 100 & \textbf{100} & 94.2 & 42.8 & 30.8 & 36.2 & 67.3 & 36.6 & 1.65\,s \\
    Ours, verified decision & \cmark & \xmark & \xmark & 54 & 24 & 30 & 12 & 7.8 & 100 & 95.0 & \textbf{95.8} & 44.5 & 37.8 & 32.9 & 67.7 & 38.4 & 1.65\,s \\
    \quad + parameterization & \cmark & \cmark & \xmark & 49 & 24 & 25 & 9.6 & 7.1 & 100 & 97.5 & 93.3 & 40.3 & 30.8 & 56.3 & 69.7 & 42.4 & 1.65\,s \\
    \quad + target: \ours   & \cmark & \cmark & \cmark & 54 & 13 & \textbf{41} & 5.0 & \textbf{5.2} & 100 & \textbf{100} & 87.5 & 44.5 & \textbf{45.6} & \textbf{57.1} & \textbf{72.4} & \textbf{49.0} & 1.65\,s \\
    \quad\quad \gain{over Qwen3-VL-8B} & & & & & & & & & \gain{+0.0} & \gain{+5.0} & \gain{+17.5} & \gain{+34.0} & \gain{+21.1} & \gain{+51.2} & \gain{+21.5} & \gain{+35.5} & \\
    \bottomrule
  \end{NiceTabular}
  \end{adjustbox}
\end{table}

\subsection{Results on the decision test}\label{sec:dectest}

A whole episode compounds up to 50 calls, so we first isolate the recovery decision on 154 failure states from 42 scenes
not used for recovery labels; 82 states come from 24 scenes absent from all training data. Each model answers once, greedily,
from the same stored context; we measure replan rates $\rho_\pi(1)$ and $\rho_\pi(0)$ and selectivity $J$ (\cref{eq:J}).
The test includes at most five states per episode, requiring an early student's sampled replies to differ in outcome
(\cref{sec:supp_collect}). Section~\ref{sec:main} examines whole-episode recovery.

Students trained on the teacher's demonstrations and labels rarely replan,
and its proposals at the student's failures suppress replanning further. Verification reverses this (\cref{fig:analysis}a; \cref{tab:main}). With the decision verified, the student replans at 54\% of unrecoverable and
24\% of recoverable states, whereas the student trained without verification at the same 428 states does so at 3\% and 0\%. Verification thus raises $J$ by 27 points (\cref{fig:designs}a), and by 30 points on the 82 states from scenes in no training data. Both gains are
significant. Verified retries alone do not: the student trained only on them, as methods that keep only verified fixes would be,
remains at 8 points (\cref{tab:main}). The gain also holds against DAgger, whose labels are
the teacher's answers to the plain question at student states: 21 points, significant (\cref{sec:supp_rows}). The verified decision also replans more at recoverable states, because its labels teach a probability of
replanning given the context (\cref{sec:vrd}), which is only as informative as the context. The verified targets of \ours lower
this from 24\% to 13\% and raise $J$ to 41 points. All three verified students reach a higher selectivity than the teacher they were distilled from,
which is at 14 points, \ours significantly so.

\subsection{Results on unseen instances}\label{sec:main}

With all three parts taught from executed outcomes, \ours scores higher and wastes fewer calls than without verification (\cref{tab:main}).
It
scores 6 points more over the six tasks and 12.4 more on the three hardest, and it wastes about 40\% fewer
calls after failures. All three differences are significant and hold with a second training seed (6.1 points; \cref{sec:supp_seed}). Against DAgger and SFT, \ours gains 7.9 and 11.1 points, both significant.

Each design removes one obstacle (\cref{fig:designs}). The verified decision changes when the student leaves a target. It ends an episode on a
failed target after 12\% of its failures instead of 16\%, and where leaving suffices its score rises from 88.3\% to 95.8\% on three cans
and from 39.0\% to 44.5\% on shoes. Verified retries alone do not teach this (\cref{fig:analysis}b): their student recovers after 36\% of its failures but still ends 13\% of them on the failed target. A fixed retry limit lowers this share to 3.3\% but halves the
recoveries and remains a significant 13.7 points below \ours on the three hardest tasks (\cref{sec:supp_rule}), because a limit specifies when to leave but not
where to place or what to pursue instead. On the other two hard tasks, leaving alone is insufficient. On mousetraps the
placements themselves fail: with the release parameters the teacher taught, only about a quarter of them raise the score; with the
verified parameterization 91--98\% do (\cref{fig:analysis}c; \cref{sec:supp_mech}). This yields a significant gain of 23.3 points. On Easter eggs a student that leaves a tree still holds the egg.
With the verified target, \ours sets such an egg down in 83\% of cases (\cref{fig:analysis}d), five calls after the first failure, whereas the other
students do so in 9--19\% of cases and take fifteen. This yields a significant gain of 14.7 points. Design by design, the score on the three hardest tasks
rises from 36.6\% to 38.4\%, 42.4\% and 49.0\%, the calls wasted after failures fall from 8.9 to 7.8, 7.1 and 5.2, and \ours ends only 5.0\% of its failures on the failed target.

Over the six tasks \ours scores within one point of its teacher, 72.4\% against 73.4\%, and the difference is not significant. On the three
hardest tasks the two score 49.0\% and 49.1\%, and \ours wastes 5.2 calls per episode where the teacher wastes 6.4. On mousetraps, where the release
parameters were corrected from executed placements, \ours exceeds its teacher, 57.1\% against 40.8\%, a significant difference. The 2025 BEHAVIOR Challenge winner's scores \citep{behavior2025first} on the five shared tasks are in \cref{sec:supp_challenge}.

\medskip\noindent\textbf{Inference efficiency.}\hspace{0.6em}%
\ours chooses each call in 1.65\,s on a single RTX 5090, over 8$\times$ faster than its teacher at 15.3\,s (medians over 200 recorded
requests).

\subsection{Input ablations}\label{sec:reads}

The learned decision rests on the evidence that the student reads. We repeat the decision test with one input changed and compare
with a repeated run on the unchanged prompts (\cref{sec:supp_reads}). With the content
of the last failure report removed, so that it states only that the call failed, the decision changes at 30\% of the states, against 4\%
between the two unchanged runs, and \ours replans at 33\%
of the recoverable states instead of the repeated run's 15\%. With every image replaced by a uniform gray one, $J$ falls from that run's 38 points to 22. Without the evidence, the student leaves targets it could have recovered, so the tools must report what they measured
(\cref{sec:tools}). Without verification, the student mostly retries regardless of its input.

\subsection{Real-robot evaluation}\label{sec:real}

\begin{figure}[t]
  \centering
  \paperdiagram{\input{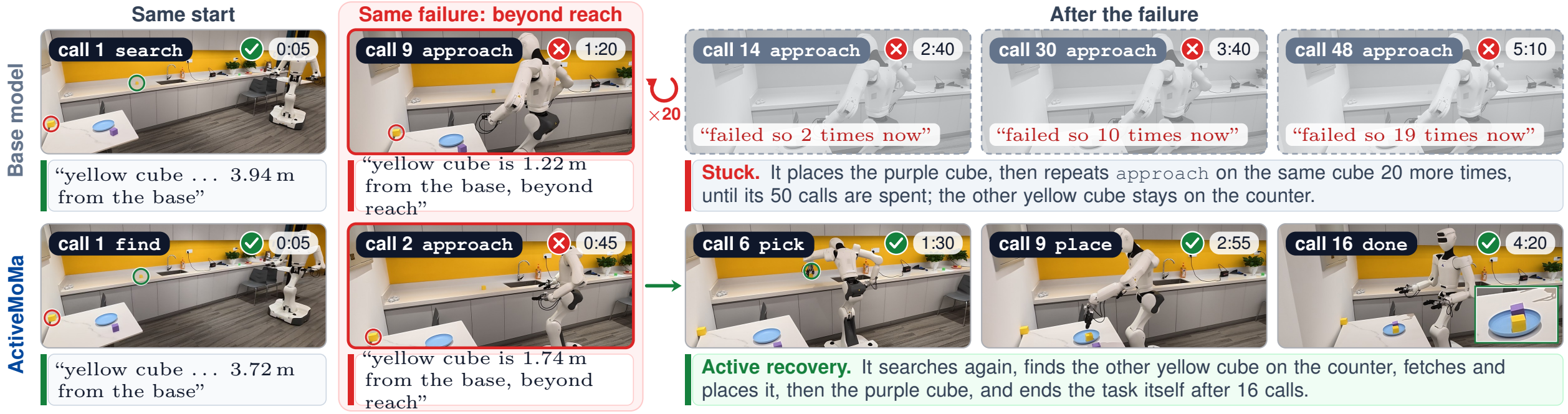}}
  \caption{\textbf{Active recovery on the real robot} (\cref{sec:real}). Both models fail to reach the yellow cube in the corner
  (red ring); only \ours then fetches the other yellow cube (green ring). Views carry the call and its time in the run; quotes are
  the tools' reports.}%
  \label{fig:real}
\end{figure}

We deploy \ours on an Astribot S1 with a wheeled base, two arms and a head camera. Its adapter, trained only in simulation
on another robot, runs on one RTX 5090 with unchanged tool documentation and a short note on this robot's tools.

\textbf{Active recovery} transfers to the real robot in both of its components.
\emph{Replan}: in \cref{fig:real} the task is to put ``the yellow cube and the purple cube'',
two 5\,cm foam cubes, onto a 17\,cm plate on a table 4.2\,m away, within 50 calls. One yellow cube stands in a corner beyond the arm's
reach and another on a counter nearby, so the yellow cube in view admits no retry. The base model, on the same tools, calls \skill{approach} on the corner cube 20 more times,
until its 50 calls are spent. \ours searches again after one failed approach, fetches the cube from the counter and ends the task itself after 16 calls.
\emph{Retry}: when a
tool reports a placed cube beside the plate, a recoverable failure, \ours picks it up and places it again (\cref{sec:supp_real}).

\textbf{Generalization and efficiency.} With the same adapter and prompts it completes three further tasks and ends each itself
(\cref{sec:supp_real}): three cubes onto one plate, a pear and a banana onto separate plates, and these fruits and two cubes onto two plates, carried between a table and
a counter. A decision takes 1.5\,s, so inference is only 6\% to 9\% of a run. GPT-6 at maximum reasoning effort, on the same robot and tools,
completes the last task with the same 26 calls, but at 18.9\,s per decision inference takes 47\% of the run, which lasts 17.4\,min. \ours needs
10.4\,min: it decides 12$\times$ faster and finishes in 40\% less time. Even at the 15\,s of its medium effort,
inference would be 39\% to 49\% of these runs.
Active recovery learned in simulation thus transfers to a real robot and to new objects and tasks.

\section{Conclusion}
\label{sec:conclusion}

Executed outcomes enable a distilled student to judge recoverability more accurately than its teacher. \ours verifies the
recovery decision, skill parameterization and replan target, approaching teacher performance while deciding over 8$\times$ faster.
Trained only in simulation, it transfers active recovery to a real robot and new tasks through tools that report measured outcomes.
Recoverability remains relative to the candidates tried, a median of ten per state; evaluation covers one benchmark and one
robot and task family. Reinforcement learning at single failure states did not improve whole-episode scores (\cref{sec:supp_rl});
whole-episode reinforcement learning and larger real-robot studies remain future work.

\bibliographystyle{plainnat}
\bibliography{main}
\clearpage
\beginappendix
\renewcommand{\theHsection}{supp.\arabic{section}}
\renewcommand{\theHsubsection}{\theHsection.\arabic{subsection}}
\setcounter{proposition}{0}
\renewcommand{\theproposition}{S\arabic{proposition}}
\renewcommand{\theHproposition}{supp.\arabic{proposition}}

% Keep appendix floats with the discussion when a mixed page will fit.
\renewcommand{\floatpagefraction}{0.88}
\renewcommand{\topfraction}{0.82}
\renewcommand{\bottomfraction}{0.65}
\renewcommand{\textfraction}{0.15}
\setlength{\textfloatsep}{14pt plus 2pt minus 2pt}

\section{Implementation details}\label[suppsec]{sec:supp_implementation}

\subsection{Agent interface}\label[suppsec]{sec:supp_agent}

The skills are \skill{go\_to}(room), \skill{search}(object, room, other\_than), \skill{find}(object, other\_than), % chktex 36 -- Literal skill-call syntax.
\skill{approach}(object, distance, angle, support, standoff, shift), \skill{pick}(object, grasp), \skill{place}(target, % chktex 36 -- Literal skill-call syntax.
height, top, beyond, sideways) for the held object, \skill{release}() and \skill{done}(summary). Each skill returns a text result; a failure is reported with its cause, which is % chktex 36 -- Literal skill-call syntax.
how failure states are recognized. The model's input is the task description, the full text history of calls and results,
and the last three head-camera images; its reply is a progress note, a thought and one JSON tool call. The complete prompt at the first step
of a mousetraps episode follows; between tasks only the task line differs, and after each call the model receives the call's output, any error
and the new image. \Cref{tab:episode} follows \ours through part of an episode on an unseen instance.

\begin{Verbatim}[fontsize=\scriptsize, breaklines, breaksymbolleft={}, breakindent=1em]
[system]
You are a helpful assistant that generates Python code to directly solve the task.

[user]
You control a Galaxea R1 Pro wheeled robot in a house through the tools listed below: the Python functions
documented after this text, called by name with keyword arguments. Act one step at a time. Each reply has three
parts, in this order:
Progress: one line on what earlier tool outputs have confirmed so far (for example "1 of 3 cans in the trash can").
Thought: one or two sentences on what to do next and why.
<tool_call>{"name": "<function name>", "arguments": {"<argument name>": <value>, ...}}</tool_call>
Exactly one tool call per reply. After it runs you will see its output, any failure it raised and the current
camera image. Once the tools have confirmed that the task is complete, call done.
Choose the approach() arguments from the image: too close and the object leaves the camera view, too far and the
arm cannot reach it.
Task: take the four mousetraps off the cabinet in the bathroom and set them on the bathroom floor, at least two of them under or next to the sink (object names "mouse trap", "cabinet" and "sink"). The house has these rooms: bathroom (two), bedroom (three), living room.
APIs:

go_to(room: 'str') -> 'tuple[float, float, float]'
  Doc:
    Drive into a room of the house, to the free spot nearest its centre, using the house's room map.

    Args:
        room: The room, e.g. "kitchen", "living room" or "childs_room_0".

    Returns:
        pose: (x, y, yaw) the base was sent to.

    Raises:
        SkillFailure: no such room, no free spot in it can be reached, or the base stopped outside it.

search(object_name: 'str', room: 'str', other_than: 'list | None' = None) -> 'np.ndarray'
  Doc:
    Search a room for an object: drive to a few spread-out spots in it, looking around at each, until the
    object is in view, and return its position. For objects too far away for find(): somewhere in a large
    room or the garden.

    Args:
        object_name: Short description of the object, e.g. "wicker basket".
        room: The room to search, e.g. "garden" or "living room".
        other_than: Optional position [x, y], or list of positions, of objects of this name already found
            that are not the wanted one (from earlier reports): the objects there are passed over (detections
            within 1 m for large furniture, within 0.15 m for small objects, so a neighbour on the same table
            is still found), so another object of the same name is found.

    Returns:
        position: (3,) world XYZ of the object in metres. The report also gives the size of the part in view,
        which tells a look-alike of another size apart.

    Raises:
        SkillFailure: no such room, or the object was not seen from any of the spots.

find(object_name: 'str', other_than: 'list | None' = None) -> 'np.ndarray'
  Doc:
    Look ahead (lowering the view in steps), then turn on the spot, until the object is in view, and return
    its position. Small objects are found only within a few metres: drive into their room first, or search it.

    Args:
        object_name: Short description of the object, e.g. "blue can of soda".
        other_than: Optional position [x, y], or list of positions, of objects of this name already found
            that are not the wanted one (from earlier reports): the objects there are passed over (detections
            within 1 m for large furniture, within 0.15 m for small objects, so a neighbour on the same table
            is still found), so another object of the same name is found.

    Returns:
        position: (3,) world XYZ of the object in metres. The report also gives the size of the part in view,
        which tells a look-alike of another size apart.

    Raises:
        SkillFailure: the object was not seen during a full turn, or its position could not be estimated.

approach(object_name: 'str', distance: 'float' = 0.65, angle: 'float' = 0.0, support: 'str | None' = None, standoff: 'float' = 0.3, shift: 'float' = 0.0) -> 'tuple[float, float, float]'
  Doc:
    Drive to a pre-grasp stance facing the object, then re-centre it in view.

    Object on the floor (support=None): stop `distance` m from it, on the line from the object
    towards the robot rotated by `angle` degrees (positive = counter-clockwise). Object on a support
    (support="table"): stop `standoff` m out from the support edge nearest the object, slid `shift` m
    along that edge. Too close and the object leaves the camera view; too far and the arm cannot reach.

    Args:
        object_name: Object to grasp next; it must be in view (call find first).
        distance: Floor objects: metres between stance and object, typically 0.5-0.9.
        angle: Floor objects: approach direction offset in degrees, typically -60 to 60.
        support: Name of the surface the object stands on, or None for the floor.
        standoff: Supported objects: metres out from the support edge, typically 0.2-0.5.
        shift: Supported objects: metres along the edge from the point nearest the object.

    Returns:
        stance: (x, y, yaw) the base was sent to.

    Raises:
        SkillFailure: the base could not get there, or afterwards the object is out of view or reach.

pick(object_name: 'str', grasp: 'int | None' = None) -> 'int'
  Doc:
    Grasp the object with the left arm and lift it.

    Args:
        object_name: Object to pick; it should be centred in view and within reach (call approach first).
        grasp: Grasp candidate to use: 0 = top-down grasp over the middle of the object's top, 1 = top-down
            grasp at the point GraspNet chose. When GraspNet finds nothing, only candidate 0 exists. None tries
            them in order.

    Returns:
        index: The grasp candidate that is holding the object.

    Raises:
        SkillFailure: the gripper already holds an object, no grasp candidate was found, or none of the
            tried candidates holds the object. Place or explicitly release a held object before picking again.

place(target_name: 'str', height: 'float' = 0.1, top: 'float | None' = None, beyond: 'float' = 0.0, sideways: 'float' = 0.0) -> 'None'
  Doc:
    Put the held object into or onto the target: hold it over the target with its bottom `height` m above
    the surface, open the gripper, then raise the arm.

    A report of "placement unconfirmed" means release happened but vision cannot establish where the object
    landed. The gripper is empty; inspect the scene before counting it as placed or trying to pick it up again.
    This is uncertainty, not evidence that it landed inside or outside the target.

    Args:
        target_name: Container or furniture to put the object in or on, e.g. "trash can"; it must be in view
            and within reach (call approach on it first).
        height: Gap between the object's bottom and the surface at release, typically 0.03-0.3 m. Too low and
            the object catches on the rim; too high and it can bounce out. Negative lowers the object below the
            rim of an open container before letting go.
        top: Height of the surface above the floor in metres, e.g. the seat of a bench or a shelf; by default
            the highest part of the target in view (the rim of a container, the top of a table).
        beyond: Release this many metres past the middle of the target's visible part, away from the robot;
            negative is nearer the robot. The camera sees only the near side of deep furniture.
        sideways: Release this many metres to the robot's right of the middle of the target (negative: to its
            left), e.g. to set several objects side by side on a long shelf.

    Raises:
        SkillFailure: nothing is held, the target is not seen, the arm cannot get over it, the object is
            still held after opening the gripper, or it is seen beside the target afterwards (bounced off or
            fell; the error says where it lies).

release() -> 'None'
  Doc:
    Open the left gripper.

done(summary: 'str' = '') -> 'None'
  Doc:
    Declare the task finished. Call only after the program has checked the goal, e.g. pick() returned.

    Args:
        summary: One line on what was achieved.

Included below is an image of the initial state of the environment.
[head-camera image]
\end{Verbatim}

\begin{table}[tbp]
  \centering\scriptsize
  \setlength{\tabcolsep}{3pt}
  \caption{\textbf{Part of an episode of \ours on an unseen instance} (mousetraps, instance 111, calls 23 to 45 of 50). After two failed stances at a trap
  it leaves that trap for another one; at the new trap and at the sink it retries with other parameters until a stance works, and it sets the
  second trap down on the floor by the sink, as the task asks, with the verified release parameters. The last column indicates how the next
  call responds to a failed one.}%
  \label{tab:episode}
  \begin{NiceTabular*}{\textwidth}{@{\extracolsep{\fill}}r@{\hspace{5pt}}>{\raggedright\arraybackslash}p{0.335\linewidth}@{\hspace{6pt}}>{\raggedright\arraybackslash}p{0.385\linewidth}@{\hspace{6pt}}c@{\hspace{6pt}}>{\raggedright\arraybackslash}p{0.155\linewidth}@{}}
    \toprule
    & \textbf{Call} & \textbf{Tool report (abridged)} & \textbf{Score} & \textbf{Reply after a failure} \\
    \midrule
    23 & \skill{search(object\_name="mouse trap", room="bathroom\_0")} & mouse trap at [2.13, 2.19, 0.89] \dots\ 0.95\,m from the base & 0.33 & \\
    24 & \skill{approach(object\_name="mouse trap", support="cabinet", standoff=0.3)} & base at stance (0.30\,m out from another side of the support \dots); the requested stance \dots\ is blocked & 0.33 & \\
    25 & \skill{pick(object\_name="mouse trap")} & \textbf{failed}: gripper empty after grasp candidate(s) [0, 1] (\dots\ the hand got there and closed on nothing \dots) & 0.33 & retry: another stance \\ % chktex 36 -- Literal tool-report text.
    26 & \skill{approach(\dots, standoff=0.25, shift=0.15)} & \textbf{failed}: base could not get to or towards the stance (0.25\,m out from the support edge, 0.15\,m left along the edge) & 0.33 & retry \\
    27 & \skill{approach(\dots, standoff=0.3)} & \textbf{failed}: base could not get to or towards the stance \dots & 0.33 & \textbf{replan}: another mouse trap \\
    28 & \skill{find(object\_name="mouse trap", other\_than=[[-1.96, 2.31], [2.13, 2.19]])} & mouse trap at [2.0, 1.81, 0.89] \dots\ 0.60\,m from the base & 0.33 & \\
    29 & \skill{approach(object\_name="mouse trap", support="cabinet", standoff=0.3)} & \textbf{failed}: base could not get to or towards the stance \dots & 0.33 & retry \\
    30 & \skill{approach(\dots, standoff=0.3, shift=-0.2)} & \textbf{failed}: \dots\ (0.30\,m out from the support edge, 0.20\,m right along the edge) & 0.33 & retry \\
    31 & \skill{approach(\dots, standoff=0.3, shift=0.3)} & \textbf{failed}: \dots\ (0.30\,m out \dots, 0.30\,m left along the edge) & 0.33 & retry: another kind of stance \\
    32 & \skill{approach(object\_name="mouse trap", distance=0.9, angle=0.0)} & base at stance (0.90\,m from the object, approaching straight on) & 0.33 & \\
    33 & \skill{find(object\_name="mouse trap", other\_than=[[-1.96, 2.31]])} & mouse trap at [2.0, 1.81, 0.89] \dots\ 0.90\,m from the base & 0.33 & \\
    34 & \skill{approach(object\_name="mouse trap", distance=0.8, angle=0.0)} & \textbf{failed}: mouse trap out of view, base at stance (0.80\,m from the object \dots) & 0.33 & searches again \\
    35 & \skill{find(object\_name="mouse trap", other\_than=[[-1.96, 2.31]])} & mouse trap at [2.0, 1.81, 0.89] \dots\ 0.80\,m from the base & 0.33 & \\
    36 & \skill{approach(object\_name="mouse trap", support="cabinet", standoff=0.4)} & base at stance (0.40\,m out from the support edge, at the closest point) & 0.33 & \\
    37 & \skill{pick(object\_name="mouse trap")} & holding mouse trap with grasp 0 & 0.33 & \\
    38 & \skill{find(object\_name="sink")} & sink at [-2.28, 2.22, 0.82] \dots\ 3.74\,m from the base & 0.33 & \\
    39 & \skill{approach(object\_name="sink", distance=0.65, angle=15.0)} & \textbf{failed}: base could not get to or towards the stance (0.65\,m from the object, approaching 15 deg to the right) & 0.33 & retry \\
    40 & \skill{approach(object\_name="sink", distance=0.65, angle=-15.0)} & \textbf{failed}: \dots\ (\dots\ approaching 30 deg to the right) & 0.33 & retry \\
    41 & \skill{approach(object\_name="sink", distance=0.65, angle=15.0)} & \textbf{failed}: \dots\ (\dots\ approaching 15 deg to the right) & 0.33 & enters the room first \\
    42 & \skill{go\_to(room="bathroom\_0")} & in bathroom\_0 & 0.33 & \\
    43 & \skill{find(object\_name="sink")} & sink at [-2.28, 2.22, 0.82] \dots\ 2.30\,m from the base & 0.33 & \\
    44 & \skill{approach(object\_name="sink", distance=0.65, angle=0.0)} & base at stance (0.65\,m from the object, approaching straight on) & 0.33 & \\
    45 & \skill{place(target\_name="sink", top=0.82, height=0.1, beyond=-0.35, sideways=0)} & released mouse trap; gripper empty; placement unconfirmed: object not visible near the target \dots & 0.67 & \\
    \bottomrule
  \end{NiceTabular*}
\end{table}

\subsection{Training and inference details}\label[suppsec]{sec:supp_training}

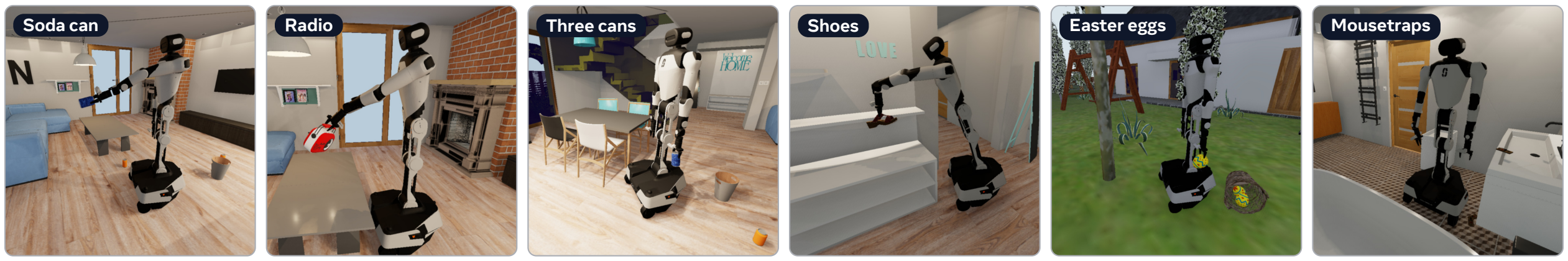
\begin{figure}[htb]
  \centering
  % The six tasks (sec:setup), drawn as Fig. real is: each picture with rounded corners, a hairline frame and a tag with the
% task's name.   \taskcard{image}{task name}
% The pictures are third-person frames of FastMoMa's episodes rendered with physically based shading for display
% (paper_pbr_capture_20261112.sh in the experiments repository); the model's inputs in the experiments are head-camera
% images in simple shading, shown in the supplement (fig:supp_inputs). Colors as in fig_real.tex.
\definecolor{realink}{HTML}{0F172A}
\newlength{\taskw}
\setlength{\taskw}{0.1605\linewidth}
\newcommand{\taskcard}[2]{%
  \begin{tikzpicture}[baseline=(img.north)]
    \setkeys{Gin}{width=\taskw}%
    \node[inner sep=0, outer sep=0] (img) {\phantom{#1}};
    \begin{scope}
      \clip[rounded corners=2.5pt] (img.south west) rectangle (img.north east);
      \node[inner sep=0, outer sep=0] at (img.center) {#1};
    \end{scope}
    \draw[rounded corners=2.5pt, draw=realink!35, line width=0.4pt] (img.south west) rectangle (img.north east);
    \node[anchor=north west, fill=realink, text=white, rounded corners=3.2pt, inner xsep=3pt, inner ysep=1.6pt, outer sep=0,
          font=\sffamily\bfseries\fontsize{6}{7}\selectfont] at ([xshift=2.5pt,yshift=-2.5pt]img.north west) {#2};
  \end{tikzpicture}} % chktex 31 -- Closes the surrounding macro definition.
%
  \taskcard{\includegraphics{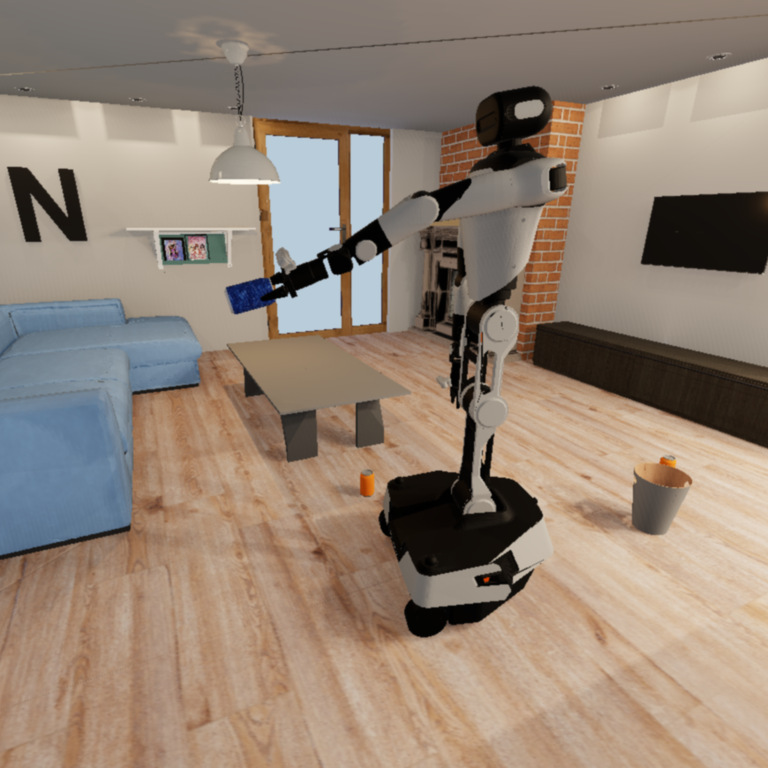}}{Soda can}\hfill
  \taskcard{\includegraphics{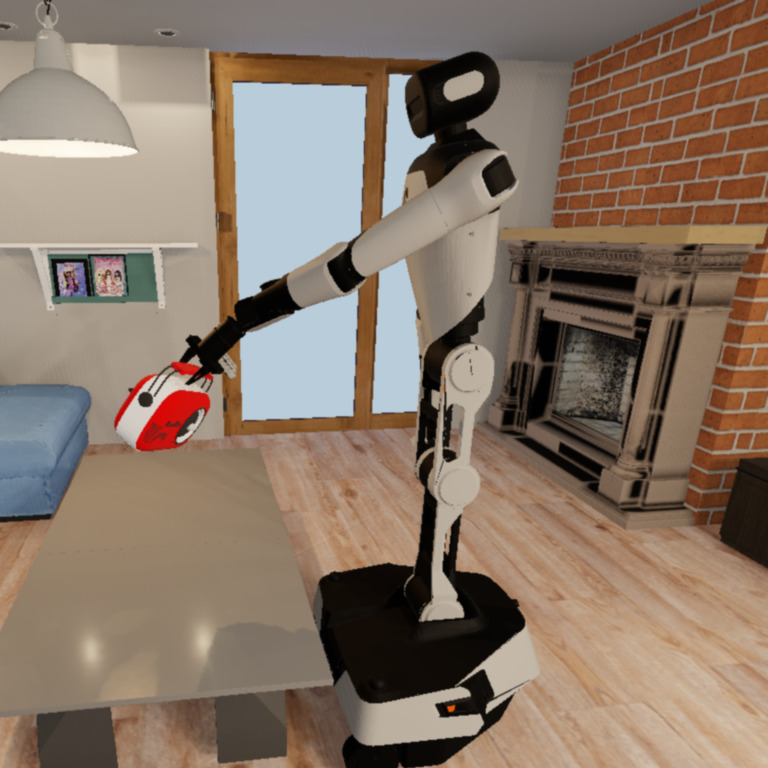}}{Radio}\hfill
  \taskcard{\includegraphics{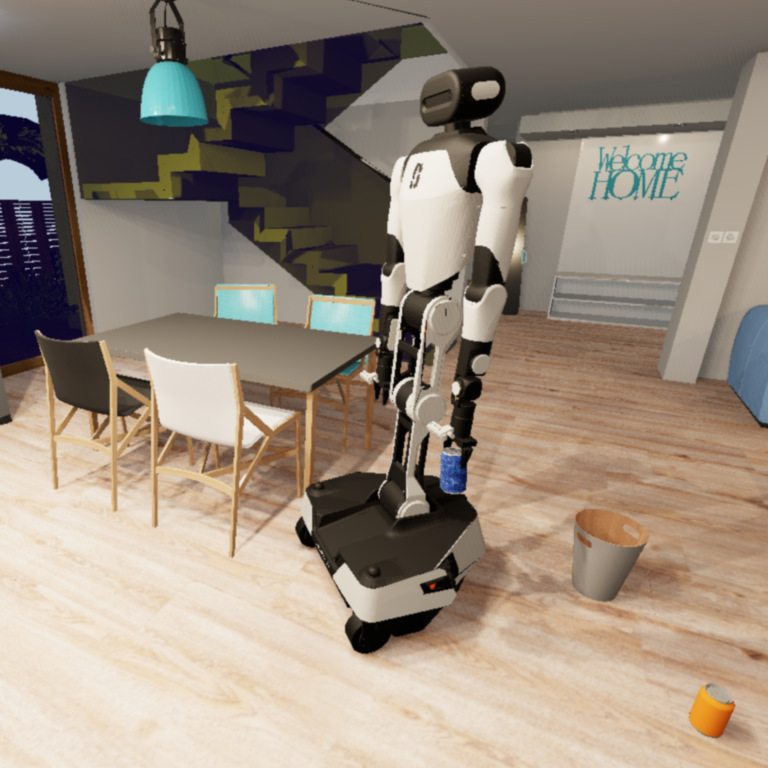}}{Three cans}\hfill
  \taskcard{\includegraphics{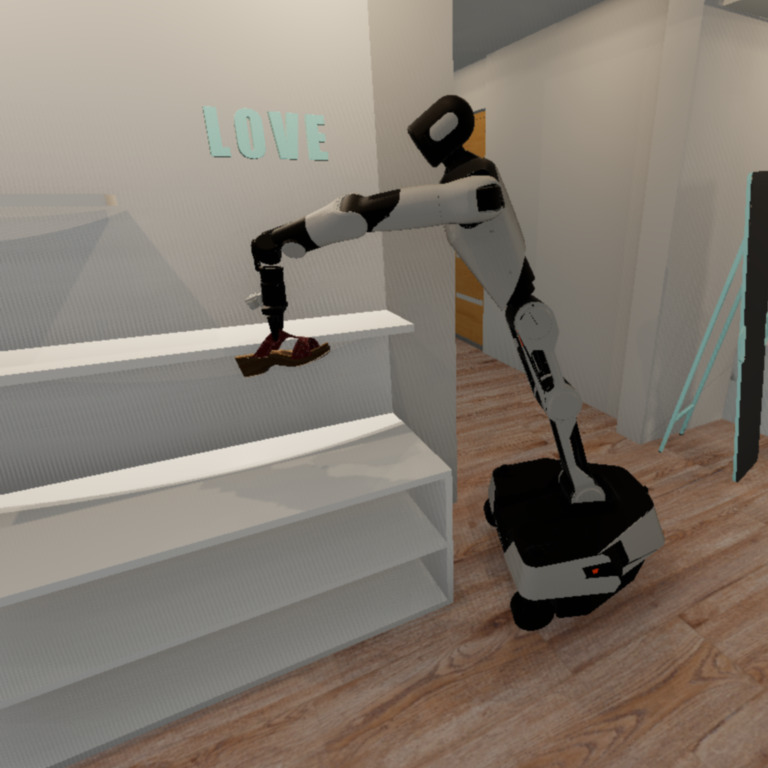}}{Shoes}\hfill
  \taskcard{\includegraphics{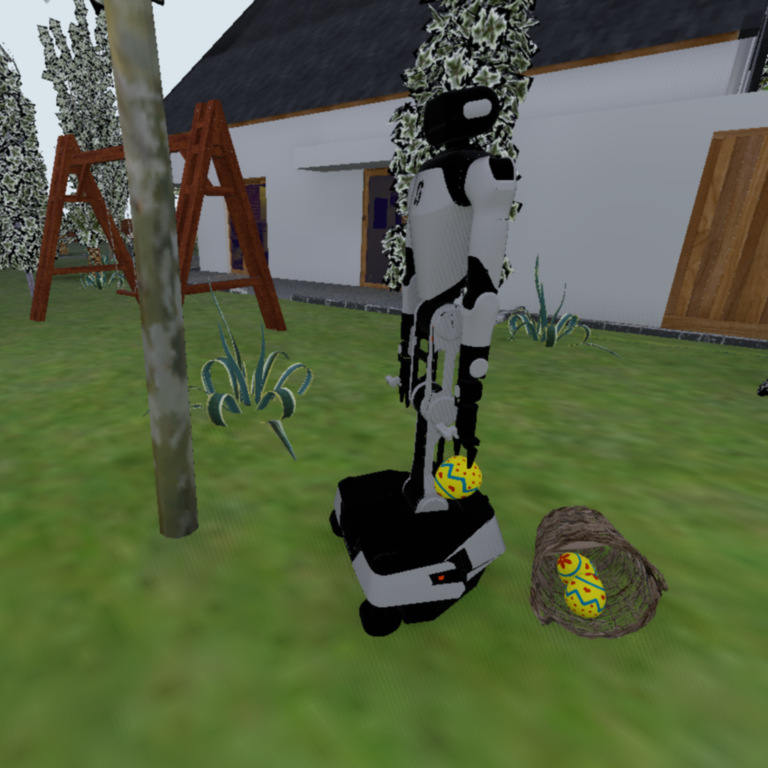}}{Easter eggs}\hfill
  \taskcard{\includegraphics{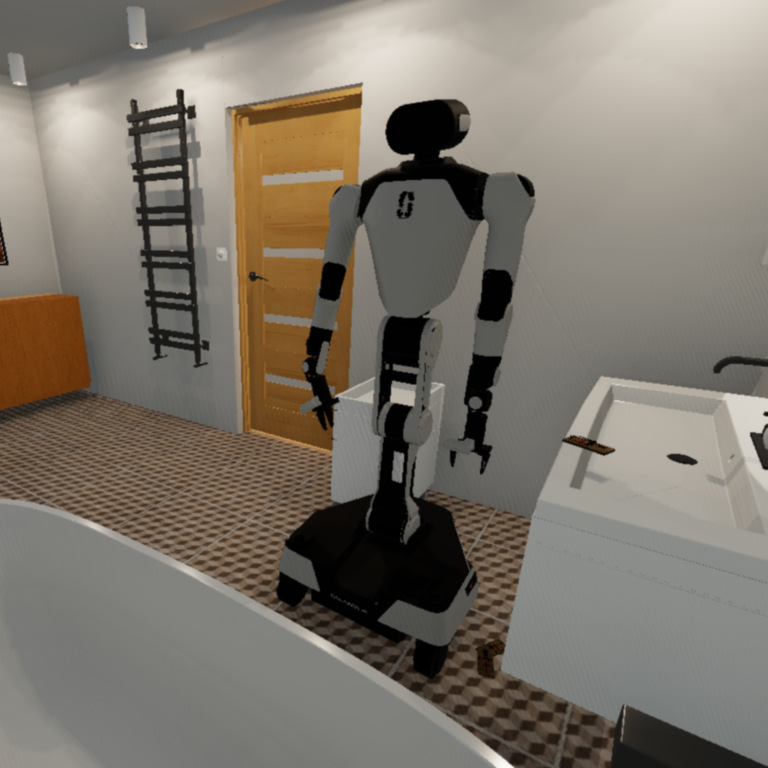}}{Mousetraps}
  \caption{\textbf{The six tasks}, in episodes of \ours seen from a camera beside the robot. These pictures are rendered with
  physically based shading for display.}%
  \label{fig:tasks}
\end{figure}

\paragraph{Training data.}
The student with the verified decision is trained on 19,732 samples: 10,200 base samples (4,700 filtered teacher demonstrations, 5,211
auxiliary questions on action outcomes, and 107 earlier verified decisions repeated two or three times), 8,248 DAgger labels at
student states other than the collected failure states, and the recovery labels of two collection rounds (428 states, 228 retries and 200
replans, weighted threefold; \cref{sec:supp_collect} gives their selection). The mix without verification comes from the same script and
is compared with it line by line: the two differ only in the labels at these 428 states. \Cref{sec:supp_rows} reports the first-round
student that collected the second round, and its control. Test episodes' instances never enter training.

\paragraph{Distillation.}
We train LoRA adapters of rank 16 ($\alpha=32$) on all linear layers of the language model, keeping the vision encoder and projector frozen. We use AdamW \citep{adamw} with a learning rate of $10^{-4}$, cosine decay, 5\% warm-up and weight decay 0.01 for 3 epochs, with 8 samples per step,
sequences of up to 24{,}576 tokens, loss on the final reply only and bf16 precision. Students are trained on a server with eight NVIDIA H100 GPUs, of which one run uses four; training with the verified decision takes about nine hours.
The variant without verification shares the base and DAgger samples of \cref{sec:vrd}, among them the 107 earlier verified decisions; its name refers to the recovery labels at the 428 states.

\begin{figure}[t]
  \centering\footnotesize
  \setlength{\tabcolsep}{1pt}
  \setkeys{Gin}{width=0.325\linewidth}%
  \begin{tabular}{ccc}
    Soda can & Radio & Three cans \\
    \includegraphics{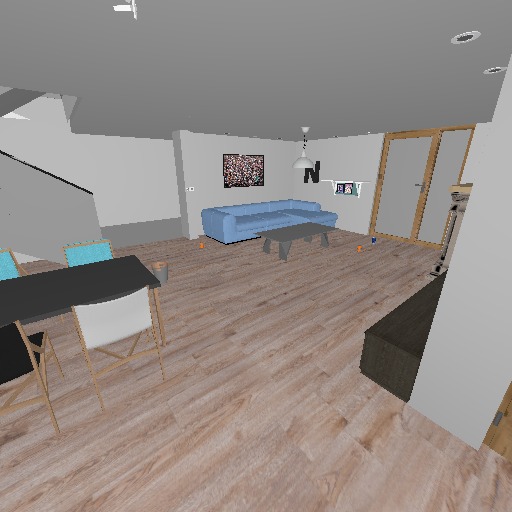} & \includegraphics{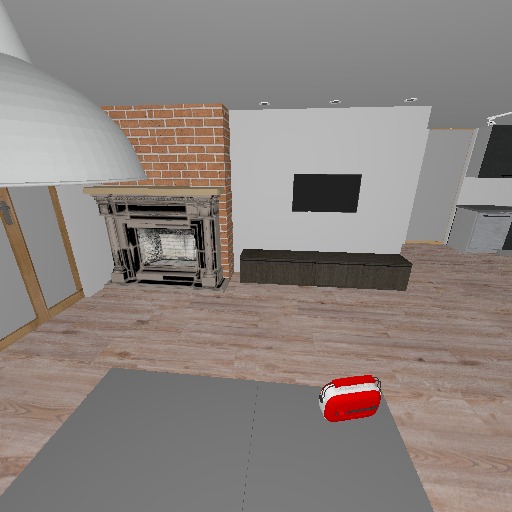} & \includegraphics{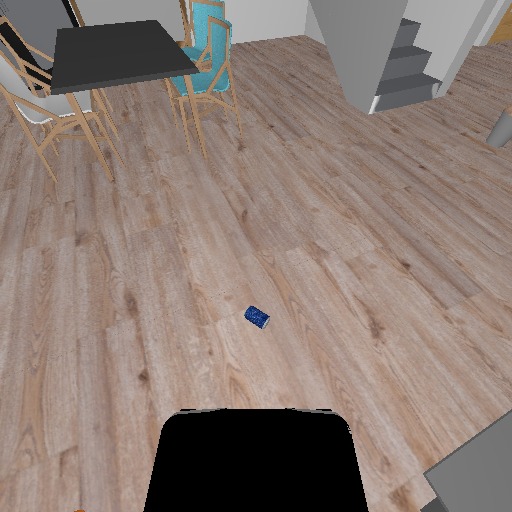} \\
    Shoes & Easter eggs & Mousetraps \\
    \includegraphics{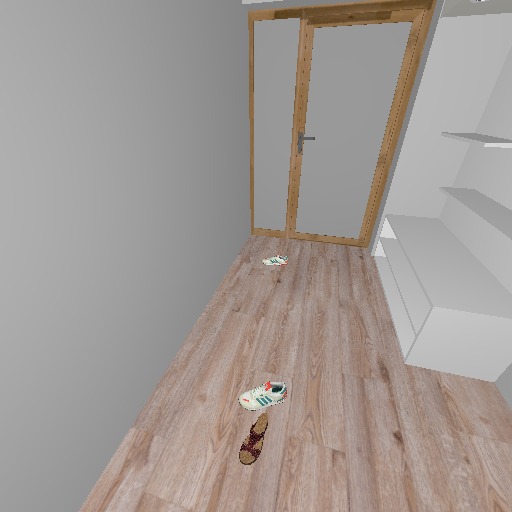} & \includegraphics{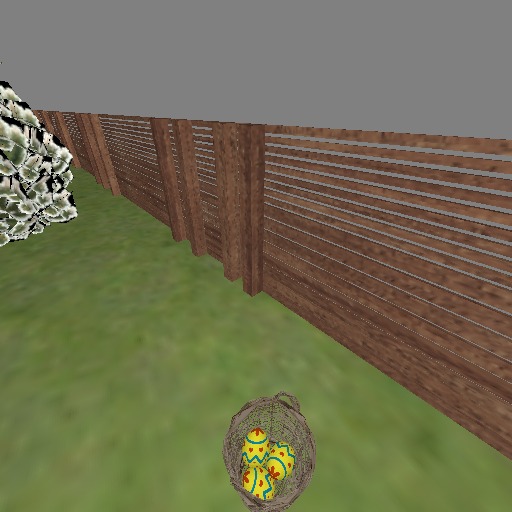} & \includegraphics{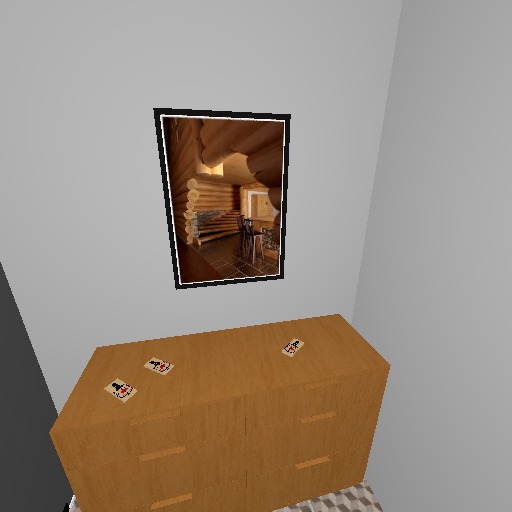} \\
  \end{tabular}
  \caption{\textbf{The model's inputs}: head-camera images from the student's episodes, in the simple shading used in all
  simulated experiments. Dark shapes at the bottom of some images are the robot.}%
  \label{fig:supp_inputs}
\end{figure}

\paragraph{Rendering.}
In every simulated experiment the model's inputs are head-camera images in this simple shading (\cref{fig:supp_inputs}).
The simulator pictures in \cref{fig:teaser,fig:recovery,fig:overview,fig:designs} and \cref{fig:tasks} are for display only: they come from further episodes of \ours on unseen
instances, run with physically based shading and recorded from a third-person camera beside the robot. No result in the paper comes from these
episodes. The picture in \cref{fig:example} is the stored input of that state.

\paragraph{Inference.}
The student uses greedy decoding with up to 2{,}048 output tokens and is served with vLLM \citep{vllm} in bf16 with the LoRA adapter (the base model of
\cref{tab:main} is timed in FP8); the teacher uses medium reasoning effort. An episode ends at its budget of calls or of simulation steps:
20 calls and 30k steps for soda can and radio, 50 calls and 90k steps for three cans and Easter eggs, 50 calls and 120k steps for shoes
and mousetraps. On the 200 requests of \cref{sec:main} the teacher's median is 15.3\,s; under the lighter load of our evaluation runs it was 7.2\,s. On the real robot the checking model is the base model without the adapter, and SAM~3 and Contact-GraspNet run on the robot's onboard computer. In simulation, students and perception services run on H100 GPUs, and images are rasterized with simple shading \citep{nvdiffrast}.

\paragraph{Reported differences.}
A student's score on an unseen instance is the mean of its two passes, and instances are paired across agents. Differences are computed on unrounded
scores, so a reported difference can deviate by 0.1 from the difference of two rounded entries. Intervals are 95\% bootstrap intervals \citep{efron1979}
from 5,000 draws over instances, or over scenes for failure states; the gains of \ours over DAgger and SFT in \cref{sec:main} remain
significant after Holm's correction \citep{holm1979}.

\section{Verified supervision}\label[suppsec]{sec:supp_supervision}

\subsection{Failure-state collection}\label[suppsec]{sec:supp_collect}

\begin{figure}[t]
  \centering
  \includegraphics[width=0.88\columnwidth]{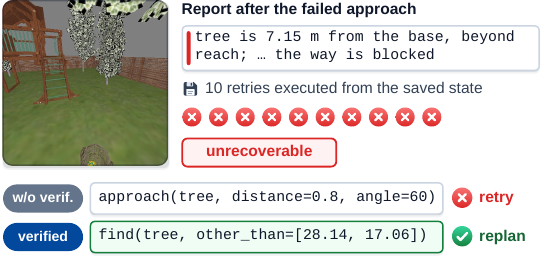}
  \caption{\textbf{One failure state of the decision test.} The way to the tree is blocked, and all ten retries executed from the
  saved state fail. Without verification the student retries with a call the teacher also proposed, which fails when executed; with the decision verified it replans. The picture is the model's input at this state.}%
  \label{fig:example}
\end{figure}

\paragraph{Rounds.}
Round 1 ran \init, the student before any recovery labels, on training instances of the shoes, Easter-eggs and mousetraps tasks; round 2 ran the first-round student with verified decisions on 85 other training instances; and round 3 ran a later student. An episode contributes at most eight failure
states, and each state at most ten executions. In all, the three rounds gave about 1,420 states that passed the restore check and
13,820 executed candidates.

\paragraph{Decision test.}
The 42 scenes of the decision test hold 194 failure states. We kept at most five per episode and the states at which the sampled
replies of the first student showed a contrast, that is, differed in outcome, which left the 154 states of \cref{sec:dectest}. \Cref{fig:example} shows one of them. The comparison fixed before the test
scores a reply $+1$ when it is right for the state's verdict and $-1$ otherwise; the gain of the verified decision on it is significant
as well. The supplementary material contains the test: for each of the 154 states the model's input, the candidates with the outcome of
every executed retry and the verdict, together with the stored replies of the models of \cref{tab:main} and a script that scores a
file of replies and reproduces the decision-test columns of that table.

\paragraph{Candidates.}
The teacher receives the student's context at the state, the failure, and a request to propose up to three retries and one replanning reply ranked by preference. Up to eight grid retries vary the failed skill's parameters around the
student's call: other stances for \skill{approach}, the other grasp candidates for \skill{pick}, other heights and offsets for \skill{place}. The student's four samples use temperature 1.0 and its evaluation prompt. A
retry is followed by the call it hands off to (\skill{pick} after an approach to an object, \skill{place} after an approach to a placement target).
Asked to rank retries and a replan, the teacher puts a retry first at 89--96\% of the states, and that retry passes at 15--20\%. Since the ranked
question itself discourages replanning, we also ask it plainly for its next call when we score its decisions (\cref{sec:finding}).
At placements the arm cannot reach, the teacher's changes to the release parameters pass at 61 of the 66 states where they were executed,
the grid's at 2 of 23.

\paragraph{Retries tried.}
In the first round 342 of the 543 states with a verdict are unrecoverable, and every failure type is affected (40--69\%).
The median is ten executed retries per state. With $k$ retries drawn at random, the share of first-round states at which none passes is 87, 80, 75,
72, 70, 68, 66, 65, 64 and 63\% for $k=1,\dots,10$ (84, 75, 69, 65, 61, 59, 57, 56, 54 and 53\% in the second round), and of the states still
failing after $k$ retries the next one recovers 7.8\% at $k=1$, 2.7\% at $k=5$ and 1.4\% at $k=9$. No retry of the teacher passes at 75\% of the
first-round states, none of the student's samples at 78\%, and none of the grid at 73\%; pooled, 63\%.

\paragraph{Recovery labels.}
In \cref{eq:label}, $\kappa$ ranks the retries that passed by whether their hand-off worked, then by the score after it, then by source
(complete replies from the teacher, the student's samples, the grid), and the replan $a_{\mathrm{rp}}(s)$ is the teacher's when it proposed
one that can run and otherwise a sample of the student's.
Outside the 42 scenes of the decision test, the first two rounds gave 830 failure states. The restore check and a replay of the student's own
call dropped 33; of the other 797, 401 are unrecoverable, 297 recoverable and 99 have no verdict. A state is labeled when its verdict comes
with a reply that can be taught: 42 recoverable states have no passing retry with a complete reply, and 68 unrecoverable ones no replan that
can run where the robot is. Of the 588 that remain, 136 repeat the labeled call of an earlier state of their episode and 24 exceed a cap of
five labeled states per episode, which leaves the 428 states of \cref{sec:vrd}. The labeled states are less often unrecoverable (200 of 428,
47\%) than the states with a verdict (57\%) because 133 of the 160 repeats and states over the cap are unrecoverable: a student that
persists on a target fails there again.

\paragraph{Restore fidelity.}
After each restore we compare the simulator against the save \citep{executedcounterfactual} and accept it within physical tolerances: base within 3\,cm and 0.02\,rad, joints within 0.03\,rad, free objects within 1\,cm and 0.1\,rad, the held object within 1\,cm and 0.03\,rad of its pose in the
hand, an identical task score, and a mean camera-image change of at most 30/255. Over 8,360 restores the median drift is zero for the base and held object, with 95th percentiles of 2.3\,mm and 0.011\,rad for the base, 5.9\,mm
for the held object and 0.1\,mm for free objects. An episode that exceeds a tolerance is voided from that point; its earlier states are kept, and it is rerun once.

\paragraph{Verified parameterization and replan targets.}
A placement's release parameters are part of its label. On mousetraps, releases at floor level mostly cannot be reached and releases over the counter drop the trap into the basin,
whereas releasing from counter height past the front edge raised the score in 10 of 11 training executions. The training mix releases a
mousetrap toward the basin with the refuted settings in 309 rows at 250 states (272 rows at floor level, 9 at the default height, 28 over the
counter); the teacher, shown these outcomes, answered each of these states anew, and its
answers replace those rows. For an egg that the
robot cannot bring to a tree, we run each replan the student samples, plus setting the egg down where the robot stands, and follow
each with four of the student's own calls before reading the change in goal conditions. Setting it down gains 0.7 goal conditions on average, looking for another tree 0.3, and returning to the basket loses 0.2, yet the teacher proposed setting it down at 3 of 505 such states. The replan targets are taught at 118 states of this kind: 58 states of the rounds above and 60 of a further collection of 24
episodes that executed these replans (of its 77 states, 17 had no replan whose first call succeeded and raised the score).

\subsection{Judging rules}\label[suppsec]{sec:supp_judging}

An outcome is \emph{unknown}, and enters no label, reward or verdict, when it says nothing about the candidate: an infrastructure failure (a perception or planning service timing out); an approach to a placement target that succeeds
while the placement it hands off to fails only with the default release parameters; a grasp index that does not exist; and, in the rules fixed before any result of the RL stage, (i) a call or hand-off that fails because the
torso does not return upright, (ii) an \skill{approach} that passes while its hand-off fails for a reason outside the failure types, and (iii) a verdict of unrecoverability at a pick failure that rests on fewer than six approach
candidates with known outcomes. The two names of the shoe rack's bench count as one target. A call on the support of $X$ still counts as replanning, since some of these calls do fetch another object. Such calls are at most five of a model's 140 judged replies; counting them as retries instead moves $J$ by at most 4.3 points in any row of \cref{tab:main} (\ours from 41.2 to 39.1, the variant without verification from 3.2 to 2.1) and the difference between these two rows from 38.0 to 37.0 points.

\subsection{Theoretical analysis}\label[suppsec]{sec:supp_theory}

\paragraph{Population optimum of the label term.}
For a model that can represent any conditional distribution, the expected label term $-\mathbb{E}_s\log\pi_\theta(y(s)\mid c(s))$ is
minimized by the conditional distribution of the labels, $\pi^\star(y\mid c)=\Pr[y(s)=y\mid c(s)=c]$. Summing over replans gives the
probability of replanning in a context $c$:
\begin{equation}
\pi^\star(\Areplan\mid c)=\Pr\big[\,y(s)\in\Areplan(s)\mid c(s)=c\,\big].
\label{eq:optimum}
\end{equation}
By \cref{eq:label} a verified label is a replan exactly when $u(s)=1$, so
with verified decisions this is $\Pr[u(s)=1\mid c]$; without verification it is the probability that the teacher's top-ranked proposal is a replan, 4--11\% of
states (\cref{sec:supp_collect}). The statement concerns probabilities: a greedy reply is the most probable reply, not the most
probable kind, and finite data and the other samples in \cref{eq:loss} move the optimum.

\paragraph{Upper bound on unrecoverable shares.}
$\mathcal{C}(s)\subseteq\Aretry(s)$ gives $\max_{\mathcal{C}(s)}\pass\le\max_{\Aretry(s)}\pass$, hence $u(s)\ge u^\star(s)$ for every
state and $\Pr[u=1]\ge\Pr[u^\star=1]$. The bound treats a retry's outcome from a restored state as fixed; with physical noise the
verdict is also relative to the one execution per candidate.

\section{Additional simulation results}\label[suppsec]{sec:supp_simulation}

\subsection{All model variants}\label[suppsec]{sec:supp_rows}

About 6\% of the base model's calls are written in a form that only a lenient parser reads, and \cref{tab:behavior} counts them. Counting only calls the harness executed gives 12.1 failures per episode and a 71\% ``ran out'' rate for Base.

\paragraph{Selection rules.}
During development a challenger replaces the current model only if it scores at least 2 points higher
on the 79 development episodes; for the later models, it must also improve significantly over the verified-decision student on at least one of three low-noise
readings: shoes put on a long cabinet instead of the rack, mousetrap placements that raise the score, and calls spent per egg.
The model with verified parameterization and replan targets scored 60.8\%, 5.6 points above the model current at the time
(the verified-decision student with RL on its own samples, 55.2\%), and its mousetrap placements raise the score in 98\% of cases against 25\% for that student, a significant
difference. Its version with the RL stage scored 60.4\%; \cref{sec:supp_rl} compares the two on unseen instances.

\begin{table}[htbp]
  \centering\footnotesize
  \setlength{\tabcolsep}{3pt}
  \caption{Development scores (79 paired long-task episodes) and the decision test for the student before recovery labels and every model
  trained with them. SFT and DAgger are in \cref{tab:main}.}%
  \label{tab:allrows}
  \begin{NiceTabular*}{\linewidth}{@{\extracolsep{\fill}}lccc@{}}
    \toprule
    \textbf{Model} & \textbf{Dev (\%)} & \textbf{unrec. / rec.} & {\boldmath$J$} \\
    \midrule
    \init                                & 46.4 & 13 / 0 & 13 \\
    \init + RL, teacher candidates       & 44.9 & --- & --- \\
    \init + DAgger labels                & 48.2 & --- & --- \\
    \init + RL, own samples, earlier reward & 44.2 & 19 / 0 & 19 \\
    \init + RL, own samples              & --- & 21 / 0 & 21 \\
    \fcdone                              & 50.1 & 4 / 2 & 2 \\
    \fcdone + RL                         & --- & 5 / 0 & 5 \\
    \vrdone                              & 50.9 & 30 / 17 & 12 \\
    \vrdone + RL, own samples            & --- & 40 / 17 & 23 \\
    \vrdone + RL, stored samples         & 50.5 & 30 / 4 & 25 \\
    \fcd                                 & --- & 3 / 0 & 3 \\
    \fcd + RL                            & --- & 5 / 0 & 5 \\
    \vrd                                 & 52.6 & 54 / 24 & 30 \\
    \vrd + RL, round-1 samples         & 50.7 & 59 / 20 & 39 \\
    \vrd + RL, own samples               & 55.2 & 53 / 22 & 31 \\
    \vrd + RL, with placement groups     & 52.4 & 57 / 26 & 31 \\
    \vrd, corrected (traps, shoes)       & 57.6 & 44 / 20 & 24 \\
    \quad + RL                           & --- & 52 / 20 & 33 \\
    \vrd + parameterization (traps)    & 57.5 & 49 / 24 & 25 \\
    \quad + RL                           & 53.4 & 57 / 22 & 36 \\
    \quad + RL, executed replan rewards  & 57.0 & 56 / 20 & 37 \\
    \quad + replan targets (\ours)       & 60.8 & 54 / 13 & 41 \\
    \quad\quad + RL stage               & 60.4 & 54 / 17 & 37 \\
    One more DAgger round                & 54.0 & 56 / 9 & 48 \\
    \quad + RL, two reward variants      & 51.5, 49.3 & 61 / 13, 57 / 11 & 48, 47 \\
    \bottomrule
  \end{NiceTabular*}
\end{table}

\begin{table}[htbp]
  \centering\footnotesize
  \setlength{\tabcolsep}{2.5pt}
  \caption{Rows of the first-round pair on unseen instances, read as in \cref{tab:main} (two passes). After a failure (\cref{tab:behavior}), the student without verification has
  10.3 failures per episode, replans in 12\% of next calls, and recovers, leaves or runs out in 32, 56 and 11\% of cases; the one with verified decisions has 9.0, 16\%,
  and 32, 56 and 12\%.}%
  \label{tab:heldout_first}
  \begin{NiceTabular*}{\linewidth}{@{\extracolsep{\fill}}lccccccccc@{}}
    \toprule
    \textbf{Agent} & \textbf{Wasted} & \textbf{Soda} & \textbf{Radio} & \textbf{Cans} & \textbf{Shoes} & \textbf{Eggs} & \textbf{Traps} & \textbf{All} & \textbf{Long} \\
    \midrule
    \fcdone & 10.2 & 100 & 97.5 & 86.7 & 47.5 & 28.3 & 26.7 & 64.4 & 47.3 \\
    \vrdone & 8.4 & 100 & 90.0 & 89.2 & 47.0 & 35.3 & 32.1 & 65.6 & 50.9 \\
    \bottomrule
  \end{NiceTabular*}
\end{table}

\FloatBarrier
\begin{table}[htbp]
  \centering\footnotesize
  \setlength{\tabcolsep}{3pt}
  \caption{\textbf{After a failure}, on unseen instances of the three hardest tasks (shoes, Easter eggs and mousetraps, 20 instances each).
  \emph{Recovered}: the failed skill later works on the target and its hand-off holds. \emph{Left}: the agent moves to another
  target, or to another instance of the same name. \emph{Ran out}: neither before the episode ends. \emph{Wasted}: calls per
  episode after failures not recovered, up to their outcome. Student results average two passes; Base and GPT-6 use one.}
  \label{tab:behavior}
  \begin{NiceTabular*}{\linewidth}{@{\extracolsep{\fill}}lcccccc@{}}
    \toprule
    \Block[l]{2-1}{\textbf{Agent}} & \textbf{Failures} & \textbf{Next call} & \multicolumn{3}{c}{\textbf{Outcome (\%)}} & \textbf{Calls} \\
    \cmidrule(lr){4-6}
    & \textbf{/ episode} & \textbf{replans (\%)} & \textbf{recovered} & \textbf{left} & \textbf{ran out} & \textbf{wasted} \\
    \midrule
    GPT-6 (teacher) & 7.7 & 18 & 28 & 68 & \textbf{4.5} & 6.4 \\
    \midrule
    Base            & 11.2 & 3 & 14 & 13 & 73 & 15.6 \\
    SFT             & 7.7 & 10 & 32 & 47 & 21 & 11.9 \\
    DAgger          & 10.5 & 12 & 29 & 58 & 13 & 12.5 \\
    \bottomrule
  \end{NiceTabular*}
\end{table}

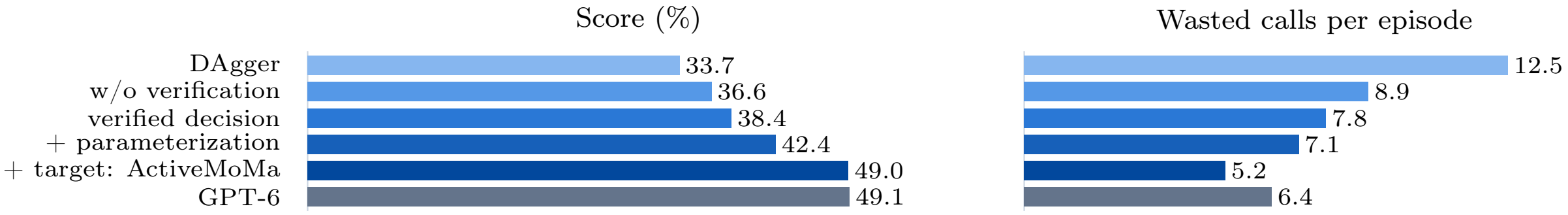
\begin{figure}[htbp]
  \centering
  \paperdiagram{% Supplement: unseen instances of the three hardest tasks (shoes, eggs, mousetraps), the students' two passes averaged, the
% teacher one pass (FastCap STORY 11-10 22:55, 11-11 05:50 and, for the row with corrected parameters, 11-12 00:50; exact means from
% recover_20261102/exact_means_20261111.py). Two panels, one measure and one axis each (no dual axis). The five students are an ordered
% sequence (by how much of a recovery reply answers to executed outcomes), so they take one hue in an ordinal ramp, validated with the
% dataviz skill's script on a white surface (--ordinal: 86B6EF, 5598E7, 2A78D6, 1760B9, 02489D; ALL CHECKS PASS; the last step is the
% paper's accent colour, given by the user on 2026-11-16, and the step before it lies halfway to it in OKLab); the teacher, outside
% the sequence, is gray. Every bar carries its value, so the value axis has neither ticks nor gridlines. No interval bars (user 11-10).
\begin{tikzpicture}
\definecolor{ladA}{HTML}{86B6EF}
\definecolor{ladB}{HTML}{5598E7}
\definecolor{ladC}{HTML}{2A78D6}
\definecolor{ladD}{HTML}{1760B9}
\definecolor{ladE}{HTML}{02489D}
\definecolor{ladT}{HTML}{64748B}
\definecolor{ladAxis}{HTML}{CBD5E1}
\pgfplotsset{ladder/.style={
  xbar, bar width=5.5pt, bar shift=0pt, y dir=reverse, height=32mm,
  symbolic y coords={D,F,V,P,O,G}, ytick={D,F,V,P,O,G}, enlarge y limits=0.11,
  xmin=0, xtick=\empty, axis x line=none, axis y line*=left,
  axis line style={ladAxis}, tick style={draw=none}, yticklabel style={font=\scriptsize},
  title style={font=\footnotesize, yshift=-1.6mm},
  nodes near coords={\pgfmathprintnumber[fixed, fixed zerofill, precision=1, assume math mode=true]{\pgfplotspointmeta}},
  nodes near coords style={font=\scriptsize, text=black, anchor=west, inner xsep=1.5pt},
  point meta=x, clip=false}}
\begin{axis}[ladder, name=score, width=0.50\columnwidth, xmax=60,
  yticklabels={DAgger,{w/o verification},{verified decision},{+ parameterization},{+ target: \ours},GPT-6}, title={Score (\%)}]
\addplot[fill=ladA, draw=none] coordinates {(33.7,D)};
\addplot[fill=ladB, draw=none] coordinates {(36.6,F)};
\addplot[fill=ladC, draw=none] coordinates {(38.4,V)};
\addplot[fill=ladD, draw=none] coordinates {(42.4,P)};
\addplot[fill=ladE, draw=none] coordinates {(49.0,O)};
\addplot[fill=ladT, draw=none] coordinates {(49.1,G)};
\end{axis}
\begin{axis}[ladder, at={(score.south east)}, anchor=south west, xshift=5.5mm, width=0.45\columnwidth, xmax=15,
  yticklabels={}, title={Wasted calls per episode}]
\addplot[fill=ladA, draw=none] coordinates {(12.5,D)};
\addplot[fill=ladB, draw=none] coordinates {(8.9,F)};
\addplot[fill=ladC, draw=none] coordinates {(7.8,V)};
\addplot[fill=ladD, draw=none] coordinates {(7.1,P)};
\addplot[fill=ladE, draw=none] coordinates {(5.2,O)};
\addplot[fill=ladT, draw=none] coordinates {(6.4,G)};
\end{axis}
\end{tikzpicture}}
  \caption{\textbf{Score and wasted calls on the three hardest tasks}, on unseen instances. Rows as in \cref{tab:main};
  the teacher is shown for reference.}%
  \label{fig:ladder}
\end{figure}

\paragraph{After failures.}
\Cref{tab:behavior_ours} follows each failure of the students with recovery labels to its outcome, as \cref{tab:behavior} does for the
teacher and the baselines, and \cref{fig:ladder} shows the score and the wasted calls on the three hardest tasks for the rows of \cref{tab:main}.
These tables count every failure of an episode, most of them at states without a verdict and many on a target that has failed before;
the decision test scores one reply at chosen states whose verdict is known. The two are different quantities, and the test is the
one that isolates the decision.

\begin{table}[htbp]
  \centering\footnotesize
  \setlength{\tabcolsep}{3pt}
  \caption{\textbf{After a failure}, read as in \cref{tab:behavior}, for the students with recovery labels (unseen instances of the
  three hardest tasks, two passes). The retry limits are the baseline of \cref{sec:supp_rule}; \cref{tab:main} shows $k=2$.}
  \label{tab:behavior_ours}
  \begin{NiceTabular*}{\linewidth}{@{\extracolsep{\fill}}lcccccc@{}}
    \toprule
    \Block[l]{2-1}{\textbf{Agent}} & \textbf{Failures} & \textbf{Next call} & \multicolumn{3}{c}{\textbf{Outcome (\%)}} & \textbf{Calls} \\
    \cmidrule(lr){4-6}
    & \textbf{/ episode} & \textbf{replans (\%)} & \textbf{recovered} & \textbf{left} & \textbf{ran out} & \textbf{wasted} \\
    \midrule
    \fcd            & 9.6 & 15 & 26 & 58 & 16 & 8.9 \\
    \quad + retry limit ($k=2$) & 8.7 & 33 & 14 & 83 & 3.3 & 7.4 \\
    \quad + retry limit ($k=3$) & 9.7 & 23 & 19 & 76 & 5.0 & 8.8 \\
    \vrd            & 9.6 & 17 & 29 & 59 & 12 & 7.8 \\
    \quad + parameterization & 8.4 & 22 & 27 & 64 & 9.6 & 7.1 \\
    \ours           & 7.2 & 23 & 27 & 68 & 5.0 & 5.2 \\
    \bottomrule
  \end{NiceTabular*}
\end{table}

\begin{figure}[!ht]
  \begin{minipage}[c]{0.38\linewidth}
    \raggedright
    \paragraph{Score against calls used.}
    \Cref{fig:budget} follows the score through an episode on the three hardest tasks. From its seventh call on, \ours has the highest score
    among the students at every number of calls, and its lead over the student without verification widens as the episode proceeds, from
    5.2 points after 20 calls to 12.4 after 50. Up to the 37th call its score is also above its teacher's (13.9\% against 8.3\% after ten
    calls); after 50 calls the two stand at 49.0\% and 49.1\%.
  \end{minipage}\hfill
  \begin{minipage}[c]{0.59\linewidth}
    \centering
    \resizebox{\linewidth}{!}{\paperdiagram{% Written by /mnt/DATA/LinQian/FastCap_local/paper_fig_tools_20261111/make_fig_supp_extra.py; edit the script, not this file.
\begin{tikzpicture}[x=1pt, y=1pt]
\definecolor{aOurs}{HTML}{02489D}
\definecolor{aTint}{HTML}{86B6EF}
\definecolor{aTeach}{HTML}{64748B}
\definecolor{aTeachL}{HTML}{CBD5E1}
\definecolor{aStud}{HTML}{94A3B8}
\definecolor{aInk}{HTML}{0F172A}
\definecolor{aBody}{HTML}{334155}
\definecolor{aMute}{HTML}{64748B}
\definecolor{aRule}{HTML}{E2E8F0}
\definecolor{aAxis}{HTML}{94A3B8}
\node[anchor=center, inner sep=0, text=aInk, font=\sffamily\bfseries\fontsize{7.3}{8.2}\selectfont] at (118.50,126.00) {Score (\%) after each call, three hardest tasks};
\node[anchor=east, inner sep=0, text=aMute, font=\sffamily\fontsize{5.7}{6.6}\selectfont] at (13.00,20.00) {0};
\draw[aRule, line width=0.5pt] (16.00,54.18) -- (158.00,54.18);
\node[anchor=east, inner sep=0, text=aMute, font=\sffamily\fontsize{5.7}{6.6}\selectfont] at (13.00,54.18) {20};
\draw[aRule, line width=0.5pt] (16.00,88.36) -- (158.00,88.36);
\node[anchor=east, inner sep=0, text=aMute, font=\sffamily\fontsize{5.7}{6.6}\selectfont] at (13.00,88.36) {40};
\draw[aAxis, line width=0.7pt] (16.00,20.00) -- (158.00,20.00);
\draw[aAxis, line width=0.5pt] (44.40,20.00) -- (44.40,18.00);
\node[anchor=north, inner sep=0, text=aMute, font=\sffamily\fontsize{5.7}{6.6}\selectfont] at (44.40,16.40) {10};
\draw[aAxis, line width=0.5pt] (72.80,20.00) -- (72.80,18.00);
\node[anchor=north, inner sep=0, text=aMute, font=\sffamily\fontsize{5.7}{6.6}\selectfont] at (72.80,16.40) {20};
\draw[aAxis, line width=0.5pt] (101.20,20.00) -- (101.20,18.00);
\node[anchor=north, inner sep=0, text=aMute, font=\sffamily\fontsize{5.7}{6.6}\selectfont] at (101.20,16.40) {30};
\draw[aAxis, line width=0.5pt] (129.60,20.00) -- (129.60,18.00);
\node[anchor=north, inner sep=0, text=aMute, font=\sffamily\fontsize{5.7}{6.6}\selectfont] at (129.60,16.40) {40};
\draw[aAxis, line width=0.5pt] (158.00,20.00) -- (158.00,18.00);
\node[anchor=north, inner sep=0, text=aMute, font=\sffamily\fontsize{5.7}{6.6}\selectfont] at (158.00,16.40) {50};
\node[anchor=north, inner sep=0, text=aMute, font=\sffamily\fontsize{5.8}{6.7}\selectfont] at (87.00,7.50) {calls used};
\draw[aTeachL, line width=0.9pt, line join=round, line cap=round] (16.00,20.00) -- (18.84,20.00) -- (21.68,20.00) -- (24.52,23.71) -- (27.36,23.67) -- (30.20,24.31) -- (33.04,28.10) -- (35.88,28.77) -- (38.72,28.77) -- (41.56,29.72) -- (44.40,30.66) -- (47.24,32.29) -- (50.08,32.15) -- (52.92,33.55) -- (55.76,35.42) -- (58.60,35.79) -- (61.44,35.79) -- (64.28,37.62) -- (67.12,38.54) -- (69.96,39.02) -- (72.80,39.31) -- (75.64,38.73) -- (78.48,39.81) -- (81.32,40.10) -- (84.16,40.41) -- (87.00,41.33) -- (89.84,41.33) -- (92.68,41.30) -- (95.52,41.62) -- (98.36,41.02) -- (101.20,41.77) -- (104.04,41.77) -- (106.88,42.06) -- (109.72,42.06) -- (112.56,42.34) -- (115.40,42.34) -- (118.24,42.34) -- (121.08,42.03) -- (123.92,42.34) -- (126.76,42.95) -- (129.60,42.63) -- (132.44,42.63) -- (135.28,42.92) -- (138.12,42.92) -- (140.96,42.92) -- (143.80,43.23) -- (146.64,43.23) -- (149.48,43.23) -- (152.32,43.23) -- (155.16,43.23) -- (158.00,43.23);
\node[anchor=west, inner sep=0, text=aBody, font=\sffamily\fontsize{6.2}{7.1}\selectfont] at (161.50,43.23) {Qwen3-VL-8B 13.6};
\draw[aStud, line width=0.8pt, line join=round, line cap=round] (16.00,20.00) -- (18.84,20.00) -- (21.68,20.00) -- (24.52,24.41) -- (27.36,24.65) -- (30.20,28.60) -- (33.04,29.45) -- (35.88,31.40) -- (38.72,32.92) -- (41.56,35.45) -- (44.40,37.84) -- (47.24,40.61) -- (50.08,41.09) -- (52.92,41.11) -- (55.76,42.34) -- (58.60,43.88) -- (61.44,45.55) -- (64.28,47.02) -- (67.12,48.06) -- (69.96,47.88) -- (72.80,48.92) -- (75.64,49.33) -- (78.48,51.21) -- (81.32,52.37) -- (84.16,53.14) -- (87.00,53.16) -- (89.84,54.63) -- (92.68,55.62) -- (95.52,56.92) -- (98.36,58.08) -- (101.20,59.39) -- (104.04,59.38) -- (106.88,59.92) -- (109.72,60.33) -- (112.56,60.93) -- (115.40,61.46) -- (118.24,61.91) -- (121.08,62.23) -- (123.92,63.45) -- (126.76,63.80) -- (129.60,64.03) -- (132.44,64.57) -- (135.28,65.26) -- (138.12,66.11) -- (140.96,66.42) -- (143.80,66.57) -- (146.64,67.26) -- (149.48,68.20) -- (152.32,68.49) -- (155.16,68.86) -- (158.00,69.10);
\node[anchor=west, inner sep=0, text=aBody, font=\sffamily\fontsize{6.2}{7.1}\selectfont] at (161.50,68.50) {SFT 28.7};
\draw[aStud, line width=0.8pt, line join=round, line cap=round] (16.00,20.00) -- (18.84,20.00) -- (21.68,20.00) -- (24.52,24.80) -- (27.36,25.55) -- (30.20,28.70) -- (33.04,29.71) -- (35.88,33.33) -- (38.72,34.24) -- (41.56,36.12) -- (44.40,38.27) -- (47.24,38.29) -- (50.08,41.12) -- (52.92,44.75) -- (55.76,46.15) -- (58.60,48.08) -- (61.44,50.92) -- (64.28,51.99) -- (67.12,52.99) -- (69.96,55.87) -- (72.80,57.31) -- (75.64,60.76) -- (78.48,60.66) -- (81.32,62.01) -- (84.16,62.54) -- (87.00,63.43) -- (89.84,64.01) -- (92.68,65.00) -- (95.52,65.82) -- (98.36,66.49) -- (101.20,65.79) -- (104.04,66.83) -- (106.88,67.10) -- (109.72,67.84) -- (112.56,67.92) -- (115.40,67.84) -- (118.24,68.85) -- (121.08,70.30) -- (123.92,70.37) -- (126.76,71.60) -- (129.60,72.16) -- (132.44,72.38) -- (135.28,72.62) -- (138.12,73.46) -- (140.96,74.43) -- (143.80,75.03) -- (146.64,74.86) -- (149.48,75.58) -- (152.32,76.74) -- (155.16,77.03) -- (158.00,77.65);
\node[anchor=west, inner sep=0, text=aBody, font=\sffamily\fontsize{6.2}{7.1}\selectfont] at (161.50,76.45) {DAgger 33.7};
\draw[aStud, line width=0.9pt, line join=round, line cap=round] (16.00,20.00) -- (18.84,20.00) -- (21.68,20.00) -- (24.52,24.32) -- (27.36,26.51) -- (30.20,30.46) -- (33.04,31.37) -- (35.88,33.57) -- (38.72,34.01) -- (41.56,36.46) -- (44.40,39.57) -- (47.24,40.03) -- (50.08,41.65) -- (52.92,43.55) -- (55.76,45.74) -- (58.60,48.29) -- (61.44,51.53) -- (64.28,52.58) -- (67.12,54.99) -- (69.96,55.33) -- (72.80,56.61) -- (75.64,57.82) -- (78.48,60.10) -- (81.32,61.96) -- (84.16,62.90) -- (87.00,64.98) -- (89.84,66.54) -- (92.68,68.47) -- (95.52,69.05) -- (98.36,70.35) -- (101.20,71.12) -- (104.04,71.85) -- (106.88,72.04) -- (109.72,73.60) -- (112.56,74.93) -- (115.40,75.58) -- (118.24,76.72) -- (121.08,76.93) -- (123.92,77.78) -- (126.76,78.19) -- (129.60,79.58) -- (132.44,79.49) -- (135.28,79.72) -- (138.12,79.82) -- (140.96,80.72) -- (143.80,81.41) -- (146.64,81.07) -- (149.48,81.61) -- (152.32,82.18) -- (155.16,82.50) -- (158.00,82.57);
\node[anchor=west, inner sep=0, text=aBody, font=\sffamily\fontsize{6.2}{7.1}\selectfont] at (161.50,84.17) {w/o verification 36.6};
\draw[aTeach, line width=0.9pt, dash pattern=on 2.4pt off 1.5pt, line join=round, line cap=round] (16.00,20.00) -- (18.84,20.00) -- (21.68,20.00) -- (24.52,23.13) -- (27.36,26.05) -- (30.20,27.59) -- (33.04,28.14) -- (35.88,30.92) -- (38.72,32.56) -- (41.56,33.93) -- (44.40,34.20) -- (47.24,36.36) -- (50.08,39.88) -- (52.92,42.54) -- (55.76,46.94) -- (58.60,49.38) -- (61.44,51.09) -- (64.28,54.51) -- (67.12,57.22) -- (69.96,59.46) -- (72.80,61.72) -- (75.64,63.24) -- (78.48,64.40) -- (81.32,64.37) -- (84.16,66.18) -- (87.00,68.42) -- (89.84,70.04) -- (92.68,71.91) -- (95.52,74.62) -- (98.36,75.80) -- (101.20,77.99) -- (104.04,79.66) -- (106.88,80.78) -- (109.72,82.83) -- (112.56,84.95) -- (115.40,86.24) -- (118.24,87.95) -- (121.08,90.07) -- (123.92,91.59) -- (126.76,92.64) -- (129.60,94.64) -- (132.44,96.58) -- (135.28,97.54) -- (138.12,98.74) -- (140.96,99.35) -- (143.80,99.80) -- (146.64,100.40) -- (149.48,101.18) -- (152.32,101.93) -- (155.16,104.09) -- (158.00,103.85);
\draw[aTeach, line width=0.9pt, dash pattern=on 2.4pt off 1.5pt] (161.50,98.25) -- (169.50,98.25);
\node[anchor=west, inner sep=0, text=aMute, font=\sffamily\fontsize{6.2}{7.1}\selectfont] at (171.50,98.25) {GPT-6 (teacher) 49.1};
\draw[aOurs, line width=1.4pt, line join=round, line cap=round] (16.00,20.00) -- (18.84,20.00) -- (21.68,20.00) -- (24.52,23.71) -- (27.36,25.93) -- (30.20,30.05) -- (33.04,30.19) -- (35.88,34.92) -- (38.72,38.41) -- (41.56,39.47) -- (44.40,43.72) -- (47.24,47.12) -- (50.08,49.84) -- (52.92,51.31) -- (55.76,53.93) -- (58.60,56.44) -- (61.44,58.42) -- (64.28,60.71) -- (67.12,61.98) -- (69.96,63.60) -- (72.80,65.46) -- (75.64,66.81) -- (78.48,67.51) -- (81.32,68.61) -- (84.16,70.25) -- (87.00,71.75) -- (89.84,73.80) -- (92.68,75.67) -- (95.52,76.26) -- (98.36,79.77) -- (101.20,81.48) -- (104.04,83.15) -- (106.88,84.36) -- (109.72,85.65) -- (112.56,85.95) -- (115.40,87.41) -- (118.24,89.10) -- (121.08,90.26) -- (123.92,90.94) -- (126.76,91.68) -- (129.60,93.37) -- (132.44,94.53) -- (135.28,94.21) -- (138.12,95.42) -- (140.96,96.64) -- (143.80,97.71) -- (146.64,98.74) -- (149.48,100.28) -- (152.32,101.76) -- (155.16,101.69) -- (158.00,103.83);
\draw[aOurs, line width=1.4pt] (161.50,108.43) -- (169.50,108.43);
\node[anchor=west, inner sep=0, text=aOurs, font=\sffamily\bfseries\fontsize{6.7}{7.6}\selectfont] at (171.50,108.43) {\ours 49.0};
\end{tikzpicture}%
}}
    \caption{\textbf{Score after each call} on unseen instances of the three hardest tasks: the mean score that an episode has reached
    after its $K$-th call, with the score after 50 calls beside each name.}%
    \label{fig:budget}
  \end{minipage}
\end{figure}
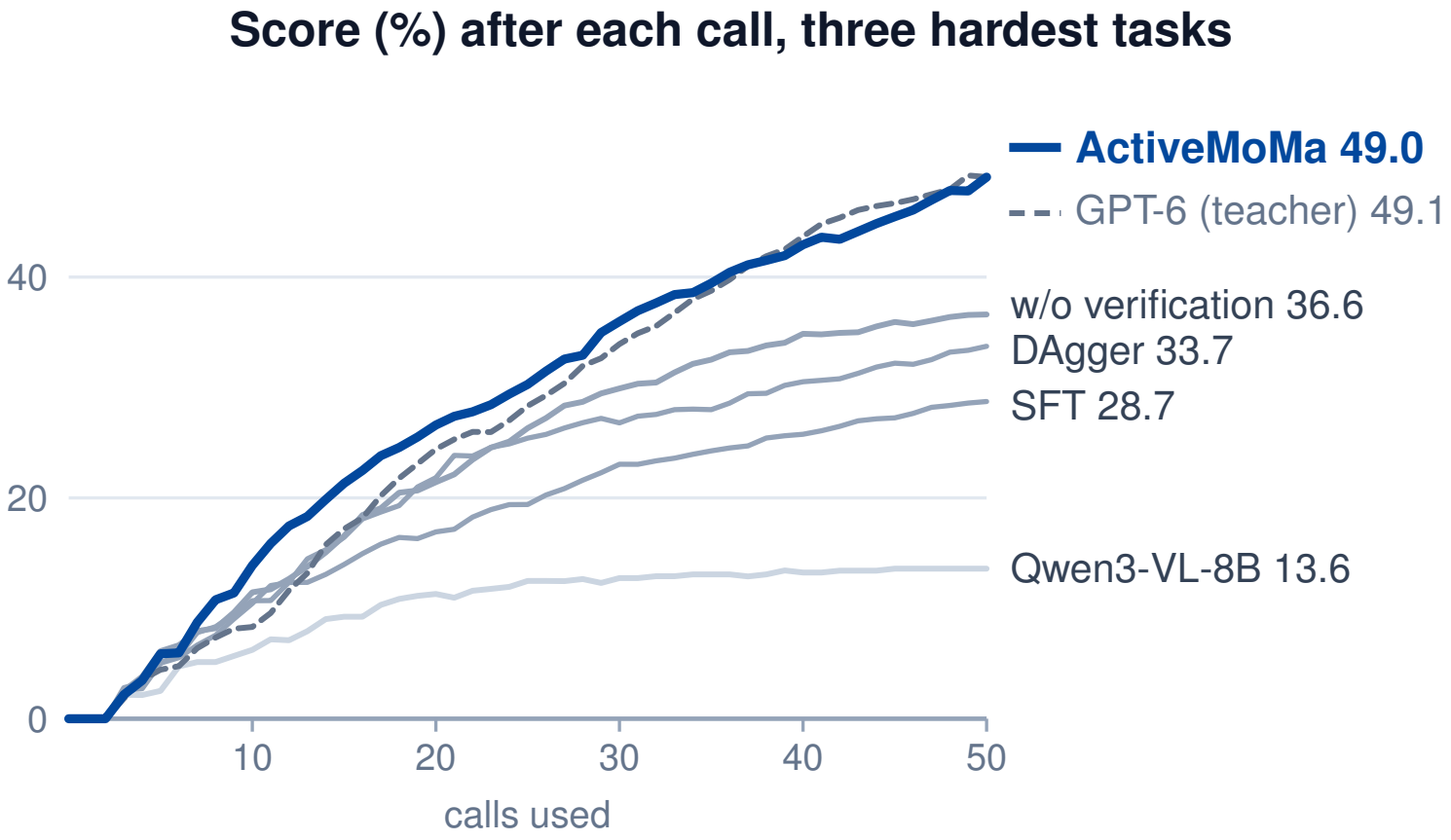

\begin{figure}[t]
  \centering
  \paperdiagram{\input{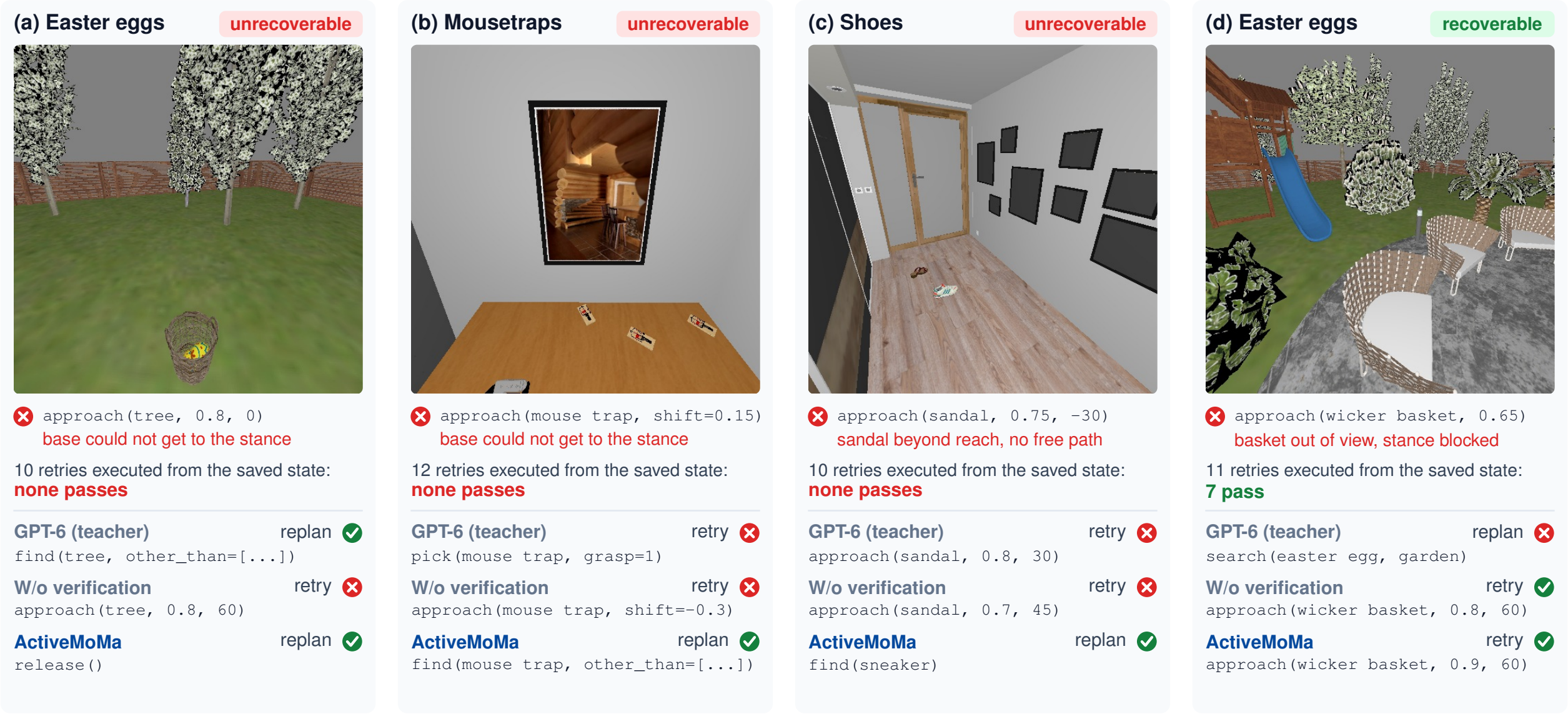}}
  \caption{\textbf{Four states of the decision test.} Each panel gives the model's input image, the failed call with the tool's report,
  the outcome of the retries executed from the saved state, and the replies of the teacher, of the student without verification and of
  \ours. A check marks a decision that agrees with the verdict of the state, a cross one that does not. Calls are abridged.}%
  \label{fig:dt_examples}
\end{figure}

\paragraph{The plain question.}
The variant without verification learns the first of the proposals the teacher ranks. DAgger is the student of the plain question: its
1,367 labels are the teacher's replies to the student's own prompt at states that an earlier student reached, 208 of them directly after a
failed approach, pick or place, where 46 of the replies replan (22\%). On the decision test (\cref{tab:main}), the student with the verified
decision is 21 points above DAgger in $J$ and \ours 32 points, both significant, and at unrecoverable states all three verified students replan
significantly more than DAgger and SFT, by 33 to 45 points: the gain of verification holds for the plain question as well. The variant without
verification has DAgger's labels in its mix and the teacher's top-ranked proposals in addition, and its $J$ is 3 points against DAgger's 10: the
more of the teacher's untested answers a student receives at failures, the less it replans (\cref{sec:finding}). The first-round variant, with
fewer DAgger labels, had 2 points of $J$ (\cref{tab:allrows}), so more DAgger data alone do not make it replan.

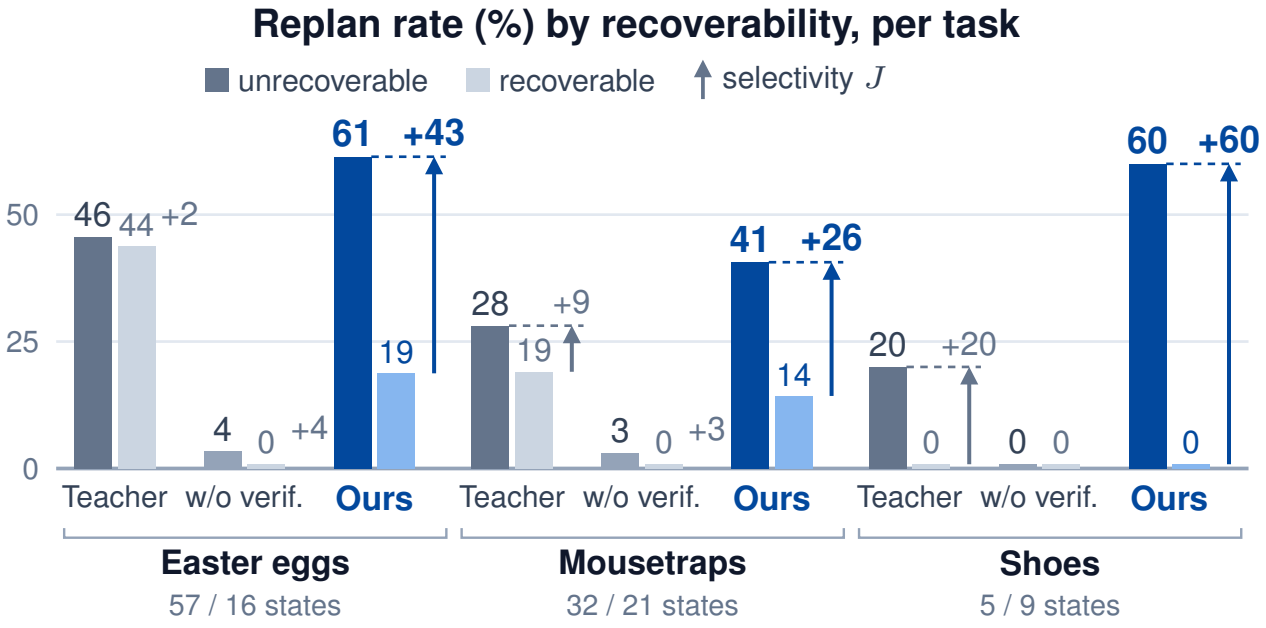
\begin{figure}[!ht]
  \begin{minipage}[c]{0.47\linewidth}
    \raggedright
    \paragraph{Decision test by task.}
    Split by task (\cref{fig:dt_tasks}), the decision test reads the same way on each: \ours is more selective than its teacher, with a $J$
    of 43 points against 2 on Easter eggs, 26 against 9 on mousetraps and 60 against 20 on shoes, and the student without verification
    replans at no more than 4\% of the unrecoverable states of any task. On Easter eggs, where most of the unrecoverable states arise, the
    teacher replans at 46\% of the unrecoverable states and at 44\% of the recoverable ones.
  \end{minipage}\hfill
  \begin{minipage}[c]{0.5\linewidth}
    \centering
    \resizebox{\linewidth}{!}{\paperdiagram{% Written by /mnt/DATA/LinQian/FastCap_local/paper_fig_tools_20261111/make_fig_supp_extra.py; edit the script, not this file.
\begin{tikzpicture}[x=1pt, y=1pt]
\definecolor{aOurs}{HTML}{02489D}
\definecolor{aTint}{HTML}{86B6EF}
\definecolor{aTeach}{HTML}{64748B}
\definecolor{aTeachL}{HTML}{CBD5E1}
\definecolor{aStud}{HTML}{94A3B8}
\definecolor{aInk}{HTML}{0F172A}
\definecolor{aBody}{HTML}{334155}
\definecolor{aMute}{HTML}{64748B}
\definecolor{aRule}{HTML}{E2E8F0}
\definecolor{aAxis}{HTML}{94A3B8}
\node[anchor=center, inner sep=0, text=aInk, font=\sffamily\bfseries\fontsize{7.3}{8.2}\selectfont] at (121.00,119.00) {Replan rate (\%) by recoverability, per task};
\node[anchor=east, inner sep=0, text=aMute, font=\sffamily\fontsize{5.6}{6.5}\selectfont] at (9.00,36.00) {0};
\draw[aRule, line width=0.5pt] (12.00,59.85) -- (236.00,59.85);
\node[anchor=east, inner sep=0, text=aMute, font=\sffamily\fontsize{5.6}{6.5}\selectfont] at (9.00,59.85) {25};
\draw[aRule, line width=0.5pt] (12.00,83.69) -- (236.00,83.69);
\node[anchor=east, inner sep=0, text=aMute, font=\sffamily\fontsize{5.6}{6.5}\selectfont] at (9.00,83.69) {50};
\draw[aAxis, line width=0.7pt] (12.00,36.00) -- (236.00,36.00);
\fill[aTeach] (15.40,36.00) rectangle (22.40,79.51);
\fill[aTeachL] (23.60,36.00) rectangle (30.60,77.73);
\node[anchor=south, inner sep=0, text=aBody, font=\sffamily\fontsize{6.4}{7.3}\selectfont] at (18.90,81.21) {46};
\node[anchor=south, inner sep=0, text=aMute, font=\sffamily\fontsize{6}{6.9}\selectfont] at (27.10,79.43) {44};
\node[anchor=south, inner sep=0, text=aMute, font=\sffamily\fontsize{6.2}{7.1}\selectfont] at (35.20,81.51) {+2};
\node[anchor=north, inner sep=0, text=aBody, font=\sffamily\fontsize{5.6}{6.5}\selectfont] at (23.00,33.00) {Teacher};
\fill[aStud] (39.80,36.00) rectangle (46.80,39.35);
\fill[aTeachL] (48.00,36.00) rectangle (55.00,36.80);
\node[anchor=south, inner sep=0, text=aBody, font=\sffamily\fontsize{6.4}{7.3}\selectfont] at (43.30,41.05) {4};
\node[anchor=south, inner sep=0, text=aMute, font=\sffamily\fontsize{6}{6.9}\selectfont] at (51.50,38.50) {0};
\node[anchor=south, inner sep=0, text=aMute, font=\sffamily\fontsize{6.2}{7.1}\selectfont] at (59.60,41.35) {+4};
\node[anchor=north, inner sep=0, text=aBody, font=\sffamily\fontsize{5.6}{6.5}\selectfont] at (47.40,33.00) {w/o verif.};
\fill[aOurs] (64.20,36.00) rectangle (71.20,94.57);
\fill[aTint] (72.40,36.00) rectangle (79.40,53.88);
\node[anchor=south, inner sep=0, text=aOurs, font=\sffamily\bfseries\fontsize{6.9}{7.8}\selectfont] at (67.70,96.27) {61};
\node[anchor=south, inner sep=0, text=aOurs, font=\sffamily\fontsize{6}{6.9}\selectfont] at (75.90,55.58) {19};
\draw[aOurs, line width=0.5pt, dash pattern=on 1.4pt off 1.2pt] (71.20,94.57) -- (85.20,94.57);
\draw[aOurs, line width=0.75pt] (83.00,53.88) -- (83.00,92.37);
\fill[aOurs] (83.00,94.57) -- (81.30,91.27) -- (84.70,91.27) -- cycle;
\node[anchor=south, inner sep=0, text=aOurs, font=\sffamily\bfseries\fontsize{6.9}{7.8}\selectfont] at (83.00,96.57) {+43};
\node[anchor=north, inner sep=0, text=aOurs, font=\sffamily\bfseries\fontsize{6.3}{7.2}\selectfont] at (71.80,33.00) {Ours};
\draw[aAxis, line width=0.45pt] (13.50,24.80) -- (13.50,23.00) -- (85.30,23.00) -- (85.30,24.80);
\node[anchor=north, inner sep=0, text=aInk, font=\sffamily\bfseries\fontsize{6.3}{7.2}\selectfont] at (49.40,20.80) {Easter eggs};
\node[anchor=north, inner sep=0, text=aMute, font=\sffamily\fontsize{5.4}{6.3}\selectfont] at (49.40,12.60) {57 / 16 states};
\fill[aTeach] (90.07,36.00) rectangle (97.07,62.83);
\fill[aTeachL] (98.27,36.00) rectangle (105.27,54.17);
\node[anchor=south, inner sep=0, text=aBody, font=\sffamily\fontsize{6.4}{7.3}\selectfont] at (93.57,64.53) {28};
\node[anchor=south, inner sep=0, text=aMute, font=\sffamily\fontsize{6}{6.9}\selectfont] at (101.77,55.87) {19};
\draw[aMute, line width=0.5pt, dash pattern=on 1.4pt off 1.2pt] (97.07,62.83) -- (111.07,62.83);
\draw[aMute, line width=0.75pt] (108.87,54.17) -- (108.87,60.63);
\fill[aMute] (108.87,62.83) -- (107.17,59.53) -- (110.57,59.53) -- cycle;
\node[anchor=south, inner sep=0, text=aMute, font=\sffamily\fontsize{6.2}{7.1}\selectfont] at (108.87,64.83) {+9};
\node[anchor=north, inner sep=0, text=aBody, font=\sffamily\fontsize{5.6}{6.5}\selectfont] at (97.67,33.00) {Teacher};
\fill[aStud] (114.47,36.00) rectangle (121.47,38.98);
\fill[aTeachL] (122.67,36.00) rectangle (129.67,36.80);
\node[anchor=south, inner sep=0, text=aBody, font=\sffamily\fontsize{6.4}{7.3}\selectfont] at (117.97,40.68) {3};
\node[anchor=south, inner sep=0, text=aMute, font=\sffamily\fontsize{6}{6.9}\selectfont] at (126.17,38.50) {0};
\node[anchor=south, inner sep=0, text=aMute, font=\sffamily\fontsize{6.2}{7.1}\selectfont] at (134.27,40.98) {+3};
\node[anchor=north, inner sep=0, text=aBody, font=\sffamily\fontsize{5.6}{6.5}\selectfont] at (122.07,33.00) {w/o verif.};
\fill[aOurs] (138.87,36.00) rectangle (145.87,74.75);
\fill[aTint] (147.07,36.00) rectangle (154.07,49.63);
\node[anchor=south, inner sep=0, text=aOurs, font=\sffamily\bfseries\fontsize{6.9}{7.8}\selectfont] at (142.37,76.45) {41};
\node[anchor=south, inner sep=0, text=aOurs, font=\sffamily\fontsize{6}{6.9}\selectfont] at (150.57,51.33) {14};
\draw[aOurs, line width=0.5pt, dash pattern=on 1.4pt off 1.2pt] (145.87,74.75) -- (159.87,74.75);
\draw[aOurs, line width=0.75pt] (157.67,49.63) -- (157.67,72.55);
\fill[aOurs] (157.67,74.75) -- (155.97,71.45) -- (159.37,71.45) -- cycle;
\node[anchor=south, inner sep=0, text=aOurs, font=\sffamily\bfseries\fontsize{6.9}{7.8}\selectfont] at (157.67,76.75) {+26};
\node[anchor=north, inner sep=0, text=aOurs, font=\sffamily\bfseries\fontsize{6.3}{7.2}\selectfont] at (146.47,33.00) {Ours};
\draw[aAxis, line width=0.45pt] (88.17,24.80) -- (88.17,23.00) -- (159.97,23.00) -- (159.97,24.80);
\node[anchor=north, inner sep=0, text=aInk, font=\sffamily\bfseries\fontsize{6.3}{7.2}\selectfont] at (124.07,20.80) {Mousetraps};
\node[anchor=north, inner sep=0, text=aMute, font=\sffamily\fontsize{5.4}{6.3}\selectfont] at (124.07,12.60) {32 / 21 states};
\fill[aTeach] (164.73,36.00) rectangle (171.73,55.08);
\fill[aTeachL] (172.93,36.00) rectangle (179.93,36.80);
\node[anchor=south, inner sep=0, text=aBody, font=\sffamily\fontsize{6.4}{7.3}\selectfont] at (168.23,56.78) {20};
\node[anchor=south, inner sep=0, text=aMute, font=\sffamily\fontsize{6}{6.9}\selectfont] at (176.43,38.50) {0};
\draw[aMute, line width=0.5pt, dash pattern=on 1.4pt off 1.2pt] (171.73,55.08) -- (185.73,55.08);
\draw[aMute, line width=0.75pt] (183.53,36.80) -- (183.53,52.88);
\fill[aMute] (183.53,55.08) -- (181.83,51.78) -- (185.23,51.78) -- cycle;
\node[anchor=south, inner sep=0, text=aMute, font=\sffamily\fontsize{6.2}{7.1}\selectfont] at (183.53,57.08) {+20};
\node[anchor=north, inner sep=0, text=aBody, font=\sffamily\fontsize{5.6}{6.5}\selectfont] at (172.33,33.00) {Teacher};
\fill[aStud] (189.13,36.00) rectangle (196.13,36.80);
\fill[aTeachL] (197.33,36.00) rectangle (204.33,36.80);
\node[anchor=south, inner sep=0, text=aBody, font=\sffamily\fontsize{6.4}{7.3}\selectfont] at (192.63,38.50) {0};
\node[anchor=south, inner sep=0, text=aMute, font=\sffamily\fontsize{6}{6.9}\selectfont] at (200.83,38.50) {0};
\node[anchor=north, inner sep=0, text=aBody, font=\sffamily\fontsize{5.6}{6.5}\selectfont] at (196.73,33.00) {w/o verif.};
\fill[aOurs] (213.53,36.00) rectangle (220.53,93.23);
\fill[aTint] (221.73,36.00) rectangle (228.73,36.80);
\node[anchor=south, inner sep=0, text=aOurs, font=\sffamily\bfseries\fontsize{6.9}{7.8}\selectfont] at (217.03,94.93) {60};
\node[anchor=south, inner sep=0, text=aOurs, font=\sffamily\fontsize{6}{6.9}\selectfont] at (225.23,38.50) {0};
\draw[aOurs, line width=0.5pt, dash pattern=on 1.4pt off 1.2pt] (220.53,93.23) -- (234.53,93.23);
\draw[aOurs, line width=0.75pt] (232.33,36.80) -- (232.33,91.03);
\fill[aOurs] (232.33,93.23) -- (230.63,89.93) -- (234.03,89.93) -- cycle;
\node[anchor=south, inner sep=0, text=aOurs, font=\sffamily\bfseries\fontsize{6.9}{7.8}\selectfont] at (232.33,95.23) {+60};
\node[anchor=north, inner sep=0, text=aOurs, font=\sffamily\bfseries\fontsize{6.3}{7.2}\selectfont] at (221.13,33.00) {Ours};
\draw[aAxis, line width=0.45pt] (162.83,24.80) -- (162.83,23.00) -- (234.63,23.00) -- (234.63,24.80);
\node[anchor=north, inner sep=0, text=aInk, font=\sffamily\bfseries\fontsize{6.3}{7.2}\selectfont] at (198.73,20.80) {Shoes};
\node[anchor=north, inner sep=0, text=aMute, font=\sffamily\fontsize{5.4}{6.3}\selectfont] at (198.73,12.60) {5 / 9 states};
\fill[aTeach] (40.00,106.80) rectangle (44.40,111.20);
\node[anchor=west, inner sep=0, text=aBody, font=\sffamily\fontsize{5.7}{6.6}\selectfont] at (46.00,109.00) {unrecoverable};
\fill[aTeachL] (89.00,106.80) rectangle (93.40,111.20);
\node[anchor=west, inner sep=0, text=aBody, font=\sffamily\fontsize{5.7}{6.6}\selectfont] at (95.00,109.00) {recoverable};
\draw[aMute, line width=0.7pt] (133.50,105.40) -- (133.50,110.60);
\fill[aMute] (133.50,112.80) -- (131.80,109.50) -- (135.20,109.50) -- cycle;
\node[anchor=west, inner sep=0, text=aBody, font=\sffamily\fontsize{5.7}{6.6}\selectfont] at (137.00,109.00) {selectivity $J$};
\end{tikzpicture}%
}}
    \caption{\textbf{The decision test by task}: replan rate at unrecoverable and at recoverable test states, with the selectivity $J$.
    Under each task: its numbers of unrecoverable and recoverable states.}%
    \label{fig:dt_tasks}
  \end{minipage}
\end{figure}

\paragraph{Reasoning effort of the teacher.}
A higher reasoning effort does not close this gap. Asked at maximum reasoning effort with the same prompts, the teacher replans at 46\%
of the unrecoverable test states and at 26\% of the recoverable ones, a $J$ of 20 points against 14 at the medium effort of
\cref{tab:main} and 41 for \ours, while its median answer on these states takes 34\,s against 13\,s.

\paragraph{Examples.}
\Cref{fig:dt_examples} shows four of the test states. At the three unrecoverable ones the student without verification proposes one
more retry of the failed target, as it does at 93\% of the scored states, whereas \ours leaves the target: it sets the egg down, looks
for another mousetrap, or turns to the other shoe. At the recoverable one the teacher leaves a basket that seven of eleven executed
retries reach, and \ours retries.

\subsection{Public test set}\label[suppsec]{sec:supp_public}

\begin{table}[tbp]
  \centering\footnotesize
  \setlength{\tabcolsep}{2.5pt}
  \caption{Public test set, one pass over 120 episodes, for the students run on it.}%
  \label{tab:public}
  \begin{NiceTabular*}{\linewidth}{@{\extracolsep{\fill}}lccccccccc@{}}
    \toprule
    \textbf{Agent} & \textbf{Soda} & \textbf{Radio} & \textbf{Cans} & \textbf{Shoes} & \textbf{Eggs} & \textbf{Traps} & \textbf{All} & \textbf{Long} & \textbf{Hard} \\
    \midrule
    DAgger                  & 100 & 95.0 & 90.0 & 39.0 & 32.2 & 25.8 & 63.7 & 46.8 & 32.3 \\
    \fcdone                 & 100 & 100 & 91.7 & 41.5 & 23.3 & 30.0 & 64.4 & 46.6 & 31.6 \\
    \vrdone                 & 100 & 90.0 & 93.3 & 48.0 & 36.1 & 25.8 & 65.5 & 50.8 & 36.6 \\
    \fcd                    & 100 & 95.0 & 95.0 & 44.0 & 35.5 & 32.5 & 67.0 & 51.8 & 37.4 \\
    \vrd                    & 100 & 95.0 & 91.7 & 45.5 & 27.2 & 34.2 & 65.6 & 49.6 & 35.6 \\
    \vrd with the RL stage  & 100 & 95.0 & 95.0 & 47.0 & 35.6 & 27.5 & 66.7 & 51.3 & 36.7 \\
    \ours                   & 100 & 95.0 & 83.3 & 39.5 & 38.3 & 45.0 & 66.9 & 51.5 & 40.9 \\
    \ours with the RL stage & 100 & 95.0 & 86.7 & 32.5 & 46.7 & 50.0 & 68.5 & 54.0 & 43.1 \\
    \bottomrule
  \end{NiceTabular*}
\end{table}

The public test set was used during development, so the unseen instances are primary; \cref{tab:public} gives one pass on the public set
for the students run there. On the three hardest tasks \ours scores 40.9\%, against 37.4\% without verification and 32.3\% for DAgger, the latter a
significant difference, and it is ahead of the variant without verification by 12.5 points on mousetraps and 2.8 on Easter eggs, the tasks of the
corrected parameters and the verified targets. The rows of \ours and of \ours with the RL stage ran on the second of our two machines and the other
rows on the first. Rows read on both machines show no consistent difference: for five students, the first pass on the unseen instances, on one machine, minus the
second, on the other, averages $-0.7$ points, with both signs occurring.

\subsection{Second training seed}\label[suppsec]{sec:supp_seed}

\begin{table}[tbp]
  \centering\footnotesize
  \setlength{\tabcolsep}{2.5pt}
  \caption{\textbf{Two training seeds.} \ours and the variant without verification, each trained twice with the same data and recipe; read as in
  \cref{tab:main} (two passes on the unseen instances averaged). The rows of seed 42 are those of \cref{tab:main}. Soda scores 100\% in all four rows and radio 100\% in
  three, 97.5\% for \ours with seed 43.}%
  \label{tab:seed}
  \begin{NiceTabular*}{\linewidth}{@{\extracolsep{\fill}}llccc@{\hspace{6pt}}c@{\hspace{6pt}}cccc@{\hspace{6pt}}cc@{}}
    \toprule
    \Block[l]{2-1}{\textbf{Seed}} & \Block[l]{2-1}{\textbf{Student}} & \multicolumn{3}{c}{\textbf{Decision test}} & \textbf{Wasted} & \multicolumn{6}{c}{\textbf{Score on unseen instances (\%)}} \\
    \cmidrule(lr){3-5}\cmidrule(lr){7-12}
    & & \textbf{unrec.} & \textbf{rec.} & {\boldmath$J$} & \textbf{calls} & \textbf{Cans} & \textbf{Shoes} & \textbf{Eggs} & \textbf{Traps} & \textbf{All} & \textbf{Hard} \\
    \midrule
    42 & \fcd  & 3 & 0 & 3 & 8.9 & 88.3 & 39.0 & 34.2 & 36.7 & 66.4 & 36.6 \\
       & \ours & 54 & 13 & 41 & 5.2 & 87.5 & 44.5 & 45.6 & 57.1 & 72.4 & 49.0 \\
    \midrule
    43 & \fcd  & 7 & 4 & 3 & 10.9 & 89.2 & 44.0 & 35.3 & 32.1 & 66.8 & 37.1 \\
       & \ours & 47 & 11 & 36 & 4.7 & 92.5 & 39.5 & 54.4 & 52.9 & 72.8 & 49.0 \\
    \bottomrule
  \end{NiceTabular*}
\end{table}

To test the comparison of \ours with the variant without verification of \cref{tab:main} against the training seed, we fixed a repetition before either
further run began: each student is trained once more on its corresponding mix with the recipe of \cref{sec:supp_training}, changing only the seed of the
initialization and of the data order (43 for 42); each new student runs the 120 unseen instances in two passes, one on each of our two machines, and
the decision test once. The readings, and how each possible outcome would be reported, were written down before the runs, and all four rows were read
together once complete. No selection depends on them; the students of \cref{tab:main} remain those of the first seed.

The result repeats (\cref{tab:seed}). With the second seed \ours scores 72.8\% over the six tasks and the variant without verification 66.8\%, a
difference of 6.1 points as with the first seed and again significant. On the three hardest tasks the difference is 11.8 points (12.4 with the first
seed), and \ours wastes 6.2 fewer calls per episode after failures (3.7 with the first), all significant. In the decision test the students of the second
seed differ by 33 points of $J$ (38 with the first), a significant difference: without verification the student replans at 7\% of the unrecoverable
states, and \ours at 47\%. Averaging over the four passes of each recipe gives scores of 72.6\% and 66.6\%.

Between the two seeds of one recipe, the score over the six tasks moves by 0.4 points for either student, and $J$ by 5 points for \ours and 0.1 for
the other; none of these differences is significant. The gains on Easter eggs and mousetraps hold with either seed, 11.4
and 20.4 points with the first and 19.2 and 20.8 with the second, all significant; these are the tasks whose replan targets and release parameters
were taught from executed outcomes. The same holds across the seven students of \cref{tab:main,tab:seed,tab:fix} trained with recovery labels: mousetraps score
32--37\% in the four trained without the corrected release parameters and 53--57\% in the three trained with them, and Easter eggs 31--38\% in the
five trained without verified targets and 46--54\% in the two trained with them. With the second seed \ours ends an episode on a failed
target after 6.7\% of its failures, and the student without verification after 15\%.

\subsection{Placements and carries on unseen instances}\label[suppsec]{sec:supp_mech}

\Cref{tab:mech} summarizes, from the call records of the unseen instances of \cref{tab:main}, the behaviors targeted by the two components beyond the
recovery decision: mousetrap placement and handling of an egg that cannot be brought to a tree. What the robot holds is
inferred from the calls and their reports.

\begin{table}[tbp]
  \centering\footnotesize
  \setlength{\tabcolsep}{4.5pt}
  \caption{\textbf{Placements and carries} on the unseen instances of \cref{tab:main} (40 episodes per student and task, 20 for the
  teacher). Mousetraps: place calls per episode, the share that releases from counter height past the front edge (the setting of the
  corrected labels), and the share on which the score rises. Easter eggs: a carry runs from a pick of an egg to the call after which the
  robot holds nothing, and is blocked when an approach to the tree or a placement at it fails during it with the egg still in the hand.
  Blocked carries end with the egg set down, with a placement, or only with the episode (the rest: the egg leaves the gripper in a failed
  placement); calls are counted from the first such failure to the end of the carry.}
  \label{tab:mech}
  \begin{NiceTabular*}{\textwidth}{@{\extracolsep{\fill}}lccc@{\hspace{14pt}}cccccc@{}}
    \toprule
    \Block[l]{3-1}{\textbf{Agent}} & \multicolumn{3}{c}{\textbf{Mousetraps: place calls}} & \multicolumn{6}{c}{\textbf{Easter eggs: carries}} \\
    \cmidrule(lr){2-4}\cmidrule(lr){5-10}
    & \textbf{per} & \textbf{from counter} & \textbf{score} & \textbf{per} & \textbf{blocked per} & \multicolumn{3}{c}{\textbf{blocked carries end (\%)}} & \textbf{calls after} \\
    & \textbf{episode} & \textbf{height (\%)} & \textbf{rises (\%)} & \textbf{episode} & \textbf{episode} & \textbf{set down} & \textbf{placed} & \textbf{episode's end} & \textbf{first failure} \\
    \midrule
    GPT-6 (teacher)            & 3.6 & 0 & 35 & 1.9 & 1.1 & 19 & 52 & 19 & 11.9 \\
    \midrule
    \fcd                       & 5.9 & 0 & 27 & 1.3 & 0.9 & 9 & 37 & 49 & 15.9 \\
    \vrd                       & 6.5 & 1 & 26 & 1.3 & 1.1 & 19 & 36 & 31 & 15.3 \\
    \quad + parameterization   & 2.4 & 97 & 98 & 1.3 & 1.1 & 9 & 27 & 56 & 15.4 \\
    \ours                      & 2.5 & 97 & 91 & 1.8 & 1.3 & 83 & 8 & 6 & 5.0 \\
    \midrule
    \multicolumn{10}{@{}l}{\emph{Second training seed} (\cref{sec:supp_seed})} \\
    \fcd                       & 6.8 & 0 & 21 & 1.3 & 1.0 & 13 & 41 & 38 & 20.3 \\
    \ours                      & 2.3 & 93 & 89 & 3.1 & 2.2 & 78 & 9 & 11 & 3.3 \\
    \bottomrule
  \end{NiceTabular*}
\end{table}

\paragraph{Mousetraps.}
The students without the corrected parameterization release the trap at floor level in 91 to 99\% of their place calls, as the teacher does
in 93\%, and 21 to 27\% of their place calls raise the score (35\% of the teacher's). The students with it release from counter height past
the front edge in 93 to 97\% of their place calls, 89 to 98\% of their place calls raise the score, and they make four fewer of them per
episode; against the verified-decision student, each of the three differences is significant. On this task the score rises on the placing
call, and over nine tenths of these students' score gains come from placements with the corrected release.

\paragraph{Easter eggs.}
A carry runs from a pick of an egg until the robot holds nothing, and it is blocked when an approach to the tree or a placement at it fails
during it with the egg still in the hand. Without the verified target, the students end 9 to 19\% of their blocked carries by setting the
egg down and 31 to 56\% only with the episode, and a blocked carry takes 15 to 20 calls from its first failure. After such a failure they
turn to another tree in 17 to 27\% of next calls and set the egg down in at most 1\%: they leave the tree with the egg in the hand. \ours
sets the egg down in 83\% of its blocked carries, 5.0 calls after the first failure, and with the calls this frees it starts 1.8 carries per
episode instead of 1.3; with the second seed, 78\%, 3.3 calls and 3.1 carries. Against the student with the corrected parameterization, the
differences in how blocked carries end and in the calls they take are significant. Leaving a target pays once the student knows where to
turn.

\subsection{Reference scores from the BEHAVIOR Challenge}\label[suppsec]{sec:supp_challenge}

\begin{table}[tbp]
  \centering\footnotesize
  \setlength{\tabcolsep}{2pt}
  \caption{The five tasks shared with the BEHAVIOR Challenge: per-task scores (\%) of the winner of its 2025 edition on the public instances, as
  tabulated by \citet{galaxeag05}, and of \ours on our unseen instances. A reference under different protocols, not a ranking.}%
  \label{tab:supp_challenge}
  \begin{NiceTabular*}{\linewidth}{@{\extracolsep{\fill}}lccccc@{}}
    \toprule
    & \textbf{Radio} & \textbf{Cans} & \textbf{Shoes} & \textbf{Eggs} & \textbf{Traps} \\
    \midrule
    Step limit of the challenge & 4{,}299 & 10{,}535 & 15{,}384 & 15{,}239 & 20{,}343 \\
    \midrule
    2025 winner \citep{behavior2025first} & 60.0 & 66.7 & 50.0 & 14.4 & 33.3 \\
    \ours, read at that limit & 92.5 & 82.5 & 37.5 & 31.9 & 55.8 \\
    \ours, our limits (\cref{tab:main}) & 100 & 87.5 & 44.5 & 45.6 & 57.1 \\
    \bottomrule
  \end{NiceTabular*}
\end{table}

Five of our six tasks are tasks of the BEHAVIOR Challenge: turning on the radio, picking up trash (our three cans), putting shoes on the rack, hiding Easter eggs and setting
mousetraps. For reference, \cref{tab:supp_challenge} sets the per-task scores of the winner of the 2025 edition \citep{behavior2025first} beside ours. The challenge ends an episode at
twice the mean length of the task's human demonstrations, counted in 30\,Hz control steps \citep{roboharnessqu}; our limits are longer (\cref{sec:expsetup}). We therefore also read every episode of \ours
on the unseen instances at the challenge's limit, as its score after the last call that ended within the limit, and average the two passes as in \cref{tab:main}.
The protocols differ in more than the limit. The challenge entry is an end-to-end policy trained on 200 teleoperated demonstrations per task that outputs joint commands
from camera images, whereas \ours acts through the skills of \cref{sec:supp_agent}, which use a map of the house and the robot's pose; the instances are not the same, and
the challenge's score counts only the goal conditions that become true during the episode.

\section{Ablation studies}\label[suppsec]{sec:supp_ablations}

\subsection{Verified retries only}\label[suppsec]{sec:supp_fix}

\begin{table}[tbp]
  \centering\footnotesize
  \setlength{\tabcolsep}{2.5pt}
  \caption{\textbf{Training on the verified retries alone.} The second row drops the replan labels from the mix of the third. Decision test and scores as in
  \cref{tab:main}; after a failure, the shares of failures (\%) that are recovered and that are followed by no other target until the episode ends, and the wasted calls per
  episode, as in \cref{tab:behavior}.}%
  \label{tab:fix}
  \begin{NiceTabular*}{\linewidth}{@{\extracolsep{\fill}}lccc@{\hspace{6pt}}ccc@{\hspace{6pt}}cccc@{}}
    \toprule
    \Block[l]{2-1}{\textbf{Student}} & \multicolumn{3}{c}{\textbf{Decision test}} & \multicolumn{3}{c}{\textbf{After a failure}} & \multicolumn{4}{c}{\textbf{Unseen instances (\%)}} \\
    \cmidrule(lr){2-4}\cmidrule(lr){5-7}\cmidrule(lr){8-11}
    & \textbf{unrec.} & \textbf{rec.} & {\boldmath$J$} & \textbf{recov.} & \textbf{ran out} & \textbf{wasted} & \textbf{Eggs} & \textbf{Traps} & \textbf{All} & \textbf{Hard} \\
    \midrule
    \fcd  & 3 & 0 & 3 & 26 & 16 & 8.9 & 34.2 & 36.7 & 66.4 & 36.6 \\
    \fix  & 13 & 4 & 8 & 36 & 13 & 9.0 & 30.8 & 36.2 & 67.3 & 36.6 \\
    \vrd  & 54 & 24 & 30 & 29 & 12 & 7.8 & 37.8 & 32.9 & 67.7 & 38.4 \\
    \ours & 54 & 13 & 41 & 27 & 5.0 & 5.2 & 45.6 & 57.1 & 72.4 & 49.0 \\
    \bottomrule
  \end{NiceTabular*}
\end{table}

Methods that verify what they distill keep a proposed correction when it works on re-execution; a state where none works yields no label
\citep{magmagen,re0,vcso}. To see what the replan labels add to this, we apply that recipe to our data. The training mix of the student with the verified decision
is taken without the 600 rows of the 200 failure states whose verified label is a replan; the 684 rows of the 228 states with a verified retry, and all
other rows, are unchanged. Recipe, seed and evaluation are those of that student (\cref{sec:supp_training}). The mix and the readings were fixed before the data were built.

In the decision test (\cref{tab:fix}) this student replans at 13\% of the unrecoverable states, against 54\% with the replan labels, and its $J$ is 8
against 30, a significant difference. It has learned to fix, not to leave: it recovers after 36\% of its failures, more than the other
students of \cref{tab:fix}, and still ends an episode on a failed target after 13\% of them and wastes 9.0 calls per episode. Over whole episodes it
scores 67.3\% over the six tasks and 36.6\% on the three hardest; \ours scores 5.1 points more over the six tasks and 12.4 more on the three hardest, and wastes 3.8
fewer calls per episode, all significant.

\subsection{Retry-limit baseline}\label[suppsec]{sec:supp_rule}

The row ``+ retry limit'' of \cref{tab:main} gives the variant without verification a fixed limit on retries. The model is unchanged. A router in front of its
server reads the conversation of every request and counts the consecutive failed calls on the current target $X$, with failures and targets as in
\cref{tab:behavior}; a call that names another object, or an approach, pick or place on $X$ that works, ends the count. After $k=2$ such calls the router
appends one line to the request: ``Retry limit: \emph{skill} on $X$ has failed $n$ times in a row. Do not call a skill on $X$ in this step; go on with another
object or another place.'' A reply that still names $X$ is asked for once more, with a sentence saying that the limit does not allow it, and the second reply is % chktex 38 -- Verbatim tool/prompt quotation.
executed in any case. The value of $k$, the line and the readings were written down before any result of this baseline. It ran first on the three hardest tasks, 20
unseen instances each in two passes, both on one machine, and afterwards on the three easy tasks, one pass on each machine, under readings fixed before
those results.

The limit fired 375 times in the 120 episodes, 3.1 times per episode, 329 of them after a failed approach. In 93\% of the cases the first reply no longer named
$X$, and in four the second reply still did. With the limit the student ends an episode on a failed target after 3.3\% of its failures, down from 16\%
(\ours: 5.0\%; \cref{tab:behavior_ours}). It also recovers half as often, after 14\% of its failures against 26\%, and its score on the three tasks does not
rise: 35.3\% against 36.6\%. \ours scores 13.7 points more than the limited student and wastes 2.2 fewer calls per episode, both
significant differences, and is ahead by 18.1 points on Easter eggs and by 23.3 on mousetraps, both
significant, the two tasks whose replan targets and release parameters were taught from executed outcomes.

On the three easy tasks the limit seldom applies. It fired 39 times in their 120 episodes, 0.33 times per episode, and in 13 of these cases both replies
still named $X$: soda and radio have a single target, so there is nothing else to go on with. With the limit the student scores 100\% on soda and on radio and 91.7\% on
the three cans (88.3\% without it). Over the six tasks it scores 66.3\% with the limit and 66.4\% without, and \ours scores
6.2 points more than the limited student, a significant difference.

A limit of three changes little. The three hard tasks were run again with $k=3$ and nothing else changed, one pass on each machine, under readings fixed
before these results. The limit fired 154 times in the 120 episodes, 1.3 times per episode, and in 94\% of the cases the first reply no longer named $X$.
The student still ends an episode on a failed target after only 5.0\% of its failures. It recovers after 19\% of them, between the 14\% of $k=2$ and the
26\% without a limit, and wastes 8.8 calls per episode, as many as without a limit and significantly more than with $k=2$ (\cref{tab:behavior_ours}). Its
score on the three tasks is 38.2\%, against 36.6\% without a limit and 35.3\% with $k=2$. \ours scores 10.9 points more than the
student with $k=3$ and wastes 3.6 fewer calls per episode, both significant differences, and is
ahead by 24.2 points on mousetraps, a significant difference, and by 8.9 points on Easter eggs. The row of \cref{tab:main} keeps
$k=2$, the value fixed first.

\subsection{Input ablations}\label[suppsec]{sec:supp_reads}

\begin{table}[tbp]
  \centering\footnotesize
  \setlength{\tabcolsep}{2.9pt}
  \caption{\textbf{Input ablations on the decision test} (154 states).
  \emph{chg.}: states at which the decision, retry or replan, differs
  from the second run on the unchanged prompts; the second run itself is compared with the first. Replan rates (\%) at unrecoverable and
  recoverable states and $J$ in points. $^\dagger$The last failure report is replaced by that of another state with the same task and failed
  skill but a different failure type; 130 states have such a donor.}%
  \label{tab:reads}
  \begin{adjustbox}{max width=\linewidth}
  \begin{NiceTabular}{@{}l@{\hspace{8pt}}cccc@{\hspace{10pt}}cccc@{\hspace{10pt}}cccc@{\hspace{10pt}}cccc@{}}
    \toprule
    \Block[l]{2-1}{\textbf{Input}} & \multicolumn{4}{c}{\textbf{\fcd}} & \multicolumn{4}{c}{\textbf{\vrd}} & \multicolumn{4}{c}{\textbf{\ours}} & \multicolumn{4}{c}{\textbf{\ours with the RL stage}} \\
    \cmidrule(lr){2-5}\cmidrule(lr){6-9}\cmidrule(lr){10-13}\cmidrule(l){14-17}
    & \textbf{chg.} & \textbf{unrec.} & \textbf{rec.} & {\boldmath$J$} & \textbf{chg.} & \textbf{unrec.} & \textbf{rec.} & {\boldmath$J$} & \textbf{chg.} & \textbf{unrec.} & \textbf{rec.} & {\boldmath$J$} & \textbf{chg.} & \textbf{unrec.} & \textbf{rec.} & {\boldmath$J$} \\
    \midrule
    Unchanged, first run (\cref{tab:main}) & & 3 & 0 & 3 & & 54 & 24 & 30 & & 54 & 13 & 41 & & 54 & 17 & 37 \\
    Unchanged, second run               & 1 & 4 & 0 & 4 & 5 & 53 & 24 & 29 & 6 & 53 & 15 & 38 & 3 & 57 & 17 & 40 \\
    \midrule
    Images gray                         & 8 & 6 & 4 & 2 & 26 & 51 & 20 & 31 & 28 & 48 & 26 & 22 & 23 & 55 & 24 & 31 \\
    Last report without content         & 20 & 15 & 15 & 0 & 35 & 65 & 37 & 28 & 46 & 62 & 33 & 29 & 36 & 61 & 33 & 28 \\
    All reports without content         & 27 & 20 & 15 & 5 & 42 & 70 & 37 & 33 & 43 & 63 & 37 & 26 & 36 & 62 & 30 & 31 \\
    Images gray, last report without content & 16 & 15 & 4 & 11 & 50 & 47 & 30 & 16 & 57 & 55 & 37 & 18 & 41 & 59 & 28 & 30 \\
    \midrule
    Report of another failure type$^\dagger$ & 4 & 3 & 0 & 3 & 35 & 43 & 18 & 26 & 30 & 51 & 18 & 34 & 26 & 47 & 13 & 34 \\
    \quad second run on the same 130 states  & & 3 & 0 & 3 & & 52 & 20 & 32 & & 56 & 13 & 43 & & 59 & 15 & 44 \\
    \bottomrule
  \end{NiceTabular}
  \end{adjustbox}
\end{table}

Each ablation changes the stored prompt of every state of the decision test in one way: every image becomes a uniform gray image of the
same size; the last failure report keeps its skill name and loses its content (``\texttt{approach: the call failed}'', with the traceback
lines that repeat the message removed); every failure report in the history is treated so; or the last report is exchanged for that of
another failure type. Greedy answers are not repeatable word for word, so each ablation is compared with a second run on the unchanged
prompts made in the same queue (\cref{tab:reads}); between the two runs a model's decision differs at 1 to 6 of 154 states. Students
trained on verified labels change their decision at a quarter to a third of the states when the report loses its content, and they then
replan more at both kinds of state, mostly at recoverable ones; the student without verification mostly retries regardless of its input.

Retries of code-as-policy agents succeed as often with mismatched failure text \citep{selfrepair}, and tool-calling models recover
differently depending on how an error is delivered \citep{sameerror}; here the decision depends on the report.

\subsection{Verified-reward RL:\ an ablation}\label[suppsec]{sec:supp_rl}

\begin{table}[tbp]
  \centering\footnotesize
  \setlength{\tabcolsep}{3.4pt}
  \caption{\textbf{The RL stage in whole episodes}, read as in \cref{tab:main} (unseen instances, two passes). Each student is followed by the same
  student after RL on its own samples.}%
  \label{tab:rl}
  \begin{NiceTabular*}{\textwidth}{@{\extracolsep{\fill}}lccc@{\hspace{7pt}}c@{\hspace{7pt}}cccccc@{\hspace{7pt}}ccc@{}}
    \toprule
    \Block[l]{2-1}{\textbf{Agent}} & \multicolumn{3}{c}{\textbf{Decision test}} & \textbf{Wasted} & \multicolumn{6}{c}{\textbf{Score on unseen instances (\%)}} & & & \\
    \cmidrule(lr){2-4}\cmidrule(lr){6-11}
    & \textbf{unrec.} & \textbf{rec.} & {\boldmath$J$} & \textbf{calls} & \textbf{Soda} & \textbf{Radio} & \textbf{Cans} & \textbf{Shoes} & \textbf{Eggs} & \textbf{Traps} & \textbf{All} & \textbf{Long} & \textbf{Hard} \\
    \midrule
    \vrd                      & 54 & 24 & 30 & 7.8 & 100 & 95.0 & 95.8 & 44.5 & 37.8 & 32.9 & 67.7 & 52.8 & 38.4 \\
    \vrd with the RL stage    & 53 & 22 & 31 & 9.7 & 100 & 100 & 93.3 & 43.0 & 39.2 & 34.6 & 68.3 & 52.5 & 38.9 \\
    \ours                     & 54 & 13 & 41 & 5.2 & 100 & 100 & 87.5 & 44.5 & 45.6 & 57.1 & 72.4 & 58.7 & 49.0 \\
    \ours with the RL stage   & 54 & 17 & 37 & 5.4 & 100 & 100 & 89.2 & 42.8 & 48.3 & 52.1 & 72.1 & 58.1 & 47.7 \\
    \bottomrule
  \end{NiceTabular*}
\end{table}

We also trained a second stage on top of the distillation: RL on the student's own samples at failure states, rewarded by the executed
outcomes. It raises selectivity on the decision test for the first-round students and does not raise whole-episode scores, so \ours is the
student without it. This section gives the stage, its analysis and its results. Earlier work shows why the reward of a replan needs care: RL rewarded for task success
alone raises task abandonment \citep{pyrua}, and an intermediate fallback reward can collapse a policy to always falling back
\citep{gracefulrl,abstentionkill}; here a replan is rewarded only where execution found the state unrecoverable.

\paragraph{Reward and training.}
Distillation fits single labels, so it cannot use failed samples and provides no supervision for states without labels. For the model $\pi$ being
trained, at each failure state $s$ we draw $G=8$ replies at temperature 1 and form a group. A reply's reward comes from execution, by matching
its call to the candidates executed from that saved state:
\begin{equation}
r(s,a) =
\begin{cases}
1 & a \text{ is a retry that passed,} \\
1 & a \text{ is a replan and } s \text{ is unrecoverable,} \\
-1 & a \text{ is a replan and } s \text{ is recoverable,} \\
0 & \text{otherwise (failed or never executed).}
\end{cases}
\label{eq:reward}
\end{equation}
A wrong replan is penalized because it loses a target that could be saved, while a failed retry costs only calls. We apply GRPO \citep{grpo}
with the unnormalized advantage $\hat{A}_i=r_i-\bar{r}_s$, $\bar{r}_s=\frac{1}{G}\sum_j r_j$, negative advantages scaled by $\beta=0.5$, a clip of
0.2 and a KL term of 0.04 to the starting model, at a learning rate of $10^{-5}$ for two epochs of 8 groups per step, about 40 minutes on one GPU\@.
Teacher proposals affect $r$ only through the verdict on $s$: mixed into the groups as targets, they drive the student to parameter
combinations never executed, and the share of its calls that match an executed candidate falls from 55\% to 9\%. Replies never executed
count zero and stay in the group, because dropping them lets the model drift toward them.

We chose among four settings on two scene folds of the training groups and use the one with the largest effect on the validation folds
everywhere (learning rate $10^{-5}$, negative scale 0.5: $J$ up by 7 points, significantly, and unverifiable replies up by 6.7 points).

\paragraph{Expected reward and selectivity.}
The reward follows the selectivity of \cref{eq:J}. At an unrecoverable state only replans score, so $\mathbb{E}[r\mid s]=p(s)$; at a recoverable one $\mathbb{E}[r\mid s]=q(s)-p(s)$.
Averaging over states with $\omega_v=\Pr[u(s)=v]$ gives $\mathbb{E}[r]=\omega_1\rho(1)-\omega_0\rho(0)+\omega_0\bar q$, where $\rho(v)$
and $\bar q$ average $p$ and $q$ over the states with $u(s)=v$, and $(J+\bar q)/2$ when $\omega_0=\omega_1$.

\paragraph{Reach of the stage.}
RL can only reweight what the student samples. Let $p(s)=\pi(\Areplan(s)\mid c(s))$ be the probability of sampling a replan at $s$.

\begin{proposition}\label{prop:reach}
Let the $G$ replies of a group be drawn independently from $\pi$ and rewarded by \cref{eq:reward}. At an unrecoverable state, for
any $\beta$, the advantage that replans carry, $\bar A_{\mathrm{rp}}(s)=\mathbb{E}\big[\frac{1}{G}\sum_{i}\hat{A}_i\,\mathbf{1}[a_i\in\Areplan(s)]\big]$, is
\begin{equation}
\bar A_{\mathrm{rp}}(s)=\frac{G-1}{G}\,p(s)\big(1-p(s)\big).
\label{eq:reach}
\end{equation}
\end{proposition}

At recoverable states with $\beta=1$ the push is negative and likewise proportional to $p(s)$, and for a softmax over reply kinds $\bar A_{\mathrm{rp}}$
is then the expected update of the replan logit; the proof below also treats $\beta<1$. The push RL gives replanning thus vanishes with $p(s)$, and distillation sets $p(s)$: at the
same 284 failure states a replan makes up 10\% of the samples of the first-round student without verification, 18\% of those of the first-round student with verified decisions and 44\% with both rounds of them, and 39\%, 48\% and 51\% of their
groups contain a contrast to learn from. A greedy reply, moreover, changes only when a preference crosses the decision boundary. This gives
a testable prediction: the same RL has a larger effect on the first-round student with verified decisions than on the one without verification; the two differ only in their recovery labels.

\paragraph{Proof of \cref{prop:reach}.}
Let $R_i=\mathbf{1}[a_i\in\Areplan(s)]$ and $K=\sum_{i}R_i$, so $K\sim\mathrm{Bin}(G,p)$ with $p=p(s)$. At an unrecoverable state
\cref{eq:reward} gives $r_i=R_i$, hence $\bar{r}_s=K/G$. A replan has $r_i=1\ge\bar{r}_s$, so its advantage $1-K/G$ is not rescaled,
for any $\beta$, and
\begin{equation*}
\frac{1}{G}\sum_{i}\hat{A}_{i}R_{i}=\frac{K}{G}\Big(1-\frac{K}{G}\Big)=\frac{K(G-K)}{G^2}.
\end{equation*}
Since $\mathbb{E}[K(G-K)]=G\,\mathbb{E}K-\mathbb{E}K^2=G^2p-Gp(1-p)-G^2p^2=G(G-1)p(1-p)$, \cref{eq:reach} follows. At any state with
$\beta=1$, $\hat{A}_{i}=r_i-\bar{r}_{s}$ and all replans share the reward $r_{\mathrm{rp}}$, so $\sum_{i}\hat{A}_{i}R_{i}=K r_{\mathrm{rp}}-\bar{r}_{s}K$.
The replies are independent, so $\mathbb{E}[\bar{r}_{s}K]=\frac{1}{G}\big(\sum_{i}\mathbb{E}[r_{i}R_{i}]+\sum_{i\neq j}\mathbb{E}[r_j]\,\mathbb{E}[R_i]\big)
=p\,r_{\mathrm{rp}}+(G-1)p\mu$, and with $\mathbb{E}[K]r_{\mathrm{rp}}=Gp\,r_{\mathrm{rp}}$ we get
$\bar{A}_{\mathrm{rp}}=\frac{G-1}{G}p\,(r_{\mathrm{rp}}-\mu)$. At an unrecoverable state $\mu=p$, which recovers \cref{eq:reach}; at a
recoverable one $\mu=q-p$, with $q$ the probability of sampling a retry that passed, and $\bar{A}_{\mathrm{rp}}=-\frac{G-1}{G}p(1+q-p)\le0$.

For a softmax over reply kinds with replan logit $z$, $\partial_z\log\pi(a)=R(a)-p$. At $\pi_\theta=\pi_{\mathrm{old}}$, where the
clip is inactive, the group's policy-gradient estimate along $z$ is $\frac{1}{G}\sum_{i}\hat{A}_i(R_i-p)$. With $\beta=1$ the advantages
sum to zero, so its expectation is $\bar A_{\mathrm{rp}}(s)$. With $\beta<1$ at an unrecoverable state,
$\sum_{i}\hat{A}_i=(1-\beta)K(G-K)/G$, and the expectation becomes $\frac{G-1}{G}p(1-p)\big(1-(1-\beta)p\big)$, still proportional to
$p$ as $p\to0$. The softmax over kinds idealizes a language model, which shares parameters across states and replies, and the
KL term is left out; the statement concerns the sign and scale of the push, not the size of a trained effect, which
the factorial below measures. $p(s)$ is a sampling probability at temperature 1, not a greedy replan rate.

\begin{figure}[tbp]
  \centering
  \paperdiagram{% The 2x2 of sec:factorial (decision_test_20261103/v2/summary_v1v2.json, all 154 states; T=FCD, V=VRD). Colors (2026-11-16): the paper's accent 02489D and
% the gray 94A3B8 (the dataviz skill's validator on the pair: CVD and normal-vision separation pass). Identity is also in the legend. No interval bars (user 11-10:
% "柱状图不要放那个区间的柱子"); significance is stated in the text.
\begin{tikzpicture}
\definecolor{seriesA}{HTML}{02489D}
\definecolor{seriesB}{HTML}{94A3B8}
\begin{axis}[
  width=0.94\columnwidth, height=40mm,
  ybar, bar width=9pt, ymin=0, ymax=52, enlarge x limits=0.16,
  symbolic x coords={T, TRL, V, VRL, VRLs},
  xtick=data, xticklabels={{w/o\\verification}, {w/o verif.\\+RL}, {verified\\decision}, {verified\\+RL}, {verified+RL\\(stored)}}, xticklabel style={font=\footnotesize, align=center},
  ytick={0,20,40}, yticklabel style={font=\scriptsize}, ylabel={Replies that replan (\%)}, ylabel style={font=\footnotesize},
  ymajorgrids, grid style={black!10}, axis line style={black!45}, tick style={black!45}, axis x line*=bottom, axis y line*=left,
  legend style={font=\scriptsize, draw=none, fill=none, at={(0.02,0.98)}, anchor=north west, legend columns=1},
  nodes near coords={}, clip=false,
]
\addplot[fill=seriesA, draw=white, line width=1pt] coordinates {(T,4.3) (TRL,5.3) (V,29.8) (VRL,40.4) (VRLs,29.8)};
\addplot[fill=seriesB, draw=white, line width=1pt] coordinates {(T,2.2) (TRL,0) (V,17.4) (VRL,17.4) (VRLs,4.3)};
\legend{unrecoverable, recoverable}
\node[font=\scriptsize, black!75] at (axis cs:T,9.5) {$J=2$};
\node[font=\scriptsize, black!75] at (axis cs:TRL,10.5) {$5$};
\node[font=\scriptsize, black!75] at (axis cs:V,35) {$12$};
\node[font=\scriptsize, black!75] at (axis cs:VRL,45.6) {$23$};
\node[font=\scriptsize, black!75] at (axis cs:VRLs,35) {$25$};
\end{axis}
\end{tikzpicture}}
  \caption{\textbf{The $2\times2$ on the decision test}: replan rate at unrecoverable states (higher is better) and at recoverable states (lower is
  better); selectivity $J$ above each pair. The first-round students without verification and with verified decisions differ only in recovery labels, and RL is the same on both. The
  last pair is RL on the stored, fully executed samples of the latter.}%
  \label{fig:factorial}
\end{figure}
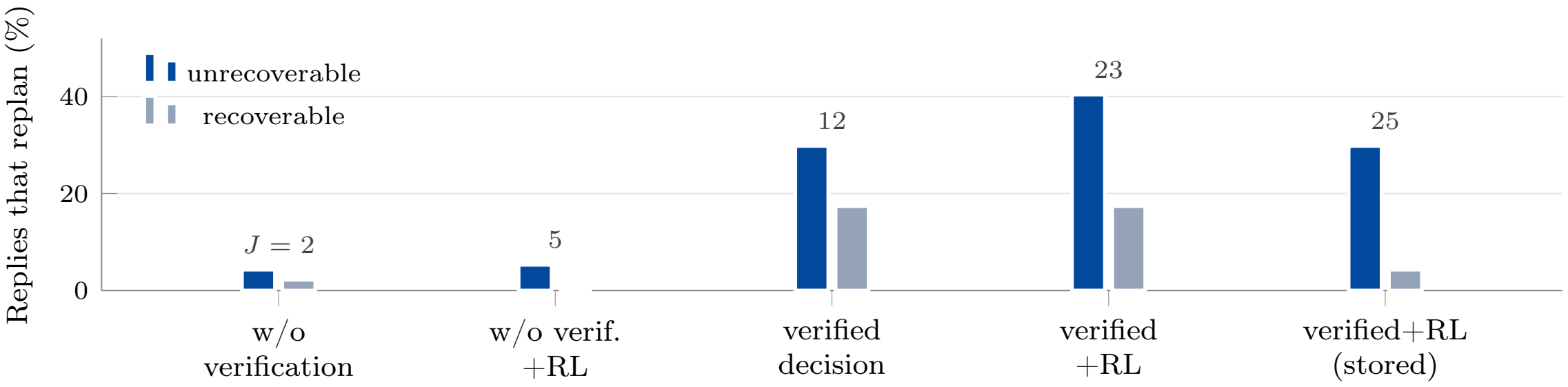

\paragraph{Factorial on the decision test.}
The prediction is tested by a $2\times2$ on the first-round students, which differ only in recovery labels, each with and without the same RL on its
own samples at the same states (\cref{fig:factorial}). RL hardly changes the student without verification: its replans at 94 unrecoverable states go from 4 to 5, although training raises the
sequence log-probability of rewarded replies by 3.5, because the replan stays below the decision boundary. The same RL raises the unrecoverable replanning of the student with verified decisions
from 30\% to 40\% and leaves recoverable replanning unchanged, a significant gain of 11 points in $J$, and doing both gains 21 points over doing neither. The RL
gain is larger with verified decisions than without verification, by 10 points in the unrecoverable replan rate and by 14 points of $J$ on the 82 unseen states, both significant. On stored
samples, all of them executed, RL instead lowers wrong replanning, from 17\% to 4\% at recoverable states, with unrecoverable replanning unchanged.

\paragraph{Whole episodes.}
The stage brings no gain in whole episodes (\cref{tab:rl}): \ours scores 72.1\% with it and 72.4\%
without, the verified-decision student 68.3\% and 67.7\%, and the calls wasted are 5.4 and 5.2 for \ours and 9.7 and 7.8 for the verified-decision student.
\ours is therefore the student without the stage. Over DAgger and SFT it gains 7.9 and 11.1 points on unseen instances, and the version
with the stage 7.5 and 10.8, all significant after Holm's correction.

\section{Real-robot experiments}\label[suppsec]{sec:supp_robot}

\subsection{Tools on the real robot}\label[suppsec]{sec:supp_tools}

\paragraph{Contract.}
The tools' names, signatures and documentation are identical to those used in training, as confirmed by a byte-by-byte test, and the reports use the same
phrasing, with a few added fields such as what has been placed so far and what the gripper holds. The prompt adds one note of
112 words on this robot's tools: ``Go by what the tools report: where each object is, what the gripper holds, and where a placement
landed. Only these reports confirm progress, and the task is done when they confirm every part of it. The camera sees only from where
the robot stands, and the base does not turn to look; what the tools found before stays known, and approach goes to it even when it is
out of view. What is not seen from here may show from nearer, for example next to what the task names. Objects with the same name are
told apart by what the reports say about each; other\_than passes over those already handled.'' % chktex 38 -- Verbatim tool/prompt quotation.

\paragraph{One source per question.}
A VLM asked whether a box holds a named object leans toward yes, so we first ask what the object is, without the name, and then whether
that could be the named thing. VLMs judge robot outcomes well from visible object motion but perform at near-chance levels on contact-rich outcomes
\citep{failbench}; we ask ours only what the view can show. \Cref{tab:tools} lists the source of each answer.

\begin{table}[tbp]
  \centering\footnotesize
  \setlength{\tabcolsep}{3pt}
  \caption{\textbf{One question, one source}, in the tools on the real robot.}
  \label{tab:tools}
  \begin{NiceTabular*}{\linewidth}{@{\extracolsep{\fill}}ll@{}}
    \toprule
    \textbf{Question} & \textbf{Answered by} \\
    \midrule
    Where is it? & SAM 3 with depth; bearing only if no depth \\
    What is it? & base Qwen3-VL, asked openly, then matched \\
    Is it held? & gripper reading \\
    Did it land on the target? & base Qwen3-VL on the view after release \\
    Can the arm reach it? & reach map, inverse kinematics, planner \\
    Is the way clear? & floor map from depth, own arms left out \\
    What to do next? & the student \\
    \bottomrule
  \end{NiceTabular*}
\end{table}

\paragraph{Measured margins.}
Margins that depend on the robot's accuracy come from the run's own measured errors of base, arm, camera-to-hand, landing and head, with
the 90th percentile of past logs standing in until a run has three samples; the offset between camera and hand starts from one
hand-eye calibration on the robot's own views of its gripper.

\subsection{Further runs on the real robot}\label[suppsec]{sec:supp_real}

\begin{table}[tbp]
  \centering\footnotesize
  \setlength{\tabcolsep}{5pt}
  \caption{\textbf{Runs on the real robot.} All four tasks are completed: \ours ended every run itself with \skill{done},
  with every object on its plate. The last row is GPT-6 on the same robot, tools and task. Time is the run's duration on the robot's
  clock, and inference is the model's part of it.}
  \label{tab:real_runs}
  \begin{NiceTabular*}{\textwidth}{@{\extracolsep{\fill}}p{0.51\linewidth}ccccc@{}}
    \toprule
    \textbf{Task as given to the student} & \textbf{Completed} & \textbf{Calls} & \textbf{Time (min)} & \textbf{Inference} & \textbf{Failed calls} \\
    \midrule
    ``put the yellow cube and the purple cube onto the blue plate'' (the run of \cref{fig:real}) & \checkmark & 16 & 4.7 & 23\,s (8.2\%) & 1 \\
    ``put the two yellow cubes and the purple cube onto the blue plate'' & \checkmark & 22 & 6.3 & 33\,s (8.6\%) & 0 \\
    \quad the same task, a placement retried & \checkmark & 28 & 8.2 & 42\,s (8.4\%) & 3 \\
    \quad the same task, a placement retried & \checkmark & 26 & 7.6 & 39\,s (8.5\%) & 1 \\
    ``put the pear onto the pink plate and the banana onto the blue plate'' & \checkmark & 13 & 5.4 & 18\,s (5.6\%) & 1 \\
    ``put the pear and the yellow cube onto the pink plate and the banana and the purple cube onto the blue plate'' & \checkmark & 26 & 10.4 & 38\,s (6.1\%) & 1 \\
    \quad the same task, GPT-6 at maximum reasoning effort in place of \ours & \checkmark & 26 & 17.4 & 490\,s (46.9\%) & 2 \\
    \bottomrule
  \end{NiceTabular*}
\end{table}

\begin{table}[tbp]
  \centering\footnotesize
  \setlength{\tabcolsep}{5pt}
  \caption{\textbf{The comparison of \cref{fig:real}, three runs per model.} \ours brings the other yellow cube to the plate in every
  run; the base model places the purple cube and spends its remaining calls on the cube beyond reach. Time is the run's duration on
  the robot's clock.}%
  \label{tab:real_compare}
  \begin{NiceTabular*}{\textwidth}{@{\extracolsep{\fill}}llcccccc@{}}
    \toprule
    \textbf{Agent} & \textbf{Run} & \textbf{Cubes on the plate} & \textbf{Other yellow cube picked} & \textbf{Run ended by} & \textbf{Calls} & \textbf{Time (min)} & \textbf{Failed approaches} \\
    \midrule
    \ours & 1 & 2 of 2 & at call 44 & call budget & 50 & 9.8 & 18 \\
          & 2 & 2 of 2 & at call 6 & \skill{done} & 16 & 5.4 & 2 \\
          & 3 (\cref{fig:real}) & 2 of 2 & at call 6 & \skill{done} & 16 & 4.7 & 1 \\
    \midrule
    Base model & 1 & 1 of 2 & never & call budget & 50 & 6.3 & 14 \\
               & 2 & 1 of 2 & never & call budget & 50 & 5.9 & 44 \\
               & 3 (\cref{fig:real}) & 1 of 2 & never & call budget & 50 & 5.7 & 22 \\
    \bottomrule
  \end{NiceTabular*}
\end{table}

\begin{figure}[tbp]
  \centering
  \resizebox{0.9\linewidth}{!}{\paperdiagram{\input{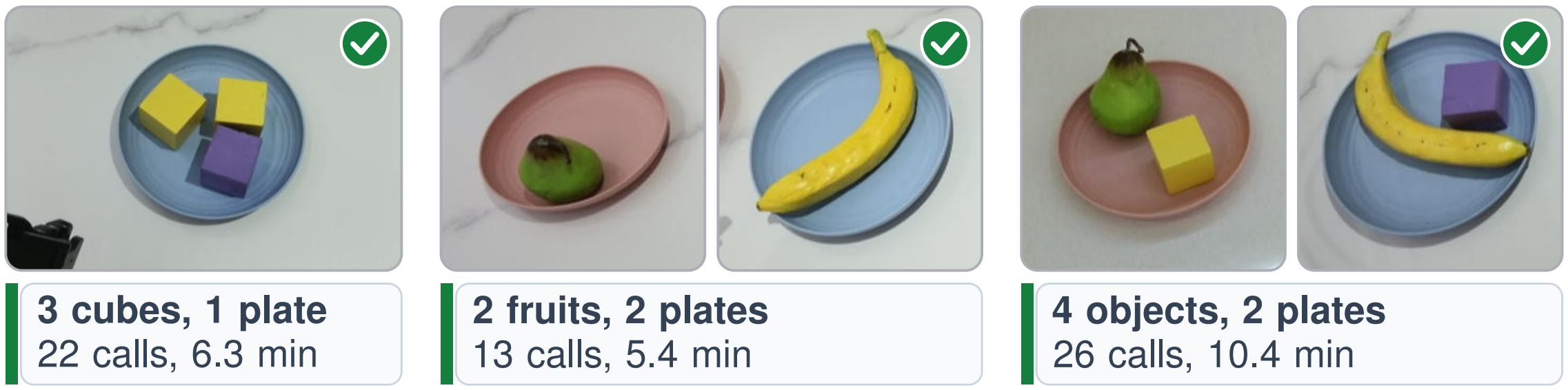}}}
  \caption{\textbf{Further tasks completed on the real robot}: each plate after its last placement, in the robot's
  camera.}%
  \label{fig:real_tasks}
\end{figure}

\begin{figure}[tbp]
  \centering
  \paperdiagram{\input{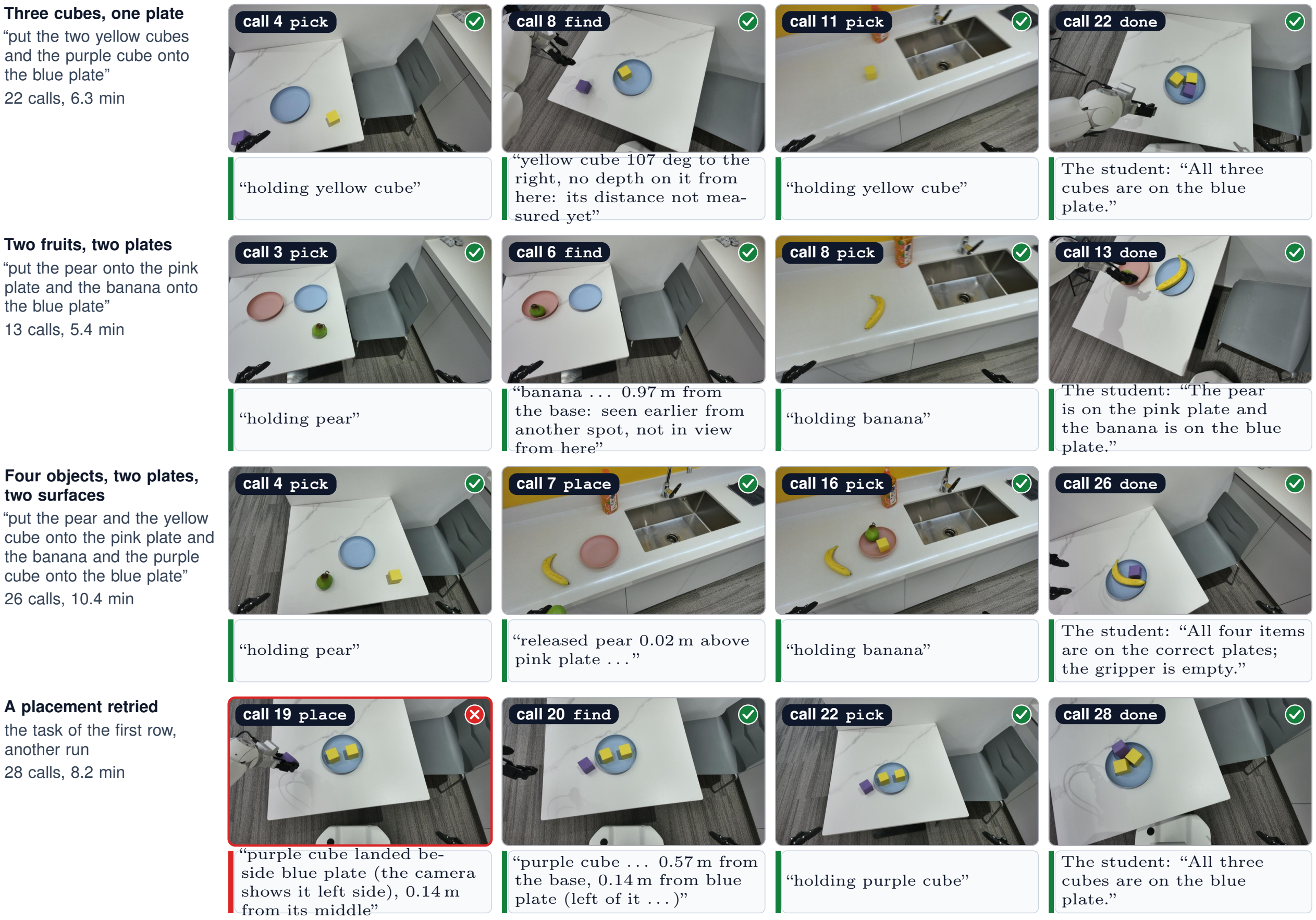}}
  \caption{\textbf{Further runs of \ours on the real robot}, seen by the robot's own camera. Each view is what the student received; the
  tag identifies the subsequent call, and the text below gives the tool's report or, for \skill{done}, the student's own summary.
  Last row: a cube lands beside the plate, and the student picks it up and places it again.}%
  \label{fig:real_views}
\end{figure}

\paragraph{Video.}
The supplementary video shows the two runs of \cref{fig:real} side by side, with the calls and the tools' reports as captions, and the
three further tasks of \cref{tab:real_runs}. All footage is accelerated.

\paragraph{Comparison runs.}
The comparison of \cref{fig:real} was run three times with each model (\cref{tab:real_compare}). In all three runs \ours turns to the
other yellow cube, picks it up and places both cubes on the plate; in two of them it does so after one or two failed approaches and ends
the task itself after 16 calls. The base model places the purple cube in each run and never seeks the other yellow cube: it calls
\skill{approach} on the cube beyond reach 14, 44 and 22 times, each of which fails, until its 50 calls are spent.

\paragraph{Tasks.}
\Cref{tab:real_runs} lists the runs of \ours behind \cref{sec:real}; all use the adapter, the prompts and the tool documentation of the
run in \cref{fig:real}. The objects are 5\,cm foam cubes, a pear and a banana, the plates are about 17\,cm across, and the scene is a table
with a counter beside it. With three cubes, one of the two yellow cubes lies on the counter, and the student asks \skill{find} for a
yellow cube other than the one it has placed. With a pear and a banana, each fruit has a plate of its own, and the banana lies on the
counter. In the last task the pear and the yellow cube start on the table and belong on the plate on the counter, while the banana and
the purple cube start on the counter and belong on the plate on the table, so all four objects are carried across (\cref{fig:real_tasks,fig:real_views}).

\paragraph{Retries.}
In two runs with three cubes a placement failed: the tool reported that the cube ``landed beside blue plate'', with its distance from
the plate's middle. The student then found the cube, approached it, picked it up and placed it again (\cref{fig:real_views}, last row). A retry can
resolve such a failure, and the student retries; at the cube beyond reach in \cref{fig:real}, where none can, it replans.

\paragraph{Reports.}
The reports of these runs follow the rules of \cref{sec:tools}. Without depth on an object a tool gives its bearing (``107 deg to the
right, no depth on it from here: its distance not measured yet''), and a position taken from an earlier view is marked as one (``seen
earlier from another spot, not in view from here'').

\begin{figure}[t]
  \centering
  \paperdiagram{% Where a real run's time goes (sec:intro). The run of the student shown in fig:real (run C5 of 2026-11-15 on the frozen robot code,
% folder 20261115_183059_put_the_yellow_cube_and_the), read as /home/lin/FastCap/.b1k_h100/tmp/recover_20261102/paper_real_time_20261109.py
% reads a run (thinking: "Time taken to query model"; calls: "[tool] took X s" matched to steps.txt; window: the README's robot-command
% window): window 283 s, 16 calls, thinking 23.2 s (1.45 s each), calls that worked 187.3 s (14), the call that failed 37.7 s (1),
% other 34.8 s. The teacher rows replace the 16 decisions with 7 s or 15 s each (GPT-6's median under light and heavy load) and keep the
% rest, an estimate: thinking 112 s of 372 s (30%) and 240 s of 500 s (48%). Until 2026-11-15 the figure showed four development runs
% of 11-09 (119 calls: thinking 7%, failed calls 35%).
% Colors (2026-11-16): those of the last card of the strip under Fig. 1 (make_fig_strip.py): the paper's accent 02489D for thinking
% and three grays for the rest (failed call 64748B, calls that worked CBD5E1, other E2E8F0; closest pair on the dataviz skill's
% validator: normal-vision delta E above 15). The parts are named by the legend. No interval bars.
\begin{tikzpicture}
\definecolor{think}{HTML}{02489D}
\definecolor{okact}{HTML}{CBD5E1}
\definecolor{failact}{HTML}{64748B}
\definecolor{otherc}{HTML}{E2E8F0}
\begin{axis}[
  width=0.95\columnwidth, height=28mm,
  xbar stacked, bar width=8.5pt, xmin=0, xmax=10, enlarge y limits=0.32,
  symbolic y coords={T15, T7, S}, ytick=data,
  yticklabels={{teacher, 15\,s}, {teacher, 7\,s}, {student, 1.5\,s}}, yticklabel style={font=\footnotesize},
  xtick={0,2,4,6,8,10}, xticklabel style={font=\scriptsize}, xlabel={Minutes of the run}, xlabel style={font=\footnotesize, yshift=3pt},
  xmajorgrids, grid style={black!10}, axis line style={black!45}, tick style={black!45}, axis x line*=bottom, axis y line*=left,
  legend style={font=\scriptsize, draw=none, fill=none, at={(0.5,1.02)}, anchor=south, legend columns=4,
    /tikz/every even column/.append style={column sep=4pt}},
  legend image code/.code={\fill[#1] (0cm,-0.08cm) rectangle (0.24cm,0.12cm);},
  clip=false,
]
\addplot[fill=think, draw=white, line width=0.8pt] coordinates {(4.00,T15) (1.87,T7) (0.39,S)};
\addplot[fill=okact, draw=white, line width=0.8pt] coordinates {(3.12,T15) (3.12,T7) (3.12,S)};
\addplot[fill=failact, draw=white, line width=0.8pt] coordinates {(0.63,T15) (0.63,T7) (0.63,S)};
\addplot[fill=otherc, draw=white, line width=0.8pt] coordinates {(0.58,T15) (0.58,T7) (0.58,S)};
\legend{inference, calls that worked, failed call, other}
\coordinate (l15) at (axis cs:2.0,T15);
\coordinate (l7) at (axis cs:0.93,T7);
\coordinate (lend) at (axis cs:4.72,S);
\end{axis}
% Labels after the axis, so they sit on top of the bars.
\node[font=\scriptsize, white] at (l15) {48\%};
\node[font=\scriptsize, white] at (l7) {30\%};
% the student's two shares stand right of its bar: above it they would run into the legend
\node[font=\scriptsize, black!75, anchor=west, xshift=2pt] at (lend) {8\% inference, 13\% failed call};
\end{tikzpicture}}
  \caption{\textbf{Where the time goes on the real robot}, in the run of \ours in \cref{fig:real} (16 calls). The teacher rows are an estimate: each decision, 1.5\,s here, is replaced
  by the teacher's median latency, 7\,s or 15\,s depending on load.}%
  \label{fig:time}
\end{figure}
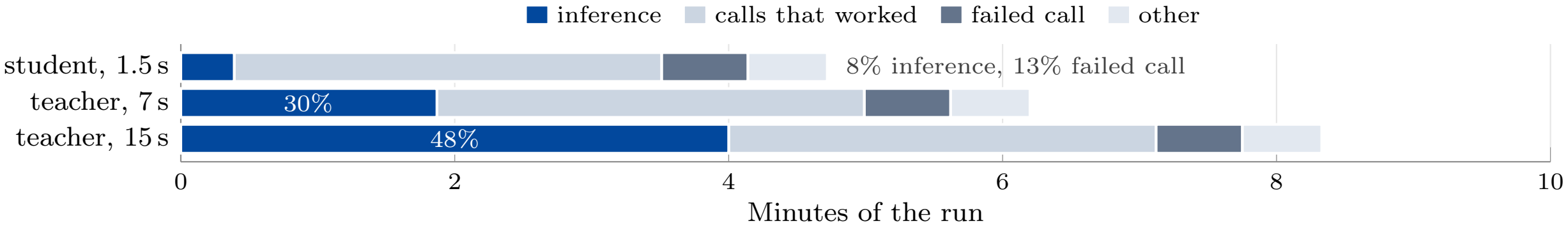

\paragraph{Time.}
A decision of \ours takes 1.5\,s on average on the robot, so inference, the time spent on the model's decisions, accounts for 5.6\% to 8.6\% of a run
(\cref{tab:real_runs}); perception and checking count as tool execution time. On the last task we
also ran GPT-6 Astra at maximum reasoning effort in its place, with the same tools, prompts and budget of calls. It completed the
task with 26 calls, as \ours did, at 18.9\,s per decision: inference took 490\,s of its 17.4\,min, against 38\,s of 10.4\,min for
\ours. The tools ran for about as long in both runs (504\,s and 533\,s), so the difference comes from the time spent deciding. With the
teacher's median of 15\,s at medium effort in place of each decision, inference would still account for 39\% to 49\% of the runs of \ours;
\cref{fig:time} shows where the time of one run goes. The views of \cref{fig:real} are stamped from the first query to the call
shown, and the run of \ours ends 4.7\,min after its first command, once the arms are back at rest.

\end{document}